\documentclass[10pt,twocolumn,letterpaper]{article}

\usepackage[letterpaper,textwidth=6.875in,textheight=8.875in,columnsep=0.3125in,top=1in,headheight=0pt,headsep=0pt]{geometry}
\usepackage{times}
\usepackage{xspace}
\usepackage[dvipsnames]{xcolor}
\usepackage{graphicx}
\usepackage{amsmath}
\usepackage{amssymb}
\usepackage{booktabs}
\usepackage[numbers,sort&compress]{natbib}
\usepackage[format=plain,labelformat=simple,labelsep=period,font=small,compatibility=false]{caption}
\usepackage[font=footnotesize,skip=3pt,subrefformat=parens]{subcaption}
\usepackage[hyphens]{url}
\usepackage[shortlabels,inline]{enumitem}
\setlist[itemize]{noitemsep,leftmargin=*,topsep=0em}
\setlist[enumerate]{noitemsep,leftmargin=*,topsep=0em}
\usepackage{siunitx}
\usepackage{colortbl}
\usepackage{multirow}
\usepackage{tabularx}

\definecolor{linkblue}{rgb}{0.21,0.49,0.74}
\definecolor{palecompare}{RGB}{228,239,251}
\definecolor{heat}{RGB}{42,120,214}
\usepackage[breaklinks,colorlinks,allcolors=linkblue]{hyperref}
\usepackage[capitalize]{cleveref}
\crefname{section}{Sec.}{Secs.}
\Crefname{section}{Section}{Sections}
\crefname{table}{Tab.}{Tabs.}
\Crefname{table}{Table}{Tables}

\makeatletter
\DeclareRobustCommand\onedot{\futurelet\@let@token\@onedot}
\def\@onedot{\ifx\@let@token.\else.\null\fi\xspace}

\def\@maketitle{\newpage\null\vskip .375in
  \begin{center}
    {\Large\bf \@title\par}\vspace*{24pt}
    {\large\lineskip .5em\begin{tabular}[t]{c}\@author\end{tabular}\par}
    \vskip .5em\vspace*{12pt}
  \end{center}}
\def\abstract{\centerline{\large\bf Abstract}\vspace*{12pt}\noindent\it\ignorespaces}

\def\section{\@startsection{section}{1}{\z@}{-10pt plus -2pt minus -2pt}{7pt}{\large\bf}}
\def\subsection{\@startsection{subsection}{2}{\z@}{-8pt plus -2pt minus -2pt}{6pt}{\elvbf}}
\def\subsubsection{\@startsection{subsubsection}{3}{\z@}{-6pt plus -2pt minus -2pt}{6pt}{\bf}}
\newcommand\elvbf{\normalsize\bf}
\renewcommand\paragraph{\@startsection{paragraph}{4}{\z@}{1.5ex \@plus .3ex \@minus .2ex}{-0.7em}{\normalfont\normalsize\bfseries}}
\makeatother

\providecommand{\ours}{PoseForce}
\providecommand{\dataset}{ManyBody}
\newcommand{\cellnote}[2]{\begin{tabular}{@{}c@{}}#1\\[-3pt]{\scriptsize\color{gray}#2}\end{tabular}}

\title{ManyBody: Towards Physics in Body-Aware Text-to-Motion Generation}

\author{Lorenzo Mandelli\\
Universit\`a degli Studi di Firenze\\
{\tt\small lorenzo.mandelli@unifi.it}
\and
Mirko Bicchierai\\
Universit\`a degli Studi di Firenze\\
{\tt\small mirko.bicchierai@unifi.it}
\and
Sergio Escalera\\
Universitat de Barcelona\\
{\tt\small sescalera@ub.edu}
\and
Stefano Berretti\\
Universit\`a degli Studi di Firenze\\
{\tt\small stefano.berretti@unifi.it}
\and
Meysam Madadi\\
Universitat de Barcelona\\
{\tt\small mmadadi@ub.edu}
}

\begin{document}
\maketitle

\begin{abstract}
Text-to-motion models generate plausible movement, but for no one in particular: their output is a generic skeleton, with no mass and no contact with the ground. Three gaps stand in the way of physically meaningful generation: there are no data in which the same motions are performed by different bodies, no validated metrics to tell whether a motion fits its body, and no baselines for generating motion and forces from text. We address all three. \dataset{} is a factorial dataset in which 50 musculoskeletal avatars perform the same 972 captioned motions in a physics simulator, driven by their own muscles. Its design gives a direct test of evaluation metrics: semantic metrics do not react when a motion is placed on the wrong body, while the physical metrics we propose respond in proportion to the error. Benchmarking four state-of-the-art models shows that, given the body, they learn its height and the size of its forces, but not how the feet meet the ground. Our reference model, PoseForce, closes most of this gap by retraining only the decoder with physical losses. The dataset and the code will be released.
\vspace{-0.2cm}
\end{abstract}

\section{Introduction}
\label{sec:intro}
\begin{figure}[t]
  \centering
  \includegraphics[width=\linewidth]{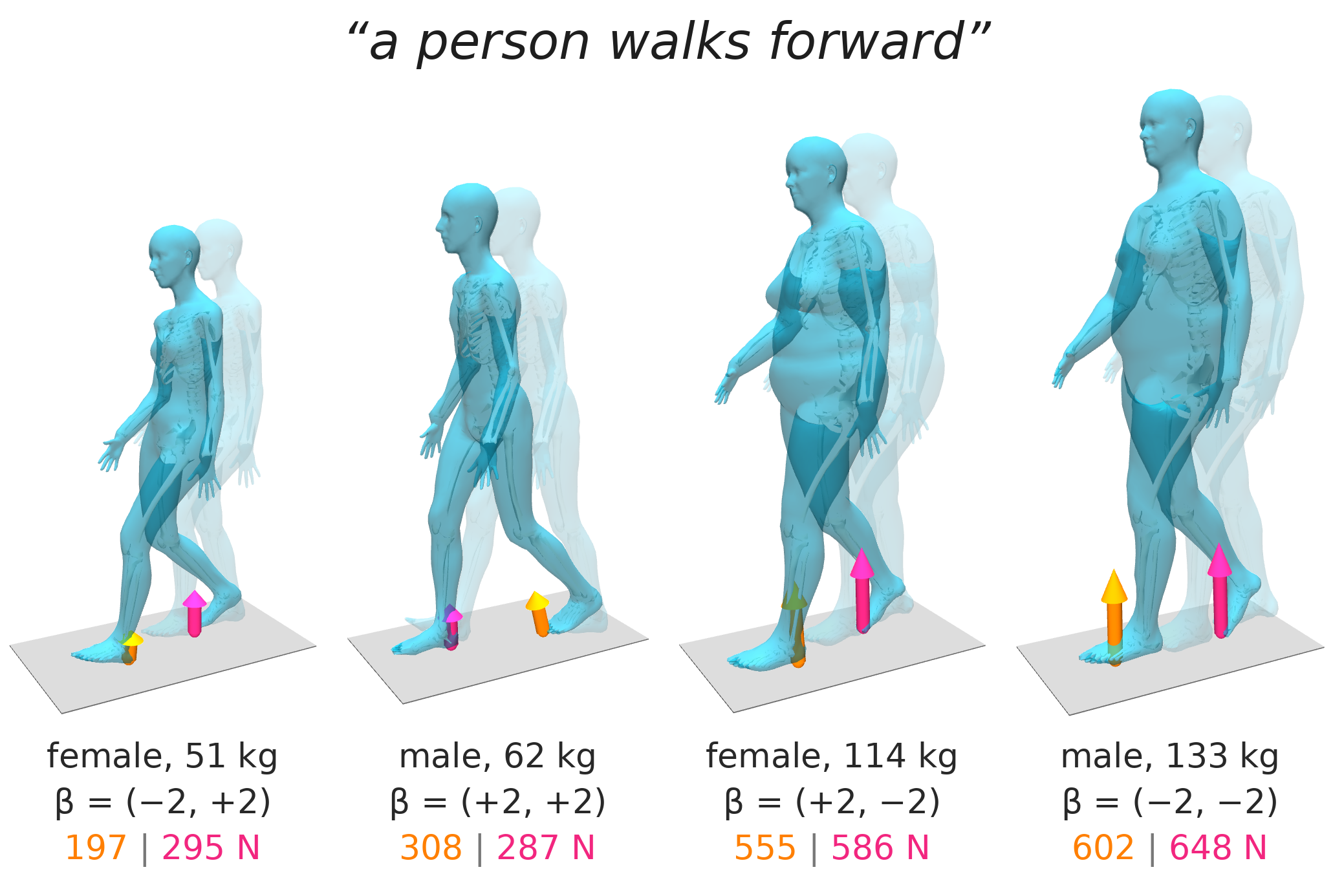}
  \caption{The same caption, performed by four bodies of \dataset{} specified by their sex and their SMPL shape coefficients $\beta_0$ and $\beta_1$. The arrows are the ground-reaction forces of the left (orange) and right (pink) foot, drawn from their centres of pressure with a length proportional to the force; below each body, their magnitudes at the instant shown.}
  \vspace{-0.2cm}
  \label{fig:teaser}
\end{figure}

Ask two people to cross a room and they will not do it the same way. A tall, light body and a short, heavy one carry out the same instruction with a different stride, and press on the ground with different forces (Fig.~\ref{fig:teaser}). Text-to-motion models cannot express this. Given a sentence, they produce a convincing movement~\cite{tevet2023mdm,zhang2023t2mgpt,guo2024momask}, but it is the movement of a generic skeleton. The representation they are trained and evaluated on~\cite{guo2022} was designed to make motions comparable across subjects, so it removes the body that performed them. Nothing in the output says how tall or heavy the walker is, or how hard the feet press on the ground. These are not accessory quantities: the magnitude and rate of the ground-reaction force are read as injury risk in athletes, the force itself serves as a therapeutic target in rehabilitation, and the path of the centre of pressure predicts falls~\cite{groundlink}; in animation, the forces are what tie a character to the ground it walks on.

Recent work has brought physics closer, but only in part. Correcting the motion in a simulator~\cite{yuan2023physdiff,closd} leaves the forces inside the simulator. Conditioning on body shape~\cite{humos,shapemymoves} changes the kinematics but generates no force. Force estimators~\cite{groundlink,underpressure} need a motion that already exists (Sec.~\ref{sec:related}). FlexMotion~\cite{flexmotion} generates contact forces from the caption, but for a single template body, trained on forces estimated by inverse dynamics. To our knowledge, no model takes both the sentence and the body as input and generates the motion of that body together with the forces it exchanges with the ground.

\noindent Three things are missing, and each one blocks the next:
\begin{itemize}
  \item \textbf{Data.} Motion capture records one performer at a time, and force plates are far rarer than positions. AMASS~\cite{amass}, the source of the main benchmarks, clusters around the average build (Fig.~\ref{fig:body-coverage}). Above all, each motion is performed by a single body, so the effect of the body cannot be separated from the motion.
  \item \textbf{Metrics.} The usual metrics compare motions on one generic skeleton and never see the forces. No benchmark can tell whether a generated motion fits the body it is meant for.
  \item \textbf{Baselines.} Without such data and metrics, it has not been measured what current models learn about a body when they are given one, or what they miss.
\end{itemize}

\noindent This paper addresses all three. Our contributions are:
\begin{itemize}
  \item \dataset, a factorial dataset of text, motion and ground-reaction forces. To our knowledge, it is the first in which the same captioned motions are performed by bodies of different build (Sec.~\ref{sec:dataset-generation}).
  \item Validated physical metrics. Evaluating a motion on the wrong body produces a known error. Each metric we select responds to it in proportion, while the semantic metrics do not move (Sec.~\ref{sec:metrics-body}).
  \item A benchmark of four model families in three settings, which adds first the body and then the forces to the task (Secs.~\ref{sec:method} and~\ref{sec:experiments}).
  \item \ours, a physics-aware decoder for a pretrained latent generator, which serves as a reference for the complete task (Sec.~\ref{sec:ours}).
\end{itemize}

\section{Related work}
\label{sec:related}
Our task sits where three lines of work meet, and each covers only part of it; a comparison table and an extended review are in App.~\ref{sec:supp-related}.

\paragraph{Text-to-motion generation.} Diffusion models act on the motion sequence~\cite{tevet2023mdm, zhang2022motiondiffuse} or on a learned latent space~\cite{chen2023mld, huang2024stablemofusion}. Other methods model discrete motion tokens~\cite{zhang2023t2mgpt, guo2024momask}, generate continuous latents by masked autoregression~\cite{mardm}, or treat motion as a second modality of a language model~\cite{motiongpt3}. All of them produce the trajectory of a canonical skeleton in the HumanML3D representation~\cite{guo2022}, which leaves out the body.

\paragraph{Physics in motion generation.} Physical structure enters generative models of motion in three ways. At sampling time, a simulated character corrects the motion (PhysDiff~\cite{yuan2023physdiff}, CLoSD~\cite{closd}); the forces exist inside the simulator, for one fixed character, and are not an output. ReinDiffuse~\cite{reindiffuse} avoids the simulator altogether and fine-tunes the generator with kinematic rewards on the contact of the feet, so no force appears at any stage. As a condition, the body shape is given to the generator (HUMOS~\cite{humos}, Shape My Moves~\cite{shapemymoves}, IAM~\cite{iam}), which changes the kinematics, but no force is generated. As a modality, forces are measured~\cite{groundlink,underpressure,addbiomechanics}, estimated from a motion or a video without measured forces in training~\cite{physpt,simforce}, or completed together with the motion from a partial observation of it, without text (GaitDynamics~\cite{gaitdynamics}). FlexMotion~\cite{flexmotion} is the closest to our task: it generates forces from a caption, but it does not take the body as an input, and the forces it learns are estimated from the recorded kinematics, not measured.

\paragraph{Physics-based and muscle-actuated control.} Following DeepMimic~\cite{peng2018deepmimic}, a policy trained by reinforcement learning tracks reference clips inside a simulator~\cite{luo2023phc,tessler2024maskedmimic,locomujoco}, where contact and gravity are constraints rather than objectives. Muscle-actuated simulation obtains the joint torques from Hill-type actuators~\cite{hill1938,millard2013} routed along anatomical paths~\cite{delp2007opensim,rajagopal2016,myosuite}; KINESIS~\cite{kinesis} and MuscleMimic~\cite{musclemimic} imitate large motion corpora this way. We use these policies as a data source: ImDy~\cite{imdy} also records simulated forces, but for inverse dynamics rather than generation.

What no prior dataset offers is the same motion performed by different bodies. In all of them, each motion comes with the one body that performed it. That single property is what the next section builds.

\begin{figure*}[ht]
  \centering
  \begin{minipage}[b]{0.755\textwidth}
    \centering
    \includegraphics[width=\linewidth]{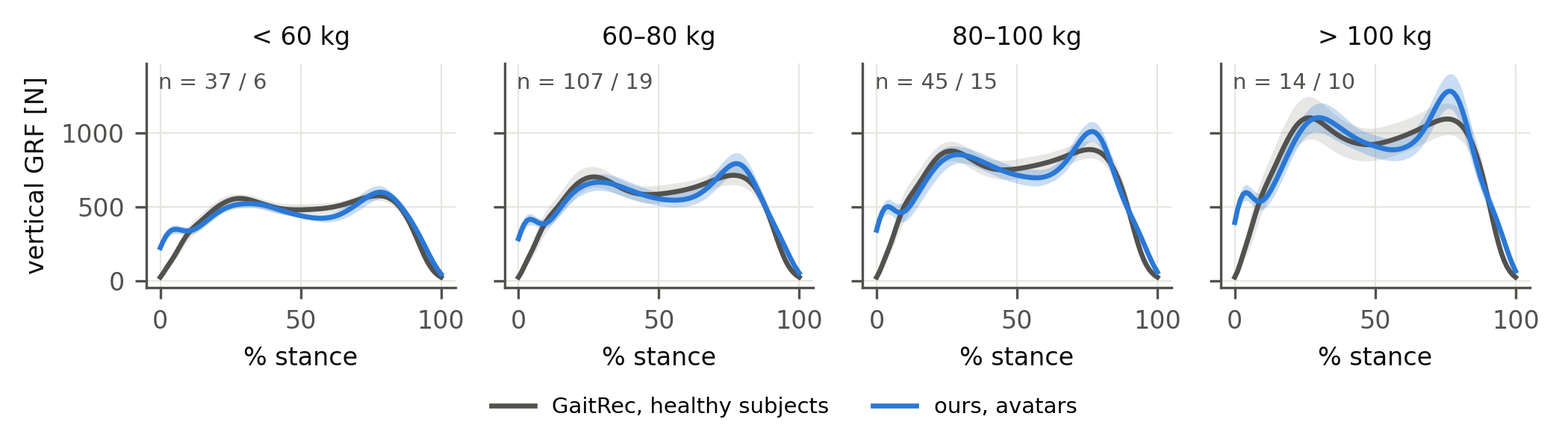}
  \end{minipage}\hfill
  \begin{minipage}[b]{0.235\textwidth}
    \centering
    \includegraphics[width=\linewidth]{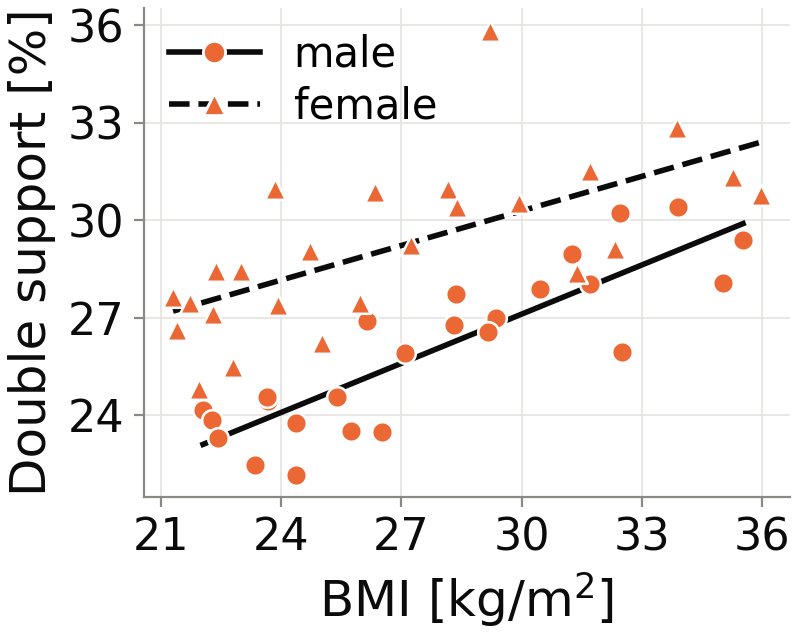}
  \end{minipage}
  \caption{\textbf{Left:} our simulated forces (blue) against real measured ones (grey from GaitRec~\cite{gaitrec}): vertical ground-reaction force of the right foot during stance, in newtons by class of body mass. The curves follow the human double hump; the main difference is the sharp spike at initial contact, where the simulated contact is stiffer than a heel striking in a shoe. \textbf{Right:} the fraction of the gait cycle spent on two feet grows with the body mass index: each point is one avatar, averaged over its clips; the lines are the fit within each sex. Details in App.~\ref{sec:supp-forces} and~\ref{sec:supp-forces-real}.}
  \label{fig:data-trust}
\end{figure*}

\section{The \dataset{} dataset}
\label{sec:dataset-generation}
To separate the effect of a body from the motion, every motion must be performed by every body. Motion capture cannot provide this, so we obtain it from simulation. The unit of the dataset is the pair of a body and a motion, and its content is what the musculoskeletal model of that body actually produced under gravity and contact: the caption, the motion, and the ground-reaction force (GRF) and centre of pressure (CoP) of each foot. So, the clips of one motion differ only in the body and in the policy that controls it.

\subsection{Bodies that differ physically}
\label{sec:avatar-generation}
For a simulator, a body is its geometry, its mass and its strength, so each avatar must change all three consistently. We start from the MyoFullBody template~\cite{musclemimic}, a MuJoCo model with 416 Hill-type muscles, and deform it with SKEL~\cite{skel}. Each bone is rescaled to match the target shape, along with its collision geometry and muscle paths. Masses and inertias are then recomputed from the tissues predicted by HIT~\cite{hit}, a model trained on full-body MRI scans, rather than scaled by a single factor. Muscle strength follows the volume of lean tissue, which accounts for almost all differences in strength~\cite{miller1993,janssen2000}. App.~\ref{sec:supp-avatars} gives the details and validates the avatars against anthropometric tables~\cite{deleva1996,winter2009}.

\begin{figure}[t]
  \centering
  \includegraphics[width=\linewidth]{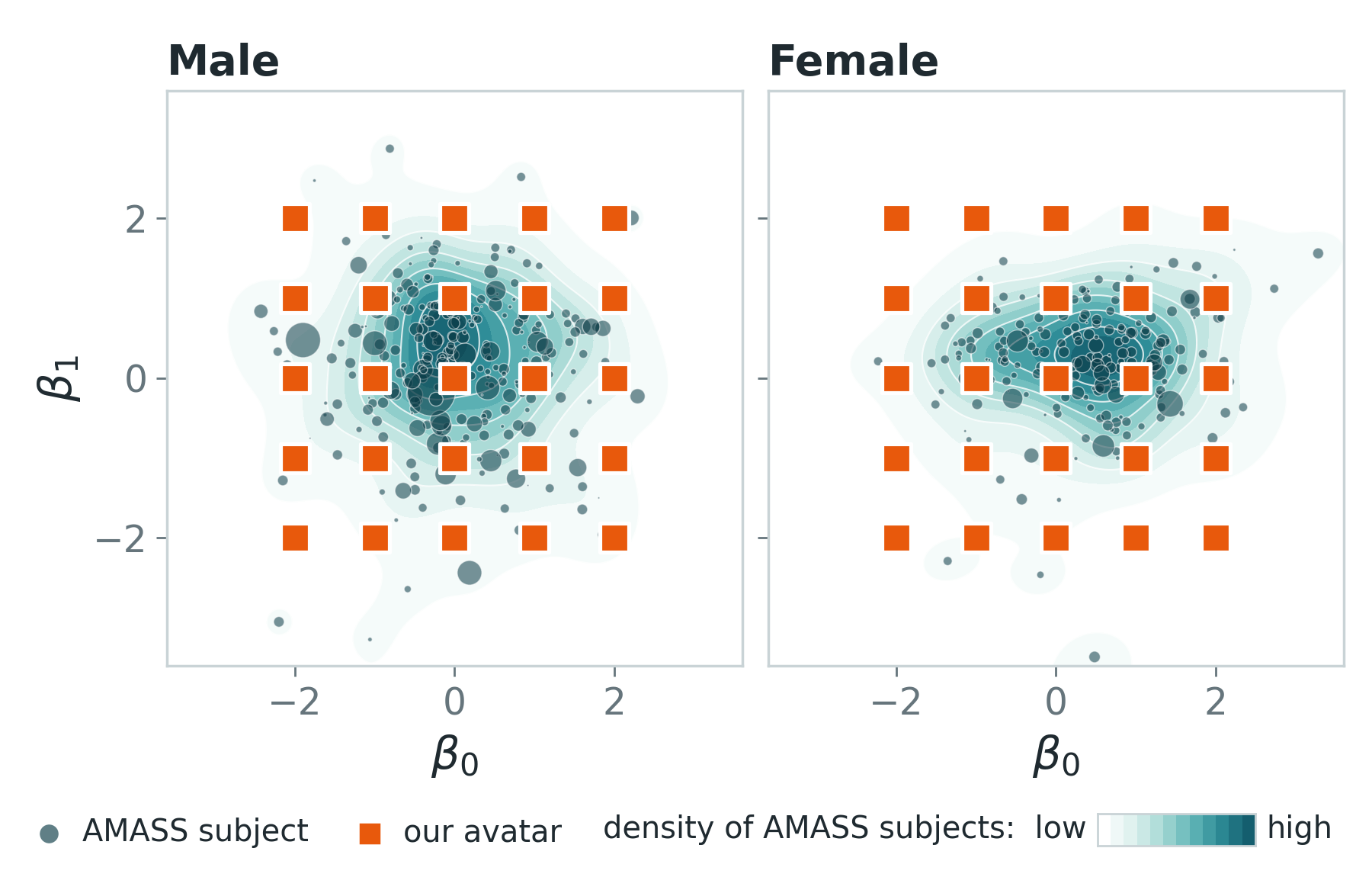}
  \caption{Body shapes in AMASS (dots) and in our dataset (squares), in the plane of the first two shape components, for males and females. The area of each dot is proportional to the number of clips each one performs; the shading is their density.}
  \label{fig:body-coverage}
\end{figure}

The 50 bodies lie on a full grid over the first two shape components, five steps each, for both sexes. The first component changes overall size, and the second changes build at nearly constant stature. Masses range from 51 to 133 kg and statures from 1.46 to 1.86 m, and the corners of the grid are shapes that motion capture barely covers (Fig.~\ref{fig:body-coverage}).

\subsection{Executing the motions}
\label{sec:source-motions}
\label{sec:retargeting}
\label{sec:policies}
\label{sec:rollouts}
With the bodies in place, each must perform the same repertoire under its own muscles. The references are 972 locomotion sequences from AMASS~\cite{amass}, mostly walking and turning, which inherit their captions from HumanML3D~\cite{guo2022} and KIT-ML~\cite{kitml}. A motion captured on one subject cannot be replayed on a body with different legs without the stance foot sliding. We therefore retarget each motion~\cite{gmr,musclemimic} and rescale it with the leg length, in space and in time, so that accelerations and the Froude number $v^2/gL$, with $L$ the leg length, stay the same~\cite{alexander1983,hof1996}. Each avatar thus performs a dynamically similar version of the motion.

Each avatar then learns one control policy~\cite{schulman2017ppo,musclemimic} that tracks all its references. A rollout enters the dataset only if the avatar follows its reference without falling or tremor (App.~\ref{sec:supp-rollouts}). This yields 45,766 clips and 70.7 hours of movement. Clips are stored at \SI{100}{\hertz}; the benchmark uses them at \SI{20}{\hertz}, the frame rate of HumanML3D~\cite{guo2022}, for which the baselines and the semantic evaluators are designed. 
We will release the dataset for non-commercial research, and the code under Apache 2.0.

\subsection{Can the data be trusted?}
\label{sec:dataset-content}
A simulated dataset is useful only if it behaves like people, so we run three checks.

The forces are consistent with the motion: on average, the feet support exactly the weight of the body, and in body-weight units the peak force barely changes across avatars for a given kind of motion. In newtons it therefore grows in proportion to the mass, as it does in people.

The forces also resemble measured ones. Against the force plates of 211 people in GaitRec~\cite{gaitrec}, the mean stance curves correlate at 0.93 across classes of body mass (Fig.~\ref{fig:data-trust}, left). The differences are systematic: the simulated contact gives a sharper impact, and the avatars push off harder at a higher cadence. We return to this limitation in Sec.~\ref{sec:conclusion}.

Finally, the data contain effects of the body that their construction does not prescribe. The retargeting stretches time uniformly, so it leaves unchanged the fraction of the gait cycle spent on two feet. Yet this fraction grows with the body mass index (Fig.~\ref{fig:data-trust}, right), as observed in people with obesity~\cite{lockhart2019}. The effect comes from the policies, so a model cannot obtain it from a scaling rule. This makes it the most informative test of whether a model has learned how a body moves, and we use it in Sec.~\ref{sec:experiments}.

Because different bodies perform the same motions, the same design also lets us test evaluation itself, which is the subject of the next section.

\section{Which metrics see the body?}
\label{sec:metrics-body}
A motion can be right in itself and wrong for the body that performs it. Before comparing models, we need to know which metrics detect this. \dataset{} allows a direct test with no synthetic perturbation.

\begin{figure*}[t]
  \centering
  \includegraphics[width=\textwidth]{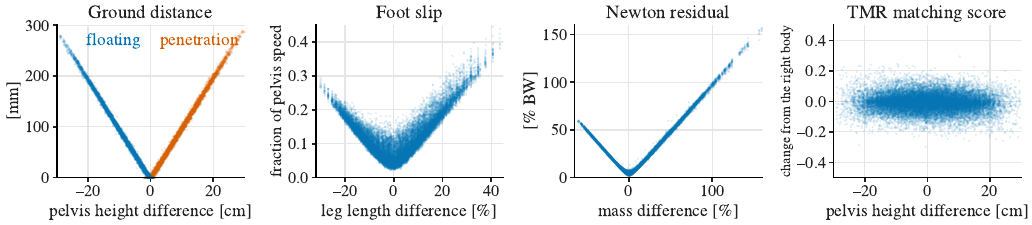}
  \caption{Ground-truth motions and forces evaluated on a body (target) other than the one they were generated for (source). Left to right: \emph{Ground distance} against the difference in pelvis height; \emph{Foot slip}, against the difference in leg length; \emph{Newton residual} against the difference in mass; change of \emph{TMR matching score} against the difference in height.}
  \label{fig:validation}
\end{figure*}

\subsection{The cross-body test}
\label{sec:cross-body}
We take the motion and the forces that the simulator produced for one body, the \emph{source}, and evaluate them on another, the \emph{target}, with its geometry and mass. This is exactly the error of a model whose output is correct, but for another body. We evaluate every pair of bodies on every motion that both executed, about \num{2.2} million evaluations, and relate each score to the mismatch between the two bodies.

The standard semantic metrics~\cite{guo2022,petrovich2023} fail this test. The TMR matching score, the similarity between the embeddings of caption and motion, is \num{0.842} on the right body and \num{0.840} on a wrong one, and it is uncorrelated with the difference in height or mass (Fig.~\ref{fig:val-tmr}). This follows from how they are built: both encoders see the motion on one canonical skeleton, and neither sees the forces. They remain useful for what they measure, the agreement with the caption, and we report them for that purpose. But a physically meaningful benchmark needs other metrics.

\subsection{Physical metrics}
\label{sec:physical-metrics}
We group the metrics by what they need in order to be computed (\cref{tab:metrics}). The kinematic family, in the line of~\cite{yuan2023physdiff,humos}, needs only the motion and the collision geometry of the avatar. On the ground truth, the ground distance is not zero, because the simulator produces contact forces through a few millimetres of interpenetration between the foot and the floor. The dynamic family also uses the forces, and it follows directly from Newton's and Euler's laws, so its optimum is zero rather than the value of the ground truth:
\begin{equation}
  \begin{aligned}
    \mathbf{r}(t) &\;=\; \frac{\mathbf{F}_L + \mathbf{F}_R - m g \hat{\mathbf{z}}
      - m\,\mathbf{a}_G}{m g} , \\
    \boldsymbol{\tau}(t) &\;=\; \frac{1}{m g h}
      \Bigl[\, \textstyle\sum_{k} (\mathbf{c}_k - \mathbf{G}) \times \mathbf{F}_k
      \;-\; \dot{\mathbf{H}}_G \Bigr] .
  \end{aligned}
  \label{eq:residuals}
\end{equation}
Here $\mathbf{F}_L$ and $\mathbf{F}_R$ are the forces on the feet, $m$ is the mass of the avatar, $\mathbf{a}_G$ is the acceleration of its centre of mass $\mathbf{G}$, $\mathbf{c}_k$ is the centre of pressure of foot $k$, $\mathbf{H}_G$ is the angular momentum about $\mathbf{G}$, and $h$ is the rest height of $\mathbf{G}$. On the ground truth, the residuals are not zero either, because they are computed as for a generated sample: the simulator integrates every \SI{2}{\milli\second}, while the accelerations are finite differences between frames \SI{50}{\milli\second} apart. Their value on the ground truth is the floor of the evaluation. The residuals check how much force the ground exerts and where. They say nothing about how the load is shared between the feet, which is what the gait family captures. Finally, the tracking error asks whether the body can perform the motion at all, by executing it with the avatar's own policy.

\begin{table}[t]
  \centering
  \footnotesize
  \caption{Benchmark metrics; definitions in App.~\ref{sec:supp-metrics}.
    $\downarrow$/$\uparrow$: lower/higher is better; $0$: the recorded forces
    score exactly zero; $\approx$GT: closest to the ground truth.}\setlength{\tabcolsep}{4pt}
  \begin{tabularx}{\columnwidth}{@{}l>{\raggedright\arraybackslash}Xc@{}}
    \toprule
    Metric & What it measures & Best \\
    \midrule
    \multicolumn{3}{@{}l}{\textit{Kinematic}} \\
    Ground distance & Height error: floating or penetration & $\downarrow$ \\
    Foot slip & Sliding speed of the slower foot & $\downarrow$ \\
    \midrule
    \multicolumn{3}{@{}l}{\textit{Dynamic}} \\
    Newton residual & Unexplained CoM acceleration & $\downarrow$ \\
    Euler residual & Moment imbalance about the CoM & $\downarrow$ \\
    Negative force & Ground pulling on the feet & $0$ \\
    \midrule
    \multicolumn{3}{@{}l}{\textit{Gait}} \\
    Double support & Share of the gait cycle on both feet & $\approx$GT \\
    Stance RMS & Foot loading over stance vs.\ recorded & $\downarrow$ \\
    DS $\sim$ BMI & Change of double support with build & $\approx$GT \\
    \midrule
    \multicolumn{3}{@{}l}{\textit{Simulation}} \\
    Tracking error & Policy error executing the motion & $\downarrow$ \\
    \midrule
    \multicolumn{3}{@{}l}{\textit{Semantic}} \\
    TMR match & Agreement with the caption & $\uparrow$ \\
    FID-TMR & Distance to the recorded distribution & $\downarrow$ \\
    \bottomrule
  \end{tabularx}
    \vspace{-0.5cm}
  \label{tab:metrics}
\end{table}

\subsection{What each metric reads}
\label{sec:metric-reads}
Applying the same test to these metrics shows that each one reads a single property of the body, in proportion to the size of the error (Fig.~\ref{fig:validation}). The ground distance reads height: it grows almost one-to-one with the difference in pelvis height, reaching \SI{81}{\milli\meter} on average across pairs of different bodies. The foot slip reads leg length, because a longer leg takes a longer step while the pelvis still advances as on the source. The Newton residual reads mass, so that forces generated for a body \SI{20}{\percent} heavier give a residual of about \SI{20}{\percent}. Ground distance and Newton residual do not react to each other's property. The Euler residual responds to the position of the centres of pressure (App.~\ref{sec:supp-validation}).

Swapping bodies does not change when the feet are loaded, so we test the gait metrics separately, by delaying the transfer of weight between the feet while keeping the motion and the total force. The Newton residual does not change, by construction, and the Euler residual barely moves. Only double support and stance RMS respond. This is why a physical benchmark needs all three families: as Sec.~\ref{sec:exp-forces} shows, a model can have excellent residuals and a wrong gait.

\section{A benchmark for motion and forces}
\label{sec:method}
With data and validated metrics in hand, we can pose the task and set the first baselines for it.

\subsection{Task}
\label{sec:task}
\label{sec:representation}
A sample has four parts: a caption $c$, a body $\mathbf{b}$, the motion $\mathbf{q}$ of that body, and for every frame the force $\mathbf{F}$ and centre of pressure $\mathbf{p}$ of each foot. We generate the generalised coordinates of the avatar rather than the joint positions of a generic skeleton, because they tie the motion to the body: the same coordinates on two avatars give two different poses in space. The body is a vector $\mathbf{b} = (\beta, g)$, with the shape parameters and the sex.

The complete task is to generate the motion and the contact from the caption and the body. We approach it in three settings, each adding one element to the previous one:
\begin{enumerate}
  \item Text to motion, $c \rightarrow \mathbf{q}$, as in the literature. The model does not know the body, and its output is placed on the avatar of the test sample.
  \item Text and body to motion, $(c, \mathbf{b}) \rightarrow \mathbf{q}$. The model knows which body must perform the motion.
  \item Text and body to motion and forces, $(c, \mathbf{b}) \rightarrow (\mathbf{q}, \mathbf{F}, \mathbf{p})$. The model also generates the contact, without receiving any measured force.
\end{enumerate}
All models work on the same per-frame representation of pose, forces and centres of pressure, at \SI{20}{\hertz} (App.~\ref{sec:supp-representation}).

\subsection{Adapted baselines}
\label{sec:baselines}
We adapt four text-to-motion models, chosen to span the main families of generators, and change them as little as possible: MDM~\cite{tevet2023mdm}, a diffusion model on the motion sequence; MARDM~\cite{mardm}, masked autoregression on continuous latents; MotionGPT3~\cite{motiongpt3}, a language model with a motion branch; and Shape My Moves~\cite{shapemymoves}, a language model on discrete motion tokens. Each is trained from scratch in three variants, one per setting: pose only; with $\mathbf{b}$ added to the conditioning (\emph{+ Body}); and with the force channels appended to the pose (\emph{+ Body + Forces}). In the last variant, the forces are learned through the reconstruction loss of each model alone, with no term that ties them to the motion. Shape My Moves receives a textual description of the body by design, so it has some information on the body even in the first setting.

\subsection{\ours: a reference for the complete task}
\label{sec:ours}

\begin{figure}[t]
  \centering
  \includegraphics[width=\linewidth]{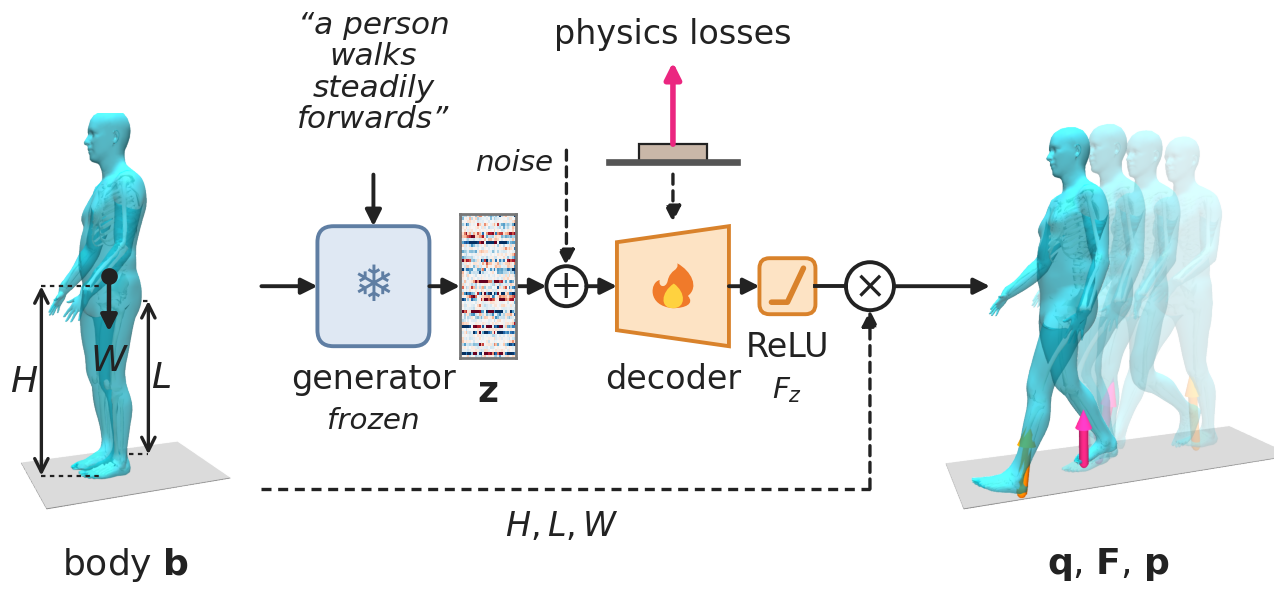}
  \caption{\textbf{\ours}: the generator of MARDM, frozen, turns the caption and the body $\mathbf{b}$ into a latent $\mathbf{z}$; only the decoder is retrained, with physical losses on the motion and the forces it decodes. Its output is multiplied by the standing pelvis height $H$, the leg length $L$ and the weight $W$ of the body, computed from $\mathbf{b}$ alone, and becomes the motion $\mathbf{q}$, the ground-reaction forces $\mathbf{F}$ and the centres of pressure $\mathbf{p}$ of that body.}
  \label{fig:poseforce}
\end{figure}

These baselines say what happens when forces are simply added to a model, so we also need a reference for what physical losses can achieve. We start from MARDM, whose forces pass the weight between the feet as the recorded ones do, but which pulls on the feet and lets them slide. The error does not come from its autoencoder, which recovers the ground truth when it decodes the latents of recorded clips. It comes from the generated latents, which are imprecise, and from the decoder, which turns this imprecision into sliding feet and pulling forces.

\ours{} (Fig.~\ref{fig:poseforce}) therefore keeps the generator and encoder of MARDM + Body + Forces and retrains only the decoder, of which three things are asked. \emph{It must be robust to imprecise latents}: the decoder learns to reconstruct the clean window from a latent with Gaussian noise added, at a level above the deviation of the generated latents. \emph{It must know how large the body is}: the height and the displacement of the pelvis and the forces are decoded in units of the body, its standing pelvis height $H$, leg length $L$ and weight $W$, all computed from $\mathbf{b}$ alone, so that a body the generator has never seen is placed on the floor and loaded in proportion to its weight. \emph{It must obey the laws it is evaluated with}: physical losses on the decoded motion and forces, computed through a differentiable forward kinematics of the avatar, penalise a force on a foot that is not on the ground, a body that enters the floor by more than a centimetre, a force where the recorded one is zero, a loaded foot that slides, and the Newton and Euler residuals of Sec.~\ref{sec:physical-metrics}. The vertical force passes through a ReLU at the output, so the ground cannot pull by construction; the losses, their weights and the training are detailed in App.~\ref{sec:supp-ours}.

\section{What do current models learn about the body?}
\label{sec:experiments}
We organise the results as five questions, moving from the body as an input to forces, responses to the body, and finally bodies never seen in training.

\paragraph{Setup.} We split the dataset by source motion: all the executions of a motion fall in the same split, so the test measures generalisation to new motions and captions. Every model is trained from scratch on the training split, following its published recipe.

\subsection{What does knowing the body change?}
\label{sec:exp-body}

\begin{table}[t]
\centering
\small
\caption{Each model without and with the body as an input. Ground truth: the recorded test motions. The motion generated without the body is placed on the avatar of the test sample. $^\dagger$Shape My Moves receives a textual description of the body by design, also in its first row. FID-TMR in Tab.~\ref{tab:supp-body-controls}.}
\setlength{\tabcolsep}{2.5pt}
\resizebox{\columnwidth}{!}{\begin{tabular}{lrrrr}
\toprule
 & \multicolumn{2}{c}{Kinematic} & Sim. & Semantic \\
\cmidrule(lr){2-3} \cmidrule(lr){4-4} \cmidrule(lr){5-5}
Model & Ground & Slip & Tracking & TMR match. \\
 & [mm] $\downarrow$ & [cm/s] $\downarrow$ & [mm] $\downarrow$ & $\uparrow$ \\
\midrule
Ground truth & 3.8 & 2.8 & 23.6 & 0.845 \\
\midrule
MDM~\cite{tevet2023mdm} & 83.3 & 8.9 & 59.1 & 0.786 \\
\quad + Body & 4.3 & 8.0 & 35.1 & 0.778 \\
\addlinespace
MARDM~\cite{mardm} & 77.3 & 16.2 & 55.5 & 0.793 \\
\quad + Body & 5.6 & 14.6 & 31.2 & 0.791 \\
\addlinespace
MotionGPT3~\cite{motiongpt3} & 79.5 & 9.6 & 52.0 & 0.767 \\
\quad + Body & 6.0 & 8.5 & 29.0 & 0.786 \\
\addlinespace
Shape My Moves$^\dagger$~\cite{shapemymoves} & 10.5 & 6.0 & 25.4 & 0.783 \\
\quad + Body & 9.4 & 5.9 & 26.9 & 0.792 \\
\bottomrule
\end{tabular}}
\vspace{-0.2cm}
\label{tab:exp-body}
\end{table}

Knowing the body fixes its height, and little else (\cref{tab:exp-body}). Without it, the three models that receive no information on the body float above the floor or sink into it by about \SI{8}{\centi\meter}, the value that Sec.~\ref{sec:metric-reads} predicts for a correct motion placed on a random body. Simple corrections do not recover this: rescaling the pelvis height or shifting the motion to the floor still leaves an error well above that of a model given the body, because the height is wrong by different amounts across clips and within them (App.~\ref{sec:supp-body-controls}).

With the body, the ground distance falls close to the ground truth in all four models, which differ in everything else: the effect comes from the input, not the architecture. The generated motions of the three models that otherwise receive no information on the body also become easier to execute in simulation, as the tracking error shows. The foot slip, however, barely improves and stays two to five times that of the ground truth: the body vector corrects the height of the body, not the contact of the feet.

The semantic metrics register none of this, as the test of Sec.~\ref{sec:cross-body} predicts. Judged by them alone, models without the body would look as good as those with it.

\subsection{Can models generate forces with the motion?}
\label{sec:exp-forces}

\begin{table*}[t]
\centering
\small
\caption{Models that generate motion and forces from text and body. In bold the best model of each column; for the double support and its slope against the body mass index, the closest to the ground truth. Stance RMS: difference between the mean vertical force of a foot over its stance, for the model and for the ground truth. DS $\sim$ BMI: slope of the double support against the body mass index, in percentage points per unit.}
\setlength{\tabcolsep}{3pt}
\resizebox{\textwidth}{!}{\begin{tabular}{lrrrrrrrrrrr}
\toprule
 & \multicolumn{3}{c}{Dynamic} & \multicolumn{3}{c}{Gait} & \multicolumn{2}{c}{Kinematic} & Sim. & \multicolumn{2}{c}{Semantic} \\
\cmidrule(lr){2-4} \cmidrule(lr){5-7} \cmidrule(lr){8-9} \cmidrule(lr){10-10} \cmidrule(lr){11-12}
Model & Newton & Euler & Neg. force & Double supp. & Stance RMS & DS $\sim$ BMI & Ground & Slip & Tracking & FID-TMR & TMR match. \\
 & [\% BW] $\downarrow$ & $\downarrow$ & [\textperthousand\ BW] $\downarrow$ & [\%] $\approx$ GT & [\% BW] $\downarrow$ & $\approx$ GT & [mm] $\downarrow$ & [cm/s] $\downarrow$ & [mm] $\downarrow$ & $\downarrow$ & $\uparrow$ \\
\midrule
Ground truth & 4.8 & 1.82 & 0.00 & 27.5 & 0.0 & 0.39 & 3.8 & 2.8 & 23.6 & 0.000 & 0.845 \\
\midrule
MDM~\cite{tevet2023mdm} & 5.4 & 1.85 & 1.22 & 60.3 & 23.2 & $-0.02$ & 4.3 & 9.5 & 33.9 & 0.042 & 0.772 \\
MARDM~\cite{mardm} & 6.5 & 2.65 & 1.43 & 29.3 & 1.3 & \textbf{0.37} & 5.7 & 13.4 & 31.6 & \textbf{0.035} & 0.793 \\
MotionGPT3~\cite{motiongpt3} & 6.8 & 2.26 & 3.03 & 31.1 & 2.5 & 0.31 & 7.5 & 11.5 & 32.8 & 0.044 & 0.784 \\
Shape My Moves~\cite{shapemymoves} & 6.9 & 2.54 & 2.04 & 30.2 & 2.1 & 0.28 & 9.7 & 6.7 & \textbf{25.6} & 0.052 & 0.787 \\
\midrule
\ours & \textbf{4.8} & \textbf{1.83} & \textbf{0.00} & \textbf{27.5} & \textbf{1.0} & \textbf{0.37} & \textbf{4.2} & \textbf{5.2} & 28.2 & 0.036 & \textbf{0.794} \\
\bottomrule
\end{tabular}}
\label{tab:exp-forces}
\end{table*}

\begin{figure*}[t]
\centering
\includegraphics[width=\textwidth]{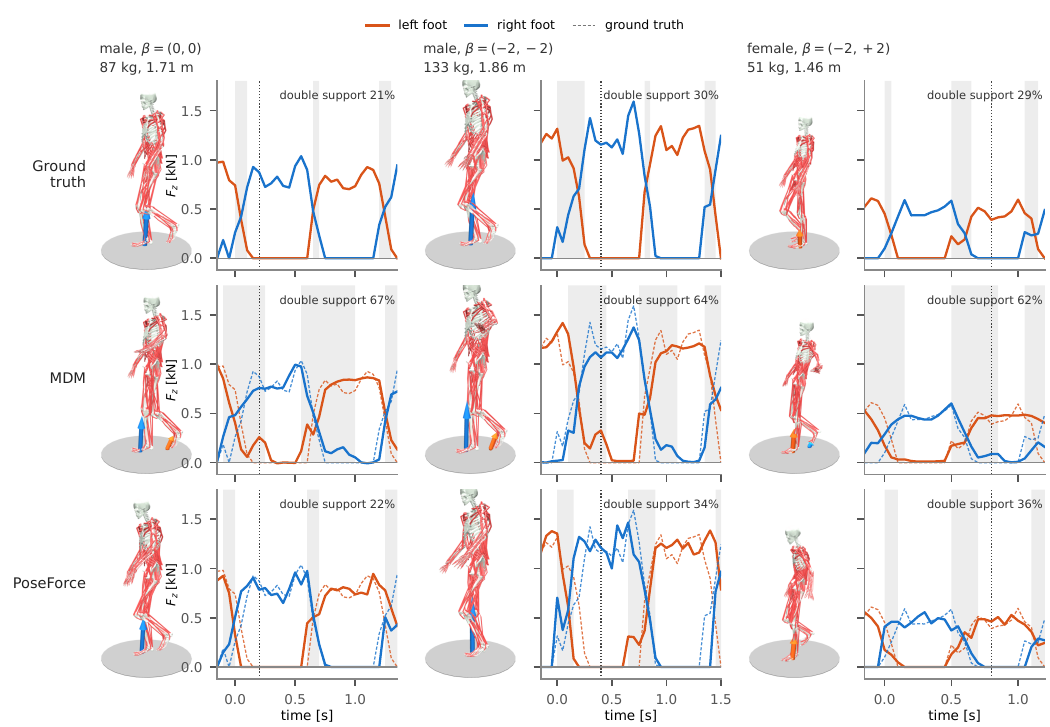}
\caption{Double support, qualitatively: one test walk on three bodies (columns), recorded and generated with its forces by MDM and by \ours{} (rows). Vertical force of each foot in kilonewtons, on the same scale for the three bodies. Grey: frames in which both feet are loaded. MDM keeps both feet loaded for most of the cycle; \ours{} brings the double support back near that of the recorded data (dashed). Details in App.~\ref{sec:supp-qual}.}
\label{fig:supp-gait-mdm}
\end{figure*}

Generating forces of the right size turns out to be easy, while generating a correct contact is not (\cref{tab:exp-forces}). The adapted models come within one or two points of the Newton residual of the ground truth, whereas the wrong body in Sec.~\ref{sec:metric-reads} costs far more. Yet all of them produce negative vertical forces where the data have none, and their feet keep slipping. Adding the forces also makes the motion slightly worse in three of the four models.

The gait metrics order the models differently from the residuals. MARDM, MotionGPT3 and Shape My Moves pass the weight between the feet much as the recorded forces do. MDM has the lowest residuals of the four, yet it keeps both feet loaded for more than twice as long as the ground truth (Fig.~\ref{fig:supp-gait-mdm}). Neither residual detects this, since the Newton residual sees only the sum of the two forces. This is why the gait family is needed.

\ours{} keeps the gait of its generator and changes the physics. The ground no longer pulls on the feet, by construction. The foot slip falls by \SI{60}{\percent} from MARDM, and both residuals reach the level of the ground truth, below which they no longer separate models. The ablation in App.~\ref{sec:supp-ablation} attributes these gains: robustness to noisy latents alone lowers the slip, the physical losses bring down the residuals, and the rectification removes the pulling forces. The semantic metrics match those of MARDM, so these gains do not cost agreement with the text.

\subsection{Does the output respond to the body?}
\label{sec:exp-response}

The tables average over the bodies, so we now fix the caption and ask whether the output changes with the body as the recorded clips do. Two effects follow almost automatically. The distance covered grows with leg length in every model that receives the body, and the peak force in newtons grows with the mass. Both come from the scaling of the motion and from the mass, so they say little about what a model has learned (App.~\ref{sec:supp-response}).

The informative test is the effect that construction does not prescribe: the growth of double support with body mass index (Sec.~\ref{sec:dataset-content}). MARDM, MotionGPT3 and Shape My Moves reproduce most of the recorded slope, \ours{} keeps the level of MARDM, and MDM shows none of it ($-0.02$), as expected from a model that keeps the trailing foot loaded (\cref{tab:exp-forces}). Models can thus learn how build changes gait, not only how large the forces are. Forces, however, could also be added to a generated motion afterwards; the next section asks what that alternative requires.

\begin{table*}[t]
\centering
\small
\caption{Models that generate motion and forces, on the test motions of the training bodies (train) and of \num{24} new bodies, eight at each distance from the centre of the grid, $\lvert\beta_0\rvert = \lvert\beta_1\rvert \in \{0.5, 1.5, 2.5\}$, four per sex. Each value on the new bodies is the mean over the eight bodies; in bold the best model of each column. The bodies at $\pm0.5$ and $\pm1.5$ lie inside the training grid, those at $\pm2.5$ outside it.}
\setlength{\tabcolsep}{6.9pt}
{\begin{tabular}{lrrrrrrrrrrrr}
\toprule
 & \multicolumn{4}{c}{Ground [mm] $\downarrow$} & \multicolumn{4}{c}{Newton [\% BW] $\downarrow$} & \multicolumn{4}{c}{Euler $\downarrow$} \\
\cmidrule(lr){2-5}\cmidrule(lr){6-9}\cmidrule(lr){10-13}
Model & train & $\pm0.5$ & $\pm1.5$ & $\pm2.5$ & train & $\pm0.5$ & $\pm1.5$ & $\pm2.5$ & train & $\pm0.5$ & $\pm1.5$ & $\pm2.5$ \\
\midrule
MDM~\cite{tevet2023mdm} & 4.26 & 11.95 & 6.48 & 28.31 & 5.4 & 8.1 & 6.3 & 8.2 & 1.85 & 1.85 & 1.92 & \textbf{2.05} \\
MARDM~\cite{mardm} & 5.65 & 5.57 & 5.58 & 29.54 & 6.5 & 6.3 & 6.6 & 12.6 & 2.65 & 2.56 & 2.72 & 3.14 \\
MotionGPT3~\cite{motiongpt3} & 7.46 & 21.08 & 19.38 & 23.06 & 6.8 & 9.5 & 8.5 & 8.3 & 2.26 & 2.25 & 2.29 & 2.40 \\
Shape My Moves~\cite{shapemymoves} & 9.71 & 8.88 & 13.82 & 14.67 & 6.9 & 7.0 & 7.1 & 10.1 & 2.54 & 2.46 & 2.61 & 2.98 \\
\midrule
\ours & \textbf{4.17} & \textbf{4.04} & \textbf{4.00} & \textbf{5.71} & \textbf{4.8} & \textbf{4.7} & \textbf{4.9} & \textbf{5.3} & \textbf{1.83} & \textbf{1.74} & \textbf{1.86} & 2.24 \\
\bottomrule
\end{tabular}}
\label{tab:exp-newbodies}
\end{table*}

\subsection{Generate the forces, or estimate them afterwards?}
\label{sec:learn-estimate}

\begin{figure}[t]
\centering
\includegraphics[width=\linewidth]{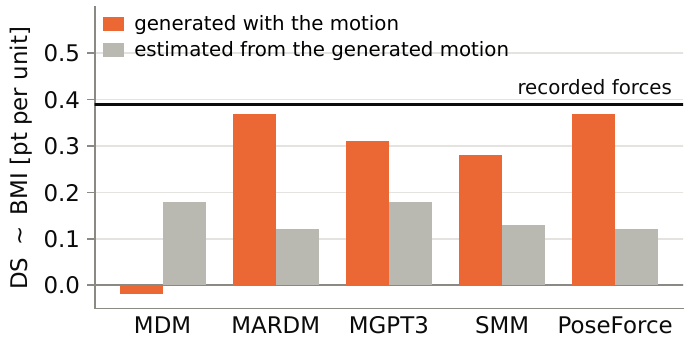}
\caption{Generating the forces with the motion against estimating them afterwards. Slope of the double support against the body mass index, for the forces generated by each model and for the two-stage pipeline built on the same model (its + Body variant followed by the retrained GroundLinkNet).}
\label{fig:exp-estimate}
\end{figure}

A natural alternative to the third setting is to generate the motion alone and estimate the forces from it. The alternative does not escape the data problem that motivates this paper: an estimator must learn from forces paired with motions and bodies, and such recordings are scarce. The published estimators~\cite{groundlink,ren2008} do not divide the weight between the feet correctly on our data, even from the recorded motion (App.~\ref{sec:supp-estimate}). Retrained on \dataset{} with the pose and the body as inputs, GroundLinkNet~\cite{groundlink} reaches residuals at the level of the recorded forces, but its gait metrics stay behind: even from the recorded motion, it recovers only part of the effect of the body on the double support, a slope of \num{0.23} against the \num{0.39} of the recorded forces (App.~\ref{sec:supp-estimate}). Estimation thus needs the same factorial data that generation is trained on, and the data alone do not make it complete.

Given that estimator, the benchmark can compare the two pipelines. On the residuals the two-stage pipeline loses nothing: estimated forces follow the motion closely. It loses on the gait. For MARDM, MotionGPT3 and Shape My Moves, the forces generated with the motion keep more of the recorded slope of double support against body mass index than the same model followed by the estimator. The paired difference excludes zero (Fig.~\ref{fig:exp-estimate}). MDM is the exception: its generated forces have the gait error of Sec.~\ref{sec:exp-forces}. The reason lies in what each pipeline returns. At \SI{20}{\hertz} a double support lasts about five frames, so the motion does not fix when the load passes from one foot to the other. A regressor fills this gap with the average of the transfers compatible with the motion it sees, and the average flattens the effect of the body; giving it the body as an input does not help (App.~\ref{sec:supp-estimate}). A model that generates the forces with the motion, instead, samples one transfer from what it learned for that body.

\subsection{What happens on new bodies?}
\label{sec:exp-newbodies}
All results so far use bodies seen in training, and a model can place them on the floor without having learned how height follows from shape. We test this on \num{24} new bodies, half a step from their nearest training body: some lie inside the grid and some outside it, shorter or taller than every training body of their sex (Fig.~\ref{fig:supp-body-grid}). They have no simulated motion, so we report only the metrics that need the avatar.

Inside the grid, the generated forces still follow the mass of the new body in every model (\cref{tab:exp-newbodies}). The ground distance separates the models: MARDM stays at its training level, MDM moves between \num{6} and \SI{12}{\milli\meter}, Shape My Moves degrades gradually, and MotionGPT3 fails already at the smallest distance. Outside the grid every adapted model degrades, and the error has a sign: the motion floats on the shorter bodies and sinks on the taller ones (App.~\ref{sec:supp-newbodies}). \ours{} stays closest to the floor and keeps the lowest Newton residual.

\section{Conclusions and limitations}
\label{sec:conclusion}

We set out to fill three gaps on the way to physically meaningful text-to-motion generation. \dataset{} provides the missing data, with forces from simulation rather than force plates: because different bodies perform the same motions, the effect of the body can be separated from the motion. That design shows that the usual semantic metrics do not see whether a motion fits its body, and it validates metrics that do. On the resulting benchmark, current models learn the height of the body and the size of its forces when they receive it, but not the contact of the feet. Not all of them learn how build changes gait, estimating the forces afterwards recovers less of it, and they do not generalise the height of a body beyond the training grid. \ours{} shows that retraining only the decoder of a pretrained generator can close most of the gap in contact and bring the balance of forces to the level of the recorded data.

These results have clear limits. The forces come from a simulator: they agree with measured forces in shape and in how they scale with mass, but the avatars push off harder and at a higher cadence. Simulation also sets the cost of the data: muscle-actuated control is slow to train, so the dataset covers locomotion only, the repertoire of the policies we start from, and the new bodies have no simulated motion. Each configuration was trained once. Faster control, for a wider repertoire and for new bodies, is the natural next step.

{
    \small
    \bibliographystyle{ieeenat_fullname}
    \bibliography{main}

\begin{thebibliography}{59}
\providecommand{\natexlab}[1]{#1}
\providecommand{\url}[1]{\texttt{#1}}
\expandafter\ifx\csname urlstyle\endcsname\relax
  \providecommand{\doi}[1]{doi: #1}\else
  \providecommand{\doi}{doi: \begingroup \urlstyle{rm}\Url}\fi

\bibitem[Al-Hafez et~al.(2023)Al-Hafez, Zhao, Peters, and Tateo]{locomujoco}
F. Al-Hafez, G. Zhao, J. Peters, and D. Tateo.
\newblock {LocoMuJoCo}: A comprehensive imitation learning benchmark for
  locomotion.
\newblock In \emph{6th Robot Learning Workshop at NeurIPS}, 2023.

\bibitem[Alexander(1984)]{alexander1983}
R.~McN. Alexander.
\newblock The gaits of bipedal and quadrupedal animals.
\newblock \emph{The International Journal of Robotics Research}, 3\penalty0
  (2):\penalty0 49--59, 1984.

\bibitem[Araujo et~al.(2025)Araujo, Ze, Xu, Wu, and Liu]{gmr}
J.~P. Araujo, Y. Ze, P. Xu, J. Wu, and C.~K. Liu.
\newblock Retargeting matters: General motion retargeting for humanoid motion
  tracking.
\newblock \emph{arXiv preprint arXiv:2510.02252}, 2025.

\bibitem[Caggiano et~al.(2022)Caggiano, Wang, Durandau, Sartori, and
  Kumar]{myosuite}
V. Caggiano, H. Wang, G. Durandau, M. Sartori, and V. Kumar.
\newblock {MyoSuite}: A contact-rich simulation suite for musculoskeletal motor
  control.
\newblock In \emph{Learning for Dynamics and Control Conference}, pages
  492--507, 2022.

\bibitem[Chen et~al.(2023)Chen, Jiang, Liu, Huang, Fu, Chen, and
  Yu]{chen2023mld}
X. Chen, B. Jiang, W. Liu, Z. Huang, B. Fu, T. Chen, and G. Yu.
\newblock Executing your commands via motion diffusion in latent space.
\newblock In \emph{IEEE/CVF Conference on Computer Vision and Pattern
  Recognition (CVPR)}, 2023.

\bibitem[Dao et~al.(2026)Dao, Tran, Zhang, Liu, and Cui]{beyondmotionpattern}
A. Dao, M. Tran, Y. Zhang, X. Liu, and Z. Cui.
\newblock Beyond motion patterns: An empirical study of physical forces for
  human motion understanding.
\newblock In \emph{IEEE/CVF Conference on Computer Vision and Pattern
  Recognition Workshops (CVPRW)}, 2026.

\bibitem[Dasgupta et~al.(2026)Dasgupta, Kim, Yeo, and Chang]{simforce}
E. Dasgupta, B. Kim, S.~H. Yeo, and H.~J. Chang.
\newblock {SimForce}: Force and surface electromyography from full body video
  with graph neural nets.
\newblock In \emph{IEEE/CVF Winter Conference on Applications of Computer
  Vision (WACV)}, 2026.

\bibitem[de~Leva(1996)]{deleva1996}
P. de Leva.
\newblock Adjustments to {Zatsiorsky-Seluyanov}'s segment inertia parameters.
\newblock \emph{Journal of Biomechanics}, 29\penalty0 (9):\penalty0 1223--1230,
  1996.

\bibitem[Delp et~al.(2007)Delp, Anderson, Arnold, Loan, Habib, John,
  Guendelman, and Thelen]{delp2007opensim}
S.~L. Delp, F.~C. Anderson, A.~S. Arnold, P. Loan, A. Habib, C.~T. John, E.
  Guendelman, and D.~G. Thelen.
\newblock {OpenSim}: Open-source software to create and analyze dynamic
  simulations of movement.
\newblock \emph{IEEE Transactions on Biomedical Engineering}, 54\penalty0
  (11):\penalty0 1940--1950, 2007.

\bibitem[Guo et~al.(2022)Guo, Zou, Zuo, Wang, Ji, Li, and Cheng]{guo2022}
C. Guo, S. Zou, X. Zuo, S. Wang, W. Ji, X. Li, and L. Cheng.
\newblock Generating diverse and natural {3D} human motions from text.
\newblock In \emph{IEEE/CVF Conference on Computer Vision and Pattern
  Recognition (CVPR)}, pages 5152--5161, 2022.

\bibitem[Guo et~al.(2024)Guo, Mu, Javed, Wang, and Cheng]{guo2024momask}
C. Guo, Y. Mu, M.~G. Javed, S. Wang, and L. Cheng.
\newblock {MoMask}: Generative masked modeling of {3D} human motions.
\newblock In \emph{IEEE/CVF Conference on Computer Vision and Pattern
  Recognition (CVPR)}, 2024.

\bibitem[Han et~al.(2025)Han, Liang, Tang, Cheng, Liu, and Huang]{reindiffuse}
G. Han, M. Liang, J. Tang, Y. Cheng, W. Liu, and S. Huang.
\newblock {ReinDiffuse}: Crafting physically plausible motions with reinforced
  diffusion model.
\newblock In \emph{IEEE/CVF Winter Conference on Applications of Computer
  Vision}, pages 2218--2227, 2025.

\bibitem[Han et~al.(2023)Han, Senderling, To, Kumar, Whiting, and
  Saito]{groundlink}
X. Han, B. Senderling, S. To, D. Kumar, E. Whiting, and J. Saito.
\newblock {GroundLink}: A dataset unifying human body movement and ground
  reaction dynamics.
\newblock In \emph{SIGGRAPH Asia 2023 Conference Papers}, 2023.

\bibitem[Heusel et~al.(2017)Heusel, Ramsauer, Unterthiner, Nessler, and
  Hochreiter]{heusel2017}
M. Heusel, H. Ramsauer, T. Unterthiner, B. Nessler, and S. Hochreiter.
\newblock {GANs} trained by a two time-scale update rule converge to a local
  {Nash} equilibrium.
\newblock In \emph{Advances in Neural Information Processing Systems
  (NeurIPS)}, 2017.

\bibitem[Hill(1938)]{hill1938}
A.~V. Hill.
\newblock The heat of shortening and the dynamic constants of muscle.
\newblock \emph{Proceedings of the Royal Society B}, 126\penalty0
  (843):\penalty0 136--195, 1938.

\bibitem[Hof(1996)]{hof1996}
A.~L. Hof.
\newblock Scaling gait data to body size.
\newblock \emph{Gait \& Posture}, 4\penalty0 (3):\penalty0 222--223, 1996.

\bibitem[Horsak et~al.(2020)Horsak, Slijepcevic, Raberger, Schwab, Worisch, and
  Zeppelzauer]{gaitrec}
B. Horsak, D. Slijepcevic, A.-M. Raberger, C. Schwab, M. Worisch, and M.
  Zeppelzauer.
\newblock {GaitRec}, a large-scale ground reaction force dataset of healthy and
  impaired gait.
\newblock \emph{Scientific Data}, 7:\penalty0 143, 2020.

\bibitem[Huang et~al.(2024)Huang, Yang, Luo, Wang, Xu, Zhang, Zhang, and
  Peng]{huang2024stablemofusion}
Y. Huang, H. Yang, C. Luo, Y. Wang, S. Xu, Z. Zhang, M. Zhang, and J. Peng.
\newblock {StableMoFusion}: Towards robust and efficient diffusion-based motion
  generation framework.
\newblock \emph{arXiv preprint arXiv:2405.05691}, 2024.

\bibitem[Janssen et~al.(2000)Janssen, Heymsfield, Wang, and Ross]{janssen2000}
I. Janssen, S.~B. Heymsfield, Z.~M. Wang, and R. Ross.
\newblock Skeletal muscle mass and distribution in 468 men and women aged
  18--88 yr.
\newblock \emph{Journal of Applied Physiology}, 89\penalty0 (1):\penalty0
  81--88, 2000.

\bibitem[Jia et~al.(2026)Jia, Li, Mittal, Tang, Guo, Wang, Rehg, Tao, and
  An]{iam}
W. Jia, Z. Li, A. Mittal, C. Tang, C. Guo, L. Wang, J.~M. Rehg, L. Tao, and S.
  An.
\newblock {IAM}: Identity-aware human motion and shape joint generation.
\newblock \emph{arXiv preprint arXiv:2604.25164}, 2026.

\bibitem[Keller et~al.(2023)Keller, Werling, Shin, Delp, Pujades, Liu, and
  Black]{skel}
M. Keller, K. Werling, S. Shin, S. Delp, S. Pujades, C.~K. Liu, and M.~J.
  Black.
\newblock From skin to skeleton: Towards biomechanically accurate {3D} digital
  humans.
\newblock \emph{ACM Trans. Gr.}, 42\penalty0 (6), 2023.

\bibitem[Keller et~al.(2024)Keller, Arora, Dakri, Chandhok, Machann, Fritsche,
  Black, and Pujades]{hit}
M. Keller, V. Arora, A. Dakri, S. Chandhok, J. Machann, A. Fritsche, M.~J.
  Black, and S. Pujades.
\newblock {HIT}: Estimating internal human implicit tissues from the body
  surface.
\newblock In \emph{IEEE/CVF Conference on Computer Vision and Pattern
  Recognition (CVPR)}, pages 3480--3490, 2024.

\bibitem[Lee et~al.(2019)Lee, Park, Lee, and Lee]{lee2019scalable}
S. Lee, M. Park, K. Lee, and J. Lee.
\newblock Scalable muscle-actuated human simulation and control.
\newblock \emph{ACM Trans. Gr.}, 38\penalty0 (4), 2019.
\newblock Article 73.

\bibitem[Li et~al.(2026)Li, Wang, Ziliotto, Simos, Kovecses, Durandau, and
  Mathis]{musclemimic}
C. Li, C. Wang, B. Ziliotto, M. Simos, J. Kovecses, G. Durandau, and A. Mathis.
\newblock Towards embodied {AI} with {MuscleMimic}: Unlocking full-body
  musculoskeletal motor learning at scale.
\newblock \emph{arXiv preprint arXiv:2603.25544}, 2026.

\bibitem[Liao et~al.(2025)Liao, Zhou, Shen, Huang, Mitra, Huang, and
  Bhattacharya]{shapemymoves}
T.-H. Liao, Y. Zhou, Y. Shen, C.-H.~P. Huang, S. Mitra, J.-B. Huang, and U.
  Bhattacharya.
\newblock {Shape My Moves}: Text-driven shape-aware synthesis of human motions.
\newblock In \emph{IEEE/CVF Conference on Computer Vision and Pattern
  Recognition (CVPR)}, pages 1917--1928, 2025.

\bibitem[Liu et~al.(2025)Liu, Liang, Lin, Hou, Li, and Lu]{imdy}
X. Liu, J. Liang, Z. Lin, H. Hou, Y.-L. Li, and C. Lu.
\newblock {ImDy}: Human inverse dynamics from imitated observations.
\newblock In \emph{International Conference on Learning Representations
  (ICLR)}, 2025.

\bibitem[Lockhart et~al.(2019)Lockhart, Frames, Soangra, and
  Lieberman]{lockhart2019}
T.~E. Lockhart, C.~W. Frames, R. Soangra, and A. Lieberman.
\newblock Effects of obesity and fall risk on gait and posture of
  community-dwelling older adults.
\newblock \emph{International Journal of Prognostics and Health Management},
  10\penalty0 (1), 2019.

\bibitem[Loper et~al.(2015)Loper, Mahmood, Romero, Pons-Moll, and Black]{smpl}
M. Loper, N. Mahmood, J. Romero, G. Pons-Moll, and M.~J. Black.
\newblock {SMPL}: A skinned multi-person linear model.
\newblock \emph{ACM Trans. Gr.}, 34\penalty0 (6), 2015.
\newblock Article 248.

\bibitem[Luo et~al.(2023)Luo, Cao, Winkler, Kitani, and Xu]{luo2023phc}
Z. Luo, J. Cao, A. Winkler, K. Kitani, and W. Xu.
\newblock Perpetual humanoid control for real-time simulated avatars.
\newblock In \emph{IEEE/CVF International Conference on Computer Vision
  (ICCV)}, 2023.

\bibitem[Mahmood et~al.(2019)Mahmood, Ghorbani, Troje, Pons-Moll, and
  Black]{amass}
N. Mahmood, N. Ghorbani, N.~F. Troje, G. Pons-Moll, and M.~J. Black.
\newblock {AMASS}: Archive of motion capture as surface shapes.
\newblock In \emph{IEEE/CVF International Conference on Computer Vision
  (ICCV)}, pages 5442--5451, 2019.

\bibitem[Meng et~al.(2025)Meng, Xie, Peng, Han, and Jiang]{mardm}
Z. Meng, Y. Xie, X. Peng, Z. Han, and H. Jiang.
\newblock Rethinking diffusion for text-driven human motion generation:
  Redundant representations, evaluation, and masked autoregression.
\newblock In \emph{IEEE/CVF Conference on Computer Vision and Pattern
  Recognition (CVPR)}, pages 27859--27871, 2025.

\bibitem[Millard et~al.(2013)Millard, Uchida, Seth, and Delp]{millard2013}
M. Millard, T. Uchida, A. Seth, and S.~L. Delp.
\newblock Flexing computational muscle: Modeling and simulation of
  musculotendon dynamics.
\newblock \emph{Journal of Biomechanical Engineering}, 135\penalty0 (2), 2013.

\bibitem[Miller et~al.(1993)Miller, MacDougall, Tarnopolsky, and
  Sale]{miller1993}
A.~E. Miller, J.~D. MacDougall, M.~A. Tarnopolsky, and D.~G. Sale.
\newblock Gender differences in strength and muscle fiber characteristics.
\newblock \emph{European Journal of Applied Physiology and Occupational
  Physiology}, 66\penalty0 (3):\penalty0 254--262, 1993.

\bibitem[Mourot et~al.(2022)Mourot, Hoyet, Le~Clerc, and
  Hellier]{underpressure}
L. Mourot, L. Hoyet, F. Le~Clerc, and P. Hellier.
\newblock {UnderPressure}: Deep learning for foot contact detection, ground
  reaction force estimation and footskate cleanup.
\newblock \emph{Computer Graphics Forum}, 41\penalty0 (8):\penalty0 195--206,
  2022.

\bibitem[Peng et~al.(2018)Peng, Abbeel, Levine, and van~de
  Panne]{peng2018deepmimic}
X.~B. Peng, P. Abbeel, S. Levine, and M. van~de Panne.
\newblock {DeepMimic}: Example-guided deep reinforcement learning of
  physics-based character skills.
\newblock \emph{ACM Trans. Gr.}, 37\penalty0 (4), 2018.

\bibitem[Peng et~al.(2021)Peng, Ma, Abbeel, Levine, and Kanazawa]{peng2021amp}
X.~B. Peng, Z. Ma, P. Abbeel, S. Levine, and A. Kanazawa.
\newblock {AMP}: Adversarial motion priors for stylized physics-based character
  control.
\newblock \emph{ACM Trans. Gr.}, 40\penalty0 (4):\penalty0 1--20, 2021.

\bibitem[Petrovich et~al.(2023)Petrovich, Black, and Varol]{petrovich2023}
M. Petrovich, M.~J. Black, and G. Varol.
\newblock {TMR}: Text-to-motion retrieval using contrastive {3D} human motion
  synthesis.
\newblock In \emph{IEEE/CVF International Conference on Computer Vision
  (ICCV)}, 2023.

\bibitem[Petrovich et~al.(2024)Petrovich, Litany, Iqbal, Black, Varol, Peng,
  and Rempe]{stmc}
M. Petrovich, O. Litany, U. Iqbal, M.~J. Black, G. Varol, X.~B. Peng, and D.
  Rempe.
\newblock Multi-track timeline control for text-driven {3D} human motion
  generation.
\newblock In \emph{IEEE/CVF Conference on Computer Vision and Pattern
  Recognition Workshops (CVPRW)}, 2024.

\bibitem[Plappert et~al.(2016)Plappert, Mandery, and Asfour]{kitml}
M. Plappert, C. Mandery, and T. Asfour.
\newblock The {KIT} motion-language dataset.
\newblock \emph{Big Data}, 4\penalty0 (4):\penalty0 236--252, 2016.

\bibitem[Rajagopal et~al.(2016)Rajagopal, Dembia, DeMers, Delp, Hicks, and
  Delp]{rajagopal2016}
A. Rajagopal, C.~L. Dembia, M.~S. DeMers, D.~D. Delp, J.~L. Hicks, and S.~L.
  Delp.
\newblock Full-body musculoskeletal model for muscle-driven simulation of human
  gait.
\newblock \emph{IEEE Transactions on Biomedical Engineering}, 63\penalty0
  (10):\penalty0 2068--2079, 2016.

\bibitem[Ren et~al.(2008)Ren, Jones, and Howard]{ren2008}
L. Ren, R.~K. Jones, and D. Howard.
\newblock Whole body inverse dynamics over a complete gait cycle based only on
  measured kinematics.
\newblock \emph{Journal of Biomechanics}, 41\penalty0 (12):\penalty0
  2750--2759, 2008.

\bibitem[Schulman et~al.(2017)Schulman, Wolski, Dhariwal, Radford, and
  Klimov]{schulman2017ppo}
J. Schulman, F. Wolski, P. Dhariwal, A. Radford, and O. Klimov.
\newblock Proximal policy optimization algorithms.
\newblock \emph{arXiv preprint arXiv:1707.06347}, 2017.

\bibitem[Simos et~al.(2026)Simos, Chiappa, and Mathis]{kinesis}
M. Simos, A.~S. Chiappa, and A. Mathis.
\newblock {KINESIS}: Motion imitation for human musculoskeletal locomotion.
\newblock In \emph{IEEE International Conference on Robotics and Automation},
  2026.

\bibitem[Song and Geyer(2015)]{song2015neuromuscular}
S. Song and H. Geyer.
\newblock A neural circuitry that emphasizes spinal feedback generates diverse
  behaviours of human locomotion.
\newblock \emph{The Journal of Physiology}, 593\penalty0 (16):\penalty0
  3493--3511, 2015.

\bibitem[Tan et~al.(2026)Tan, Wouwe, Werling, Liu, Delp, Hicks, and
  Chaudhari]{gaitdynamics}
T. Tan, T.~Van Wouwe, K.~F. Werling, C.~K. Liu, S.~L. Delp, J.~L. Hicks, and
  A.~S. Chaudhari.
\newblock {GaitDynamics}: A generative foundation model for analyzing human
  walking and running.
\newblock \emph{Nature Biomedical Engineering}, 2026.

\bibitem[Tashakori et~al.(2025)Tashakori, Tashakori, Yang, Wang, and
  Servati]{flexmotion}
A. Tashakori, A. Tashakori, G. Yang, Z.~J. Wang, and P. Servati.
\newblock {FlexMotion}: Lightweight, physics-aware, and controllable human
  motion generation.
\newblock \emph{arXiv preprint arXiv:2501.16778}, 2025.

\bibitem[Tessler et~al.(2024)Tessler, Guo, Nabati, Chechik, and
  Peng]{tessler2024maskedmimic}
C. Tessler, Y. Guo, O. Nabati, G. Chechik, and X.~B. Peng.
\newblock {MaskedMimic}: Unified physics-based character control through masked
  motion inpainting.
\newblock \emph{ACM Trans. Gr.}, 43\penalty0 (6):\penalty0 1--21, 2024.

\bibitem[Tevet et~al.(2023)Tevet, Raab, Gordon, Shafir, Cohen-Or, and
  Bermano]{tevet2023mdm}
G. Tevet, S. Raab, B. Gordon, Y. Shafir, D. Cohen-Or, and A.~H. Bermano.
\newblock Human motion diffusion model.
\newblock In \emph{International Conference on Learning Representations
  (ICLR)}, 2023.

\bibitem[Tevet et~al.(2025)Tevet, Raab, Cohan, Reda, Luo, Peng, Bermano, and
  van~de Panne]{closd}
G. Tevet, S. Raab, S. Cohan, D. Reda, Z. Luo, X.~B. Peng, A.~H. Bermano, and M.
  van~de Panne.
\newblock {CLoSD}: Closing the loop between simulation and diffusion for
  multi-task character control.
\newblock In \emph{International Conference on Learning Representations
  (ICLR)}, 2025.

\bibitem[Todorov et~al.(2012)Todorov, Erez, and Tassa]{todorov2012}
E. Todorov, T. Erez, and Y. Tassa.
\newblock {MuJoCo}: A physics engine for model-based control.
\newblock In \emph{IEEE/RSJ International Conference on Intelligent Robots and
  Systems}, pages 5026--5033, 2012.

\bibitem[Tripathi et~al.(2024)Tripathi, Taheri, Lassner, Black, Holden, and
  Stoll]{humos}
S. Tripathi, O. Taheri, C. Lassner, M.~J. Black, D. Holden, and C. Stoll.
\newblock {HUMOS}: Human motion model conditioned on body shape.
\newblock In \emph{European Conference on Computer Vision (ECCV)}, pages
  133--152, 2024.

\bibitem[Werling et~al.(2024)Werling, Kaneda, Tan, Agarwal, Skov, Wouwe,
  Uhlrich, Bianco, Ong, Falisse, Sapkota, Chandra, Carter, Preatoni, Fregly,
  Hicks, Delp, and Liu]{addbiomechanics}
K. Werling, J. Kaneda, A. Tan, R. Agarwal, S. Skov, T.~Van Wouwe, S. Uhlrich,
  N. Bianco, C. Ong, A. Falisse, S. Sapkota, A. Chandra, J. Carter, E.
  Preatoni, B. Fregly, J. Hicks, S. Delp, and C.~K. Liu.
\newblock {AddBiomechanics} dataset: Capturing the physics of human motion at
  scale.
\newblock In \emph{European Conference on Computer Vision (ECCV)}, 2024.

\bibitem[Winter(2009)]{winter2009}
D.~A. Winter.
\newblock \emph{Biomechanics and Motor Control of Human Movement}.
\newblock John Wiley \& Sons, 4th edition, 2009.

\bibitem[Yuan et~al.(2023)Yuan, Song, Iqbal, Vahdat, and
  Kautz]{yuan2023physdiff}
Y. Yuan, J. Song, U. Iqbal, A. Vahdat, and J. Kautz.
\newblock {PhysDiff}: Physics-guided human motion diffusion model.
\newblock In \emph{IEEE/CVF International Conference on Computer Vision
  (ICCV)}, pages 16010--16021, 2023.

\bibitem[Zhang et~al.(2023)Zhang, Zhang, Cun, Zhang, Zhao, Lu, Shen, and
  Shan]{zhang2023t2mgpt}
J. Zhang, Y. Zhang, X. Cun, Y. Zhang, H. Zhao, H. Lu, X. Shen, and Y. Shan.
\newblock {T2M-GPT}: Generating human motion from textual descriptions with
  discrete representations.
\newblock In \emph{IEEE/CVF Conference on Computer Vision and Pattern
  Recognition (CVPR)}, pages 14730--14740, 2023.

\bibitem[Zhang et~al.(2024{\natexlab{a}})Zhang, Cai, Pan, Hong, Guo, Yang, and
  Liu]{zhang2022motiondiffuse}
M. Zhang, Z. Cai, L. Pan, F. Hong, X. Guo, L. Yang, and Z. Liu.
\newblock {MotionDiffuse}: Text-driven human motion generation with diffusion
  model.
\newblock \emph{IEEE Transactions on Pattern Analysis and Machine
  Intelligence}, 46\penalty0 (6):\penalty0 4115--4128, 2024{\natexlab{a}}.

\bibitem[Zhang et~al.(2024{\natexlab{b}})Zhang, Kephart, Cui, and Ji]{physpt}
Y. Zhang, J.~O. Kephart, Z. Cui, and Q. Ji.
\newblock {PhysPT}: Physics-aware pretrained transformer for estimating human
  dynamics from monocular videos.
\newblock In \emph{IEEE/CVF Conference on Computer Vision and Pattern
  Recognition (CVPR)}, pages 2305--2317, 2024{\natexlab{b}}.

\bibitem[Zhou et~al.(2019)Zhou, Barnes, Lu, Yang, and Li]{zhou2019continuity}
Y. Zhou, C. Barnes, J. Lu, J. Yang, and H. Li.
\newblock On the continuity of rotation representations in neural networks.
\newblock In \emph{IEEE/CVF Conference on Computer Vision and Pattern
  Recognition (CVPR)}, 2019.

\bibitem[Zhu et~al.(2026)Zhu, Jiang, Wang, Tang, Chen, Luo, Zheng, and
  Chen]{motiongpt3}
B. Zhu, B. Jiang, S. Wang, S. Tang, T. Chen, L. Luo, Y. Zheng, and X. Chen.
\newblock {MotionGPT3}: Human motion as a second modality.
\newblock In \emph{International Conference on Learning Representations
  (ICLR)}, 2026.

\end{thebibliography}
}

\clearpage
\twocolumn[{{\centering\Large\textbf{Appendix}\par\vspace{1.0em}}
  \includegraphics[width=\textwidth]{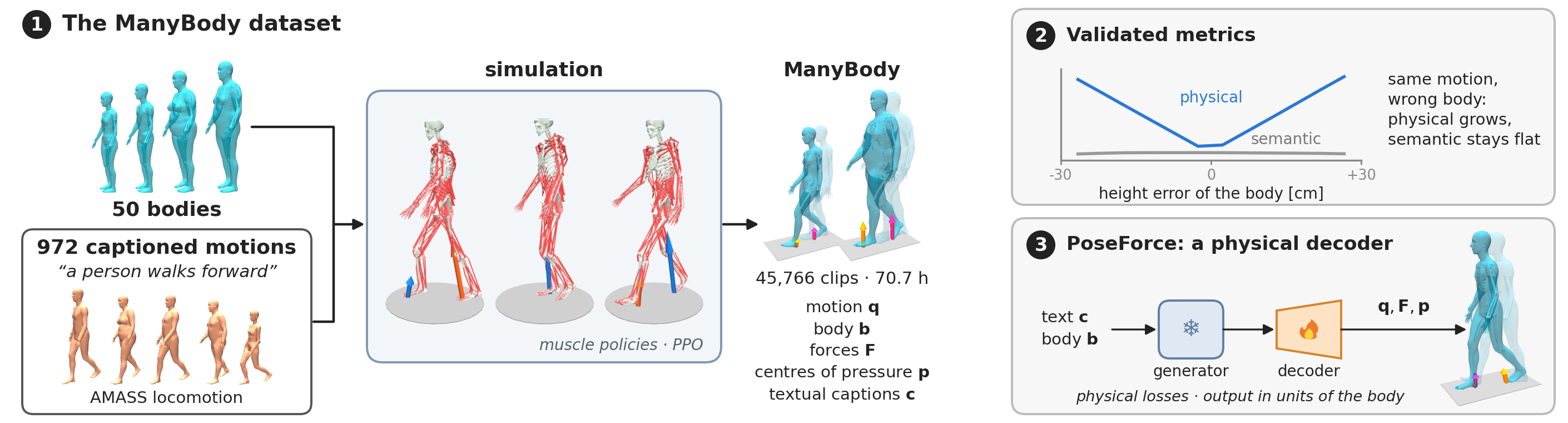}
  \captionof{figure}{\textbf{Overview}. (1) \num{50} musculoskeletal avatars, on a grid of SMPL shapes for both sexes, each learn with PPO a policy that performs the same \num{972} captioned locomotion sequences from AMASS under their own muscles. The accepted rollouts form \dataset{} where each clip is represented by the motion $\mathbf{q}$, the body $\mathbf{b}$, the ground-reaction forces $\mathbf{F}$, their centres of pressure $\mathbf{p}$ and the captions $c$ (Sec.~\ref{sec:dataset-generation}). (2) In the cross-body test, a motion placed on the wrong body leaves the semantic metrics unchanged, while the physical metrics grow with the error (Sec.~\ref{sec:metrics-body}). (3) \ours{} keeps the generator of MARDM frozen and retrains only its decoder with physical losses (Sec.~\ref{sec:ours}).}
  \label{fig:supp-overview}
  \vspace{1.5em}
}]
\appendix

Fig.~\ref{fig:supp-overview} summarises the work: the construction of \dataset{} (Sec.~\ref{sec:dataset-generation}, App.~\ref{sec:supp-avatars} and~\ref{sec:supp-dataset}), the test of the metrics (Sec.~\ref{sec:metrics-body}, App.~\ref{sec:supp-metrics}) and \ours{} (Sec.~\ref{sec:ours}, App.~\ref{sec:supp-ours}).

\section{Avatars}
\label{sec:supp-avatars}

Our objective is to generate musculoskeletal models representing the range of human body morphologies encoded by the SKEL shape parameters $\beta \in \mathbb{R}^{10}$. All avatars are derived from the MyoFullBody (MFB) template~\cite{musclemimic}: a MuJoCo model with $102$ rigid bodies, $n_q = 129$ degrees of freedom and $416$ Hill-type muscle actuators, with a total mass of \SI{84.27}{\kilo\gram} and a total maximum isometric force $\sum_i F^{\max}_i = \SI{142031}{\newton}$. We denote it by $\mathcal{M}_0$.

The deformation is driven by SKEL~\cite{skel}, a parametric skeletal model aligned to the SMPL shape space: given a sex $g \in \{\text{M}, \text{F}\}$, a shape vector $\beta \in \mathbb{R}^{10}$ and a pose $\theta \in \mathbb{R}^{46}$, SKEL returns a bone mesh $\mathcal{S}_g(\beta, \theta) \in \mathbb{R}^{N_g \times 3}$ together with the positions of $24$ joint centers $J_g(\beta,\theta) \in \mathbb{R}^{24 \times 3}$.

\begin{figure}[t]
  \centering
  \includegraphics[width=\columnwidth]{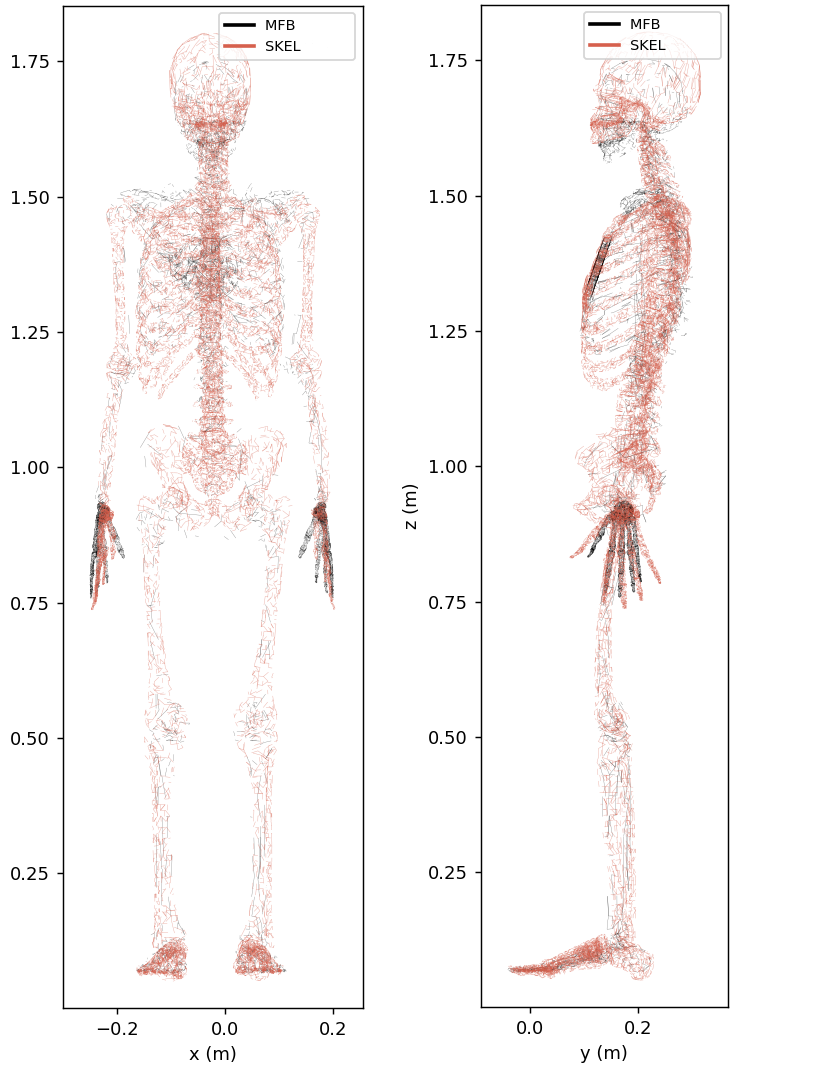}
  \caption{Superposition of the male SKEL skeletal mesh, fitted by optimizing
    the shape, pose, and global translation parameters, with the skeletal meshes
    of the MFB template.}
  \label{fig:skel-mfb-fit}
\end{figure}

To establish the correspondence between the two models, we determine the SKEL shape and pose parameters that best align the male SKEL skeleton with the MFB template. Concretely, we solve
\begin{equation}
  \small
  \begin{aligned}
    \beta_{\mathrm{ref}},\, \theta_{\mathrm{ref}},\, t_{\mathrm{ref}}
     & \;=\; \arg\min \; d_{\mathrm{Chamfer}}\!\left(
    \mathcal{S}_{\text{M}}(\beta,\theta) + t,\;
    \mathcal{V}(\mathcal{M}_0)
    \right)                                            \\
     & \qquad + \lambda_\theta \|\theta - \theta_0\|^2
    + \lambda_\beta \beta_0^2 ,
  \end{aligned}
  \label{eq:fit}
\end{equation}
where $\mathcal{V}(\mathcal{M}_0)$ denotes the vertices of the $102$ bone meshes of the template. The fit leaves the first shape component, the $46$ pose parameters and the global translation free, and converges to $\beta_{\mathrm{ref}} = (0.342, 0, \dots, 0)$ with a residual Chamfer distance of \SI{21.7}{\milli\meter}. Figure~\ref{fig:skel-mfb-fit} visualizes the resulting overlap of the SKEL and MFB skeletal meshes. From here on we assume
\begin{equation}
  \mathcal{M}_0 \;\equiv\; \mathcal{S}_{\text{M}}(\beta_{\mathrm{ref}}, \theta_{\mathrm{ref}}).
  \label{eq:identita}
\end{equation}

Starting from $\mathcal{M}_0$ and a target shape and sex $(\beta,g)$, we achieve
this objective through the following three stages:

\begin{enumerate}
  \item \textbf{Scaling bone geometry.} Per-body deformation of the skeletal
        geometry, driven by the change from the reference to the target SKEL
        shape parameters.
  \item \textbf{Masses and inertias.} Integration of the tissues inferred by HIT
        over the newly scaled geometry (Sec.~\ref{sec:masse}).
  \item \textbf{Muscle strength.} Global rescaling of the $F^{\max}$ values
        (Sec.~\ref{sec:fmax}).
\end{enumerate}

Geometry scaling is driven by SKEL. The mass, inertia, and muscle-strength stages use HIT~\cite{hit}, an implicit model that, given $(\beta,g)$, classifies
every point in space as adipose tissue (AT), lean tissue (LT), bone (BT), or outside the body. 

\subsection{Scaling bone geometry}
\label{sec:c1}

\begin{figure}[t]
  \centering
  \includegraphics[width=0.45\textwidth]{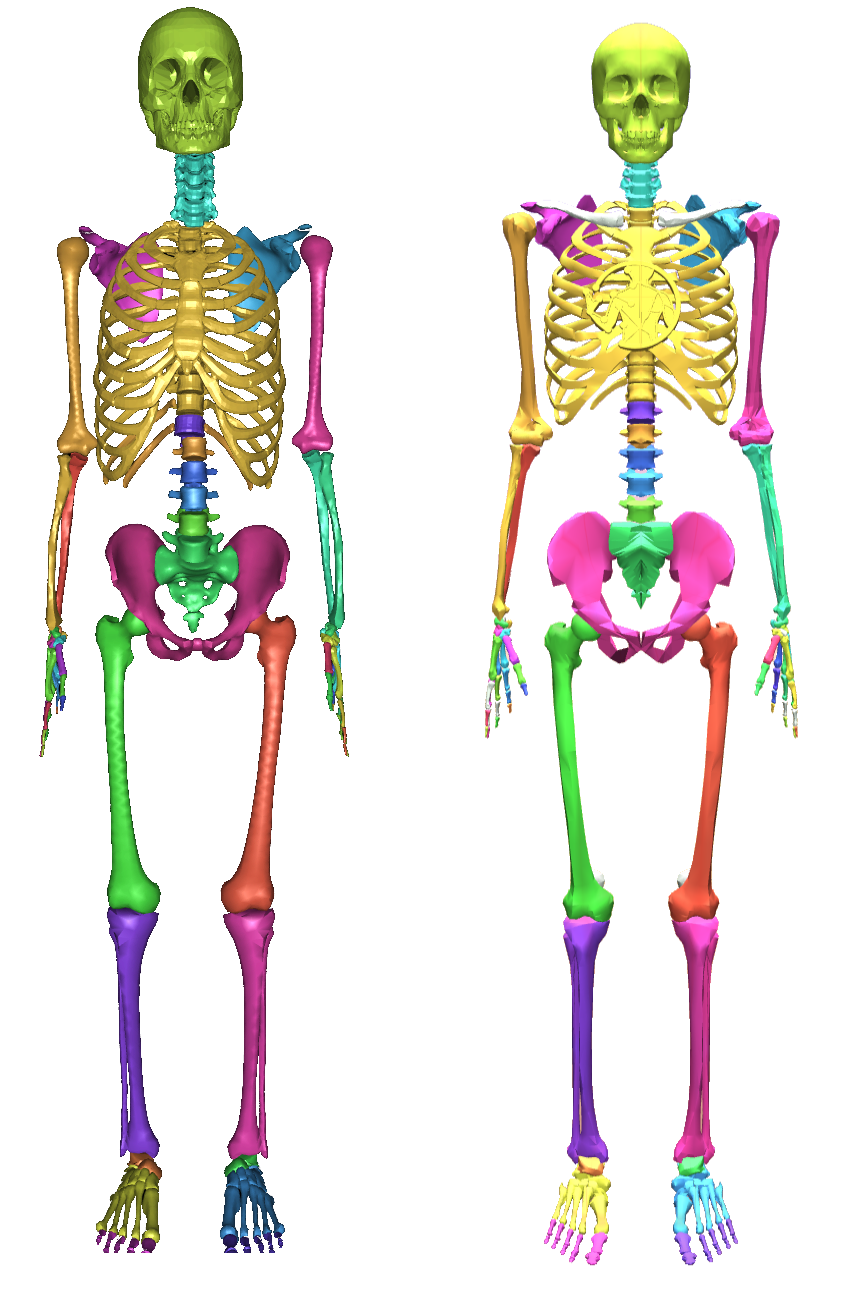}
  \caption{Colored manual mapping between the bodies of the MFB (right) template and the  connected components of the SKEL skeletal mesh (left) representing the same bones.}
  \label{fig:body-component-map}
\end{figure}

The goal of this first stage is to scale the geometry of $\mathcal{M}_0$ so that its skeletal bodies reproduce the morphological variations induced by the target SKEL shape parameters $\beta$. The SKEL skeleton is partitioned into connected components. We manually constructed a fixed map $c(\cdot)$ that associates each MFB body $B$ with one or more SKEL connected components representing the same bone, as illustrated in Figure~\ref{fig:body-component-map}. For each component we estimate the deformation gradient between the SKEL reference and SKEL target configurations. The reference is the male fit of Eq.~\eqref{eq:identita} also for female targets: the deformation then carries the difference between the sexes as well as that of the shape, which a female reference would cancel. The male and female SKEL meshes share the same topology, which gives the correspondence between their vertices. Let
$\{p_i\}_{i \in c}$ and $\{q_i\}_{i \in c}$ be the  corresponding vertices in the two configurations, and $\bar p, \bar q$ their respective centroids:
\begin{equation}
  F_c \;=\; \arg\min_{F \in \mathbb{R}^{3\times3}}
  \sum_{i \in c} \bigl\| F (p_i - \bar p) - (q_i - \bar q) \bigr\|^2 .
  \label{eq:F}
\end{equation}

For every component the deformation gradient $F_c$ is collapsed into a single volume-preserving isotropic scalar
\begin{equation}
  s_c \;=\; \det(F_c)^{1/3},
  \label{eq:iso}
\end{equation}
which is invariant to any rigid reorientation of the bone. Discarding the anisotropic part of $F_c$ is an approximation, and we adopt it because SKEL deforms most bones nearly isotropically.

We can then use the factor $s_{c(B)}$ to rescale body $B$, including its bone mesh, collision geoms, attachment sites, local center of mass, and the wrapping surfaces over which the musculotendon paths are routed.

The geometric accuracy of this stage is
evaluated in Section~\ref{sec:avatar-eval}.

\begin{figure*}[t]
  \centering
  \includegraphics[width=0.75\textwidth]{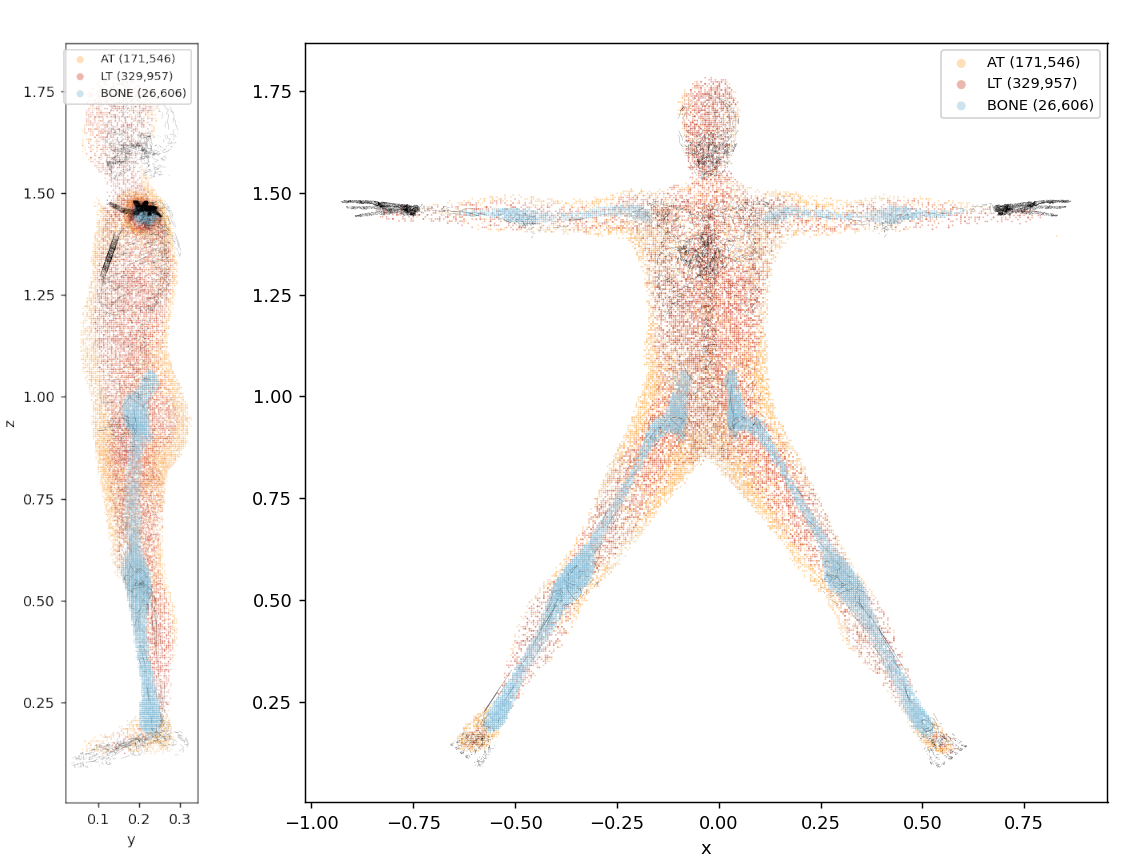}
  \caption{Example of the HIT tissue decomposition into voxels aligned with the
    MFB avatar. The alignment is used to assign each voxel to the corresponding
    MFB body for the computation of mass and inertia.}
  \label{fig:hit-voxel-assignment}
\end{figure*}

\begin{figure*}[t]
  \centering
  \includegraphics[width=0.4997\textwidth]{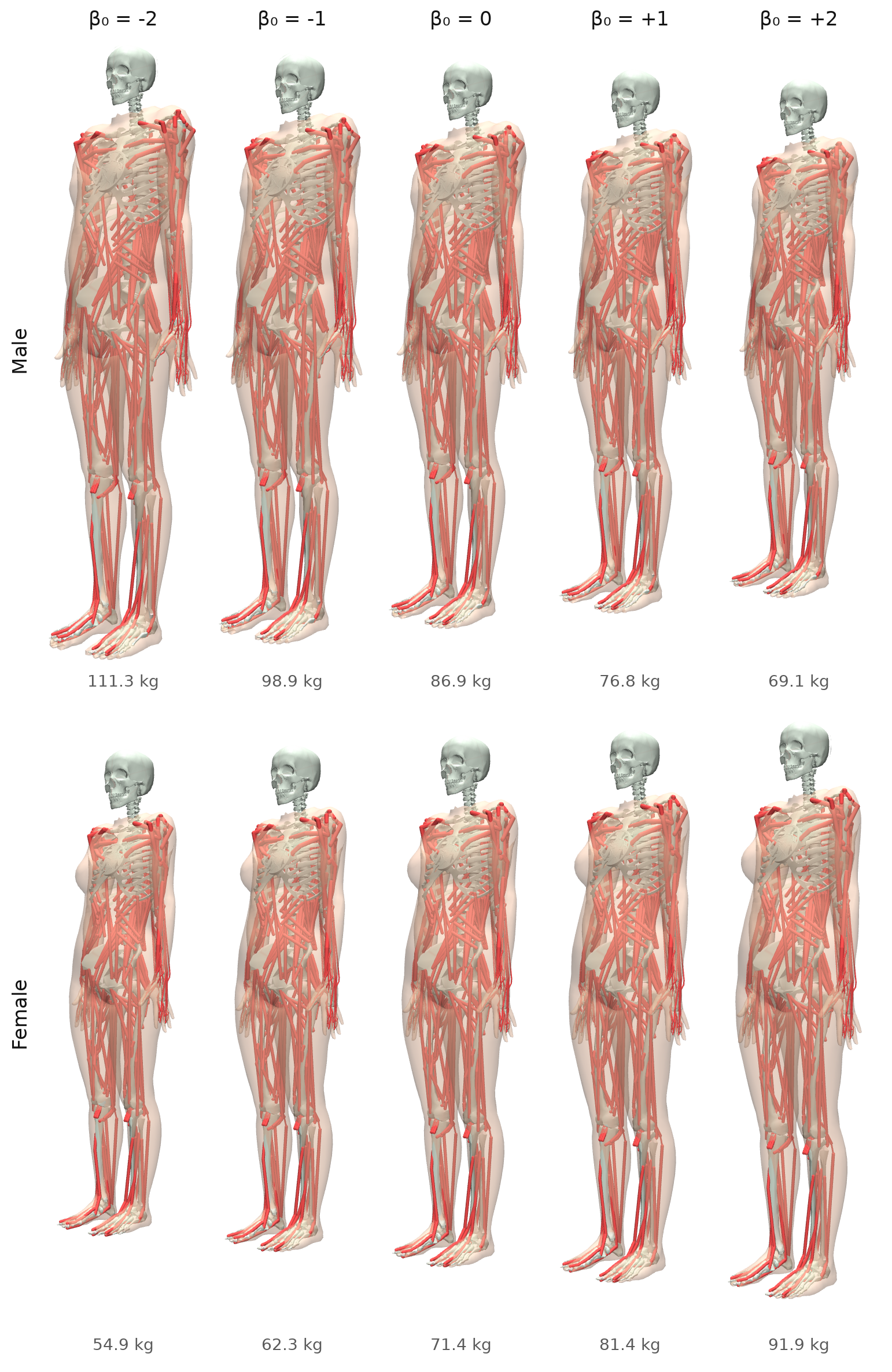}\hfill
  \includegraphics[width=0.4803\textwidth]{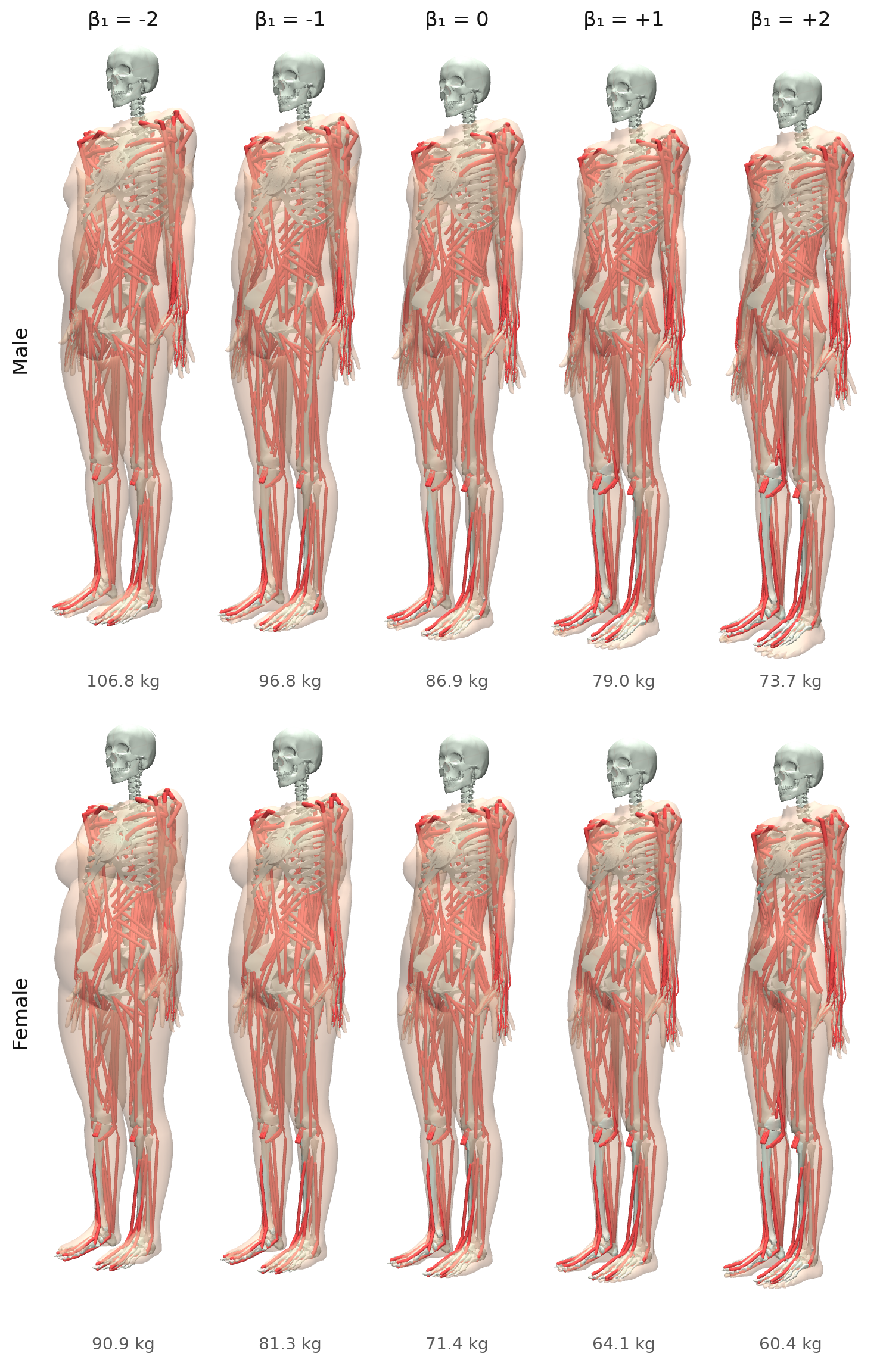}
  \caption{Qualitative comparison of the generated musculoskeletal avatars, male (top) and female (bottom), as the first SKEL shape coefficient $\beta_0$ (left) or the second, $\beta_1$ (right), varies with the other at zero. Each avatar is drawn with its bones and the paths of its muscles, inside the SMPL skin of the same shape, semi-transparent and without the head. All avatars are drawn at the same scale, with the pelvis at the same height. The total mass computed from the HIT tissue distribution is reported below each avatar.}
  \label{fig:avatars-beta0-mass}
\end{figure*}

\subsection{Masses and inertias}
\label{sec:masse}

Having scaled the skeletal geometry, our next goal is to adapt the mass and its spatial distribution from $\mathcal{M}_0$ to the target avatar specified by $(\beta,g)$. Rather than scaling the template inertial parameters by a single factor, we recompute them from the target-specific tissue distribution inferred by HIT~\cite{hit}. HIT is an implicit neural model trained on segmented volumetric full-body MRI scans paired with fitted SMPL body surfaces. Given the shape and pose of a body and a point in space, it predicts whether that point belongs to adipose tissue, lean tissue (muscles and organs), bone, or empty space.

For the target $(\beta,g)$ we evaluate HIT on a regular grid of spacing  $h = \SI{5}{\milli\meter}$ enclosing the body surface, obtaining a tissue label for each voxel. Each voxel is then assigned to the nearest MFB body, measured with respect to the body's skeletal mesh; voxels falling inside a mesh are assigned directly to that body. Figure~\ref{fig:hit-voxel-assignment} shows an example of the HIT voxel decomposition aligned with the MFB avatar for this body-wise assignment. Mass and inertia tensor follow by direct integration:
\begin{equation}
  m_B = h^3 \!\!\sum_{v \in B} \rho_{\ell(v)},
  \qquad
  I_B = h^3 \!\!\sum_{v \in B} \rho_{\ell(v)}
        \bigl( \|r_v\|^2 \mathbb{I} - r_v r_v^{\!\top} \bigr),
  \label{eq:massa}
\end{equation}
with $r_v$ the voxel position relative to the center of mass of $B$, and
densities $\rho_{\mathrm{LT}} = \SI{1050}{\kilo\gram\per\meter\cubed}$,
$\rho_{\mathrm{AT}} = \SI{920}{\kilo\gram\per\meter\cubed}$,
$\rho_{\mathrm{BT}} = \SI{1500}{\kilo\gram\per\meter\cubed}$.
Figure~\ref{fig:avatars-beta0-mass} provides a qualitative visualization of the
generated avatars of both sexes as the first or the second SKEL shape coefficient varies from
$-2$ to $+2$, together with the corresponding total mass of each avatar.

\begin{table}[t]
  \small
  \centering
  \caption{Muscle force scaling factor $\alpha$ over the shape plane. The cells are shaded by $\alpha$ on a single scale shared by the two sexes, from the weakest avatar (lightest) to the strongest (darkest); $\alpha = 1$ is the reference male by definition of Eq.~\eqref{eq:alpha}.}
  \label{tab:alpha-grid}
  \setlength{\tabcolsep}{5pt}
  \begin{tabular}{lrrrrr}
    \toprule
    & \multicolumn{5}{c}{$\beta_1$ (build)} \\
    \cmidrule(lr){2-6}
    $\beta_0$ & $-2$ & $-1$ & $+0$ & $+1$ & $+2$ \\
    \midrule
    \multicolumn{6}{l}{\textit{Male}} \\
    $-2$ & \cellcolor{heat!100} 1.385 & \cellcolor{heat!89} 1.306 & \cellcolor{heat!77} 1.217 & \cellcolor{heat!66} 1.131 & \cellcolor{heat!57} 1.066 \\
    $-1$ & \cellcolor{heat!88} 1.301 & \cellcolor{heat!77} 1.216 & \cellcolor{heat!65} 1.123 & \cellcolor{heat!54} 1.039 & \cellcolor{heat!46} 0.979 \\
    $+0$ & \cellcolor{heat!75} 1.201 & \cellcolor{heat!64} 1.118 & \cellcolor{heat!53} 1.030 & \cellcolor{heat!43} 0.954 & \cellcolor{heat!36} 0.903 \\
    $+1$ & \cellcolor{heat!61} 1.098 & \cellcolor{heat!52} 1.022 & \cellcolor{heat!42} 0.946 & \cellcolor{heat!34} 0.884 & \cellcolor{heat!29} 0.845 \\
    $+2$ & \cellcolor{heat!49} 1.003 & \cellcolor{heat!41} 0.940 & \cellcolor{heat!33} 0.880 & \cellcolor{heat!28} 0.834 & \cellcolor{heat!24} 0.805 \\
    \midrule
    \multicolumn{6}{l}{\textit{Female}} \\
    $-2$ & \cellcolor{heat!24} 0.803 & \cellcolor{heat!17} 0.750 & \cellcolor{heat!11} 0.701 & \cellcolor{heat!7} 0.671 & \cellcolor{heat!6} 0.662 \\
    $-1$ & \cellcolor{heat!37} 0.907 & \cellcolor{heat!28} 0.836 & \cellcolor{heat!19} 0.762 & \cellcolor{heat!12} 0.711 & \cellcolor{heat!9} 0.690 \\
    $+0$ & \cellcolor{heat!50} 1.007 & \cellcolor{heat!39} 0.925 & \cellcolor{heat!28} 0.835 & \cellcolor{heat!19} 0.766 & \cellcolor{heat!15} 0.731 \\
    $+1$ & \cellcolor{heat!61} 1.092 & \cellcolor{heat!50} 1.008 & \cellcolor{heat!37} 0.911 & \cellcolor{heat!27} 0.830 & \cellcolor{heat!21} 0.783 \\
    $+2$ & \cellcolor{heat!69} 1.161 & \cellcolor{heat!59} 1.083 & \cellcolor{heat!47} 0.988 & \cellcolor{heat!36} 0.902 & \cellcolor{heat!29} 0.846 \\
    \bottomrule
  \end{tabular}
\end{table}

\subsection{Muscle strength}
\label{sec:fmax}

For a Hill-type model the maximum isometric force is
$F^{\max} = \sigma \cdot \mathrm{PCSA}$, where $\mathrm{PCSA}$ is the
physiological cross-sectional area (the area of the muscle measured perpendicular to its fibers) and $\sigma$ the specific tension.
Experimental evidence indicates that $\sigma$ does not differ systematically between sexes, and that strength differences are almost entirely accounted for by muscle size~\cite{miller1993,janssen2000}; we therefore keep $\sigma$ constant and rescale with lean-tissue volume inferred using HIT. Assuming geometric similarity, $\mathrm{PCSA} \propto V^{2/3}$, which yields the single global factor
\begin{equation}
  \alpha \;=\;
  \left(
  \frac{V_{\mathrm{LT}}(\beta, g)}{V_{\mathrm{LT}}(\beta_{\mathrm{ref}}, \text{Male})}
  \right)^{\!2/3},
  \label{eq:alpha}
\end{equation}
applied to every actuator, $F^{\max}_i \leftarrow \alpha \, F^{\max}_i$, where $V_{\mathrm{LT}}$ is the volume of LT voxels returned by HIT. 

Because $\alpha$ multiplies every actuator by the same amount, it describes the strength of an avatar completely, and Table~\ref{tab:alpha-grid} therefore replaces any per-muscle listing. Two features are worth noting. First, $\alpha$ decreases along both axes, because a smaller body and a leaner body both carry less lean tissue. Nor is $\beta_1$ a pure soft-tissue axis: across its range the femur lengthens by \num{10.0}\% and the trunk shortens by \num{6.9}\%, at nearly constant stature (\num{1.0}\%). No single property of an avatar, strength or skeleton, tells a change of size from a change of build. Second, the sign of $\beta_0$ runs in opposite directions in the shape spaces of the two sexes, whose bases are fitted separately: $\beta_0 = -2$ gives the tallest male and the shortest female, while $\beta_1$ runs the same way in both. The same $\beta$ thus does not denote comparable bodies in the two sexes.

\paragraph{Limitations.} Equation~\eqref{eq:alpha} assumes a single global scaling factor $\alpha$. In practice, variations associated with sex and body shape are not spatially uniform and may differ across anatomical regions, most notably between the upper and lower limbs.

\paragraph{Fiber and tendon lengths.} Scaling the bone geometry moves the attachment sites of each musculotendon unit (MTU) with the bone they sit on. To scale the functioning of the muscle completely, we also scale the two length parameters of the Hill-type actuator: 
\begin{itemize}
  \item operating window $[L_{\min}, L_{\max}]$ that maps MTU length onto normalised fiber length.
  \item the slack length of the series tendon.
\end{itemize}

Left unchanged, those parameters still describe the template while the path they refer to has been rescaled. We therefore rescale them proportionally to the change in length: for every actuator $i$ we measure, at the reference pose,
\begin{equation}
  r_i \;=\;
  \frac{L^{\mathrm{MTU}}_i(\beta, g)}{L^{\mathrm{MTU}}_i(\mathcal{M}_0)} ,
  \label{eq:mtu-ratio}
\end{equation}
and multiply both ends of the operating window, and the tendon slack length, by $r_i$. At the reference pose, every muscle of the scaled avatar then sits at the same point of its force--length curve as in the template: the scaling changes the size of the muscle, not its operating point. 

\begin{table}[t]
  \small
  \centering
  \caption{Fidelity of the scaled skeleton to $\text{SKEL}(\beta)$, per segment, on the male grid. Offset: Eq.~\eqref{eq:seg-err} for the unscaled template, the convention gap between the two models, as a percentage of the SKEL segment length. Variation: range of Eq.~\eqref{eq:seg-err} across the five shapes of each axis, in percentage points; this is the part attributable to the scaling. $^\dagger$Constant by construction: the head is the only body placed by a SKEL joint ratio instead of its own mesh component.}
  \label{tab:geom-fidelity}
  \setlength{\tabcolsep}{5pt}
  \begin{tabular}{lrrr}
    \toprule
    & Offset at $\beta_{\text{ref}}$ & \multicolumn{2}{c}{Variation [pp]} \\
    \cmidrule(lr){3-4}
    Segment & [\%] & along $\beta_0$ & along $\beta_1$ \\
    \midrule
    Pelvis to lumbar & $-12.11$ & 0.9 & 2.1 \\
    Lumbar spine & $+5.76$ & 0.4 & 10.0 \\
    Thorax to head$^\dagger$ & $-0.95$ & 0.0 & 0.0 \\
    \addlinespace
    Thorax to scapula & $+1.96$ & 10.9 & 6.6 \\
    Scapula to shoulder & $-5.55$ & 0.0 & 0.0 \\
    Upper arm & $+4.38$ & 0.0 & 0.0 \\
    Elbow offset & $+4.59$ & 3.6 & 19.1 \\
    Forearm & $-2.47$ & 0.0 & 0.0 \\
    \addlinespace
    Pelvis to hip & $-2.34$ & 0.0 & 0.0 \\
    Thigh & $-1.36$ & 0.0 & 0.0 \\
    Shank & $-5.28$ & 0.0 & 0.0 \\
    Ankle to heel & $+5.52$ & 0.0 & 0.0 \\
    Foot & $-8.02$ & 0.0 & 0.0 \\
    \bottomrule
  \end{tabular}
\end{table}

\begin{table*}[t]
  \centering
  \caption{Avatars along $\beta_1$ (with $\beta_0 = 0$), which changes build and
    proportions at nearly constant stature. Segment masses are percentages of total body mass,
    bilateral segments per side. The last row is the mean absolute deviation
    from the corresponding de Leva reference column. Shaded: the two columns to
    compare, the $\beta_1 = +2$ avatar, the closest of the grid to the reference
    subject of de Leva, and the de Leva values. Stature and body mass index are
    measured here on the SMPL skin, the measure comparable with living subjects;
    the bone meshes of the avatars, which stop at the cranial vault and the
    calcaneus, are \SIrange{2}{12}{\centi\meter} shorter.}
  \label{tab:seg-beta1}
  \small
  \setlength{\tabcolsep}{4pt}
  \begin{tabular}{lrrrr>{\columncolor{palecompare}}r>{\columncolor{palecompare}}crrrr>{\columncolor{palecompare}}r>{\columncolor{palecompare}}c}
    \toprule
    & \multicolumn{6}{c}{Male} & \multicolumn{6}{c}{Female} \\
    \cmidrule(lr){2-7} \cmidrule(lr){8-13}
    & \multicolumn{5}{c}{$\beta_1$} & de Leva
    & \multicolumn{5}{c}{$\beta_1$} & de Leva \\
    \cmidrule(lr){2-6} \cmidrule(lr){8-12}
    & $-2$ & $-1$ & $0$ & $+1$ & $+2$ & (M)
    & $-2$ & $-1$ & $0$ & $+1$ & $+2$ & (F) \\
    \midrule
    Mass (kg)   & 106.8 &  96.8 &  86.9 &  79.0 &  73.7 &  73.0
                &  90.9 &  81.3 &  71.4 &  64.1 &  60.4 &  61.9 \\
    Stature (m) & 1.775 & 1.783 & 1.791 & 1.800 & 1.812 & 1.741
                & 1.638 & 1.648 & 1.658 & 1.669 & 1.679 & 1.735 \\
    BMI         &  33.9 &  30.5 &  27.1 &  24.4 &  22.4 &  24.1
                &  33.9 &  29.9 &  26.0 &  23.0 &  21.4 &  20.6 \\
    \midrule
    Head+neck   &  6.89 &  7.36 &  7.93 &  8.49 &  8.87 &  6.94
                &  6.27 &  6.96 &  7.97 &  8.77 &  9.28 &  6.68 \\
    Trunk       & 58.80 & 55.88 & 52.61 & 49.23 & 46.48 & 43.46
                & 57.96 & 54.68 & 50.50 & 46.79 & 44.30 & 42.57 \\
    Upper arm   &  3.09 &  3.17 &  3.26 &  3.34 &  3.42 &  2.71
                &  3.10 &  3.21 &  3.22 &  3.25 &  3.26 &  2.55 \\
    Forearm     &  1.05 &  1.10 &  1.17 &  1.25 &  1.29 &  1.62
                &  0.96 &  0.98 &  1.02 &  1.06 &  1.08 &  1.38 \\
    Hand        &  0.23 &  0.25 &  0.26 &  0.29 &  0.29 &  0.61
                &  0.26 &  0.28 &  0.30 &  0.32 &  0.32 &  0.56 \\
    Thigh       &  9.12 &  9.85 & 10.61 & 11.32 & 11.92 & 14.16
                & 10.49 & 11.24 & 12.20 & 13.02 & 13.61 & 14.78 \\
    Shank       &  2.96 &  3.23 &  3.53 &  3.88 &  4.21 &  4.33
                &  2.69 &  3.03 &  3.48 &  3.92 &  4.19 &  4.81 \\
    Foot        &  0.70 &  0.78 &  0.89 &  1.05 &  1.20 &  1.37
                &  0.38 &  0.44 &  0.54 &  0.65 &  0.76 &  1.29 \\
    \addlinespace
    \textit{Shank+foot} & 3.66 & 4.01 & 4.43 & 4.92 & 5.40 & 5.70
                        & 3.07 & 3.48 & 4.02 & 4.57 & 4.94 & 6.10 \\
    \midrule
    Mean $|\Delta|$ & 2.97 & 2.52 & 2.04 & 1.53 & 1.10 & ---
                    & 3.05 & 2.49 & 1.90 & 1.36 & 0.99 & --- \\
    \bottomrule
  \end{tabular}
\end{table*}

\subsection{Avatar evaluation}
\label{sec:avatar-eval}

We evaluate the avatars obtained by scaling MFB with the SKEL shape parameters: their skeletal geometry (Sec.~\ref{sec:evaluate_skeleton_geometry}), their segmental masses (Sec.~\ref{sec:evaluate_mass_inertia}), and the centres of mass and radii of gyration of their segments (Sec.~\ref{sec:evaluate_com}).

\subsubsection{Skeletal geometry}
\label{sec:evaluate_skeleton_geometry}
We verify that the scaled skeleton follows SKEL as $\beta$ changes. The two models share $24$ joint centres: for SKEL they come from its forward kinematics, for the avatar they are the frame origins of the corresponding bodies, which the scaling never optimises. For each parent--child segment $s$ of the kinematic tree we compare the distance between consecutive joint centres,
\begin{equation}
  e_s(\beta) \;=\;
  \frac{L^{\mathcal{A}}_s(\beta) - L^{\mathcal{S}}_s(\beta)}
       {L^{\mathcal{S}}_s(\beta)} ,
  \qquad
  L_s \;=\; \bigl\lVert x_{c(s)} - x_{p(s)} \bigr\rVert ,
  \label{eq:seg-err}
\end{equation}
where $\mathcal{A}$ is the avatar and $\mathcal{S}$ the SKEL model at the same $\beta$, and $p(s)$, $c(s)$ are the parent and the child of the segment; a distance between consecutive joint centres is invariant to pose and to the choice of frame.

This error cannot be read as it stands, because a joint centre is a convention and the two models do not adopt the same one: where they disagree, they place a landmark at two different points of the same bone. Both points scale with the bone, so the conventional part of the error is the same number at every shape, and only its variation across shapes is attributable to the scaling. Table~\ref{tab:geom-fidelity} therefore reports, for each segment of the male grid, the offset at $\beta_{\text{ref}}$, the unscaled template against $\text{SKEL}(\beta_{\text{ref}})$, where the scaling is the identity by construction, and the range of the error across the five shapes of each axis.

Nine of the thirteen segments, the whole of both legs and most of the arm, do not vary to the second decimal: on them the scaling reproduces the proportions of SKEL exactly. The segments that do vary belong to the lumbar column and the shoulder girdle, the two regions that MyoFullBody represents through chains of massless phantom bodies carrying no mesh of their own: the lumbar spine moves by \num{10.0} points along $\beta_1$ and the thorax-to-scapula distance by \num{10.9} along $\beta_0$, while the pelvis-to-lumbar offset moves by \num{2.1} points, which on a \SI{18.5}{\centi\meter} segment is \SI{3.9}{\milli\meter}. The elbow offset varies by \num{19} points, but on a segment \SI{2.2}{\centi\meter} long, about \SI{4}{\milli\meter}: on segments this short, as the scapula-to-shoulder offset at \SI{3.9}{\centi\meter}, a percentage overstates the error.

\subsubsection{Rescaling the mass}
\label{sec:evaluate_mass_inertia}
To verify that the generated avatars distribute mass in a physiologically plausible way, we compare their segmental masses with the classical anthropometric tables of de Leva~\cite{deleva1996}, which report separate values for the two sexes. The work of de Leva~\cite{deleva1996} considers eight disjoint segments: head and neck, trunk, upper arm, forearm, hand, thigh, shank, and foot. To be able to compare we aggregate the MyoFullBody bodies of our musculoskeletal avatar into the 8 segments of the reference.

The values of de Leva are given as \emph{constant} mass fractions per sex (e.g.\ the ratio between the mass of the arm and the total mass), so they do not scale with stature or body mass index. Second, the reference of de Leva was measured on young physical-education students (\num{100} men, \SI{73.0}{\kilo\gram}, \SI{1.741}{\meter}; \num{15} women, \SI{61.9}{\kilo\gram}, \SI{1.735}{\meter}). We therefore report, for each sex, the avatar of our grid whose skeleton is closest to the reference subject (the shaded columns of Table~\ref{tab:seg-beta1}): of our \num{25} shapes, $\beta = (0,2)$ has the smallest mean error on the five segment lengths for both sexes (\num{2.6} percent for men, \num{6.9} for women), and its body mass is within \SI{0.7}{\kilo\gram} and \SI{1.5}{\kilo\gram} of the reference. It is not a match in body mass index: our male avatar is leaner than the reference subject (\num{22.4} against \num{24.1}) and our female one slightly higher (\num{21.4} against \num{20.6}, at a lower mass but a shorter stature). At equal total mass, the segment fractions differ from the reference by \num{1.10} percentage points on average for the male avatar and \num{0.99} for the female one; the largest gaps, the trunk in excess and the thigh in deficit, follow from where the two conventions cut the segments (Sec.~\ref{sec:evaluate_com}). 

\paragraph{Variation across the shape space.} The two shape components we vary play different roles, and only one of them changes body proportions. 
Along $\beta_0$ the body grows without reshaping: the stature of the avatar, measured on its bone meshes in the rest pose, spans
\SIrange{1.56}{1.86}{\meter} across the male grid while every segment fraction moves by less than \num{2.3} percentage points, the thigh by \num{0.13}.
Along $\beta_1$, in contrast, stature is nearly fixed (\SI{1.9}{\centi\meter} across the male grid, \SI{2.0}{\centi\meter} across the female one) while the body mass index sweeps from \num{34} to \num{22}. Table~\ref{tab:seg-beta1} reports the segmental masses for both sexes along that axis.

\subsubsection{Centre of mass and radius of gyration}
\label{sec:evaluate_com}
Segmental masses say how much tissue each segment carries, but not how it is arranged inside it. For that we compare the longitudinal position of the segmental centre of mass and the transverse radius of gyration against two references that bound the segments differently: de Leva~\cite{deleva1996}, who adjusts the photogrammetric data of Zatsiorsky, and Winter~\cite{winter2009}, who tabulates the cadaver data of Dempster. The comparison uses the same aggregation as above, restricted to the five segments both references cover, and the avatar closest to the reference subject of de Leva; a single shape suffices because neither quantity depends much on it, moving by at most \num{3.7} and \num{4.1} percentage points across the whole grid.

Table~\ref{tab:seg-inertia} reports the result. The radius of gyration agrees with the nearer of the two references to within \numrange{1}{3} percentage points on every segment, which is a stronger statement than the segmental masses: not only does each segment carry the right total, the tissue is arranged inside it as in measured bodies. The centre of mass agrees with Winter on every segment (\num{2.3} percentage points on average), while against de Leva three deviations stand out, of \numrange{7}{19} points: the trunk, the upper arm, and the female thigh. These are the segments the two conventions bound differently: Zatsiorsky cut at the hip joint centre and scanned with the arm abducted, which moves gluteal mass from the trunk into the thigh and deltoid mass out of the arm, whereas our voxel assignment gives that tissue to the nearest bone, the convention of Dempster. It is the boundary effect of the segmental masses, seen from a second direction.

\begin{table*}[t]
  \centering
  \small
  \caption{Segmental centre of mass and radius of gyration against de Leva~\cite{deleva1996} and Winter~\cite{winter2009}. The CoM position is measured from the proximal joint centre as a percentage of segment length; the radius of gyration is about a transverse axis through the segment CoM, also as a percentage of segment length. Our radius is the mean of the two principal radii perpendicular to the segment axis, and de Leva's is the mean of his sagittal and transverse values, which bracket the same quantity. Winter reports no radius for the trunk, and his data come from male cadavers, so his column does not vary with sex.}
  \label{tab:seg-inertia}
  \setlength{\tabcolsep}{5pt}
  \begin{tabular}{lrrrrrr}
    \toprule
    & \multicolumn{3}{c}{CoM position (\%)} & \multicolumn{3}{c}{Transverse radius (\%)} \\
    \cmidrule(lr){2-4} \cmidrule(lr){5-7}
    Segment & Ours & de Leva & Winter & Ours & de Leva & Winter \\
    \midrule
    \multicolumn{7}{l}{\textit{Male}, $\beta = (0,+2)$} \\
    Trunk       & 52.1 & 43.1 & 50.0 & 38.1 & 37.1 & --- \\
    Upper arm   & 38.7 & 57.7 & 43.6 & 33.2 & 27.7 & 32.2 \\
    Forearm     & 40.2 & 45.7 & 43.0 & 26.6 & 27.1 & 30.3 \\
    Thigh       & 43.6 & 41.0 & 43.3 & 31.1 & 32.9 & 32.3 \\
    Shank       & 42.7 & 44.0 & 43.3 & 25.6 & 24.9 & 30.2 \\
    \addlinespace
    \multicolumn{7}{l}{\textit{Female}, $\beta = (0,+2)$} \\
    Trunk       & 53.9 & 37.8 & 50.0 & 37.7 & 37.0 & --- \\
    Upper arm   & 39.3 & 57.5 & 43.6 & 33.4 & 26.9 & 32.2 \\
    Forearm     & 41.2 & 45.6 & 43.0 & 27.6 & 25.9 & 30.3 \\
    Thigh       & 43.2 & 36.1 & 43.3 & 31.2 & 36.6 & 32.3 \\
    Shank       & 41.3 & 43.5 & 43.3 & 25.1 & 26.5 & 30.2 \\
    \bottomrule
  \end{tabular}
\end{table*}

\begin{table}[t]
  \centering
  \small
    \caption{Composition of the reference corpus. Different bodies perform the same $972$ motions, and a rollout enters the dataset only if the avatar follows its reference without falling or tremor (Sec.~\ref{sec:supp-rollouts}).}
  \begin{tabular}{lrrr}
    \toprule
    Category & Motions & Share & Mean duration \\
    \midrule
    Turning             & 303 & \SI{31.2}{\percent} & \SI{5.4}{\second} \\
    Walking in a circle & 139 & \SI{14.3}{\percent} & \SI{7.4}{\second} \\
    Walking, medium     & 133 & \SI{13.7}{\percent} & \SI{5.2}{\second} \\
    Walking, slow       & 130 & \SI{13.4}{\percent} & \SI{6.5}{\second} \\
    Jogging             &  79 & \SI{8.1}{\percent}  & \SI{4.2}{\second} \\
    Walking backwards   &  73 & \SI{7.5}{\percent}  & \SI{5.4}{\second} \\
    Walking, fast       &  68 & \SI{7.0}{\percent}  & \SI{4.6}{\second} \\
    Other               &  47 & \SI{4.8}{\percent}  & \SI{4.7}{\second} \\
    \midrule
    Total               & 972 & \SI{100}{\percent}  & \SI{5.6}{\second} \\
    \bottomrule
  \end{tabular}
  \label{tab:motion-categories}
\end{table}

\section{Dataset}
\label{sec:supp-dataset}

\subsection{Composition}
\label{sec:supp-composition}
The corpus is locomotion throughout, but not of one kind: Tab.~\ref{tab:motion-categories} reports its composition. Turning accounts for almost a third of the motions, walking in a straight line at three speeds for another third, and the rest is divided between circular paths, walking backwards and jogging. Motions last \SI{5.4}{\second} at the median, between \SI{1.4}{\second} and \SI{10.0}{\second}.

Each motion carries natural-language descriptions, taken from the annotations of HumanML3D~\cite{guo2022} and KIT-ML~\cite{kitml} and attached to the clips. Every motion has at least one description and $5.3$ on average, most between $3$ and $7$: \num{5111} descriptions over the $972$ motions, of which \num{3883} are distinct sentences. The same descriptions are shared by all the executions of a motion across bodies.

The grid of avatars (Sec.~\ref{sec:avatar-generation}) covers body shapes that motion capture data represent poorly. The $484$ subjects of AMASS are concentrated around the mean shape, and each of them performs only a few motions (a median of $21$ clips per subject); towards the corners of our grid there are almost no subjects at all (Fig.~\ref{fig:body-coverage}). In our dataset, every avatar performs the same $972$ reference motions, and only the clips without falling or tremor are kept.

The dataset contains a total of $\num{45766}$ clips, performed by the $50$ avatars on the same $972$ reference motions. Clips are stored at \SI{100}{\hertz} and amount to \SI{1.41}{\hour} of movement per body on average, \SI{70.7}{\hour} in total.

Besides the joint coordinates of the avatar, each clip also comes with an SMPL-H~\cite{smpl} body. We fit it to the simulated trajectory, keeping the shape parameters pinned to those of the avatar and optimising only pose and translation, which amounts to inverting the retargeting of Sec.~\ref{sec:retargeting}. This gives every clip a body mesh, which is what metrics defined on the body surface, and any model or renderer that expects a human body rather than a musculoskeletal skeleton, require.

We do not include the muscle activations, although the simulator produces them: many different patterns of muscle activity produce the same motion, and MuscleMimic~\cite{musclemimic}, whose training recipe we follow, finds correlations between \num{0.2} and \num{0.6} between the activations of its policies and electromyography recorded during human walking. We therefore keep only quantities that the motion and the body constrain: the ground-reaction forces have to balance the acceleration of the body, whereas the activations are only one of the many patterns that produce the same motion.

\begin{figure*}[t]
  \centering
  \includegraphics[height=0.245\textwidth]{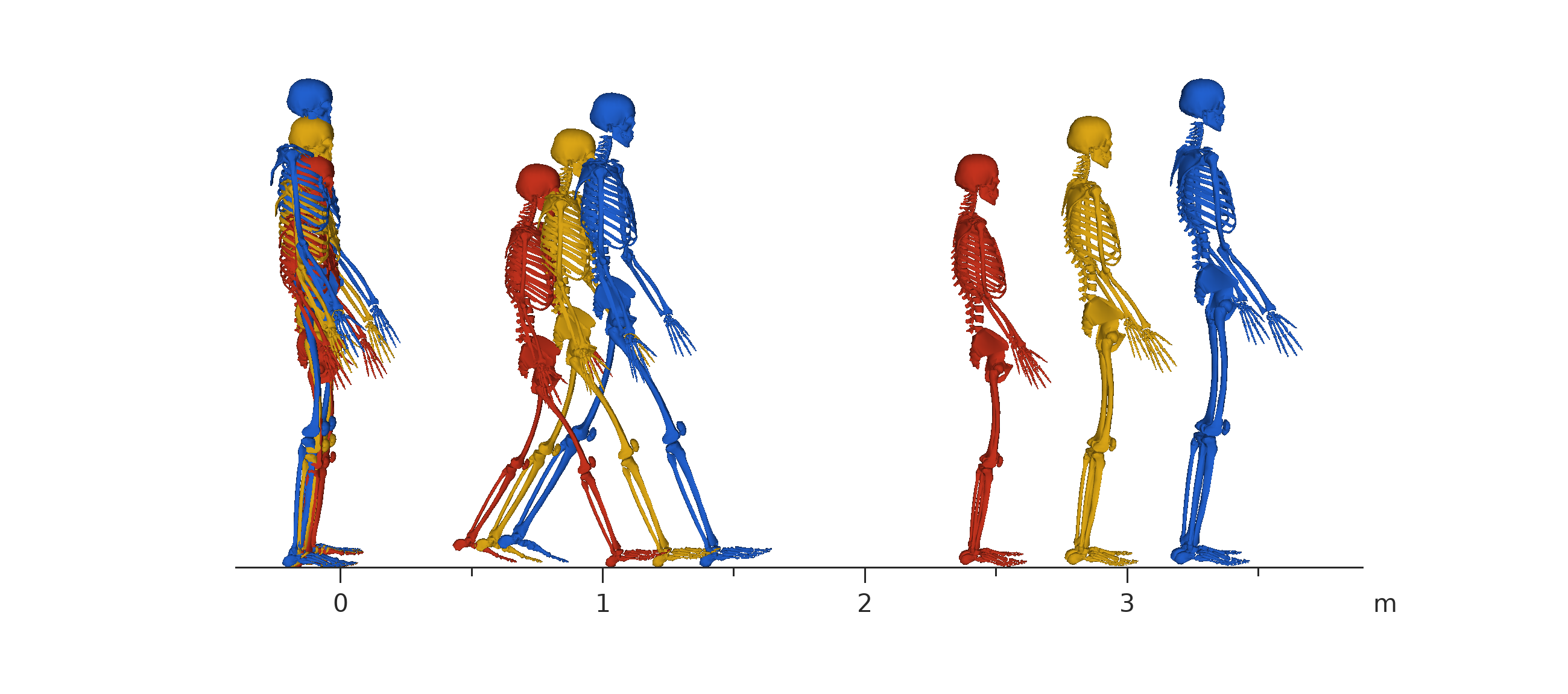}\hfill
  \includegraphics[height=0.245\textwidth]{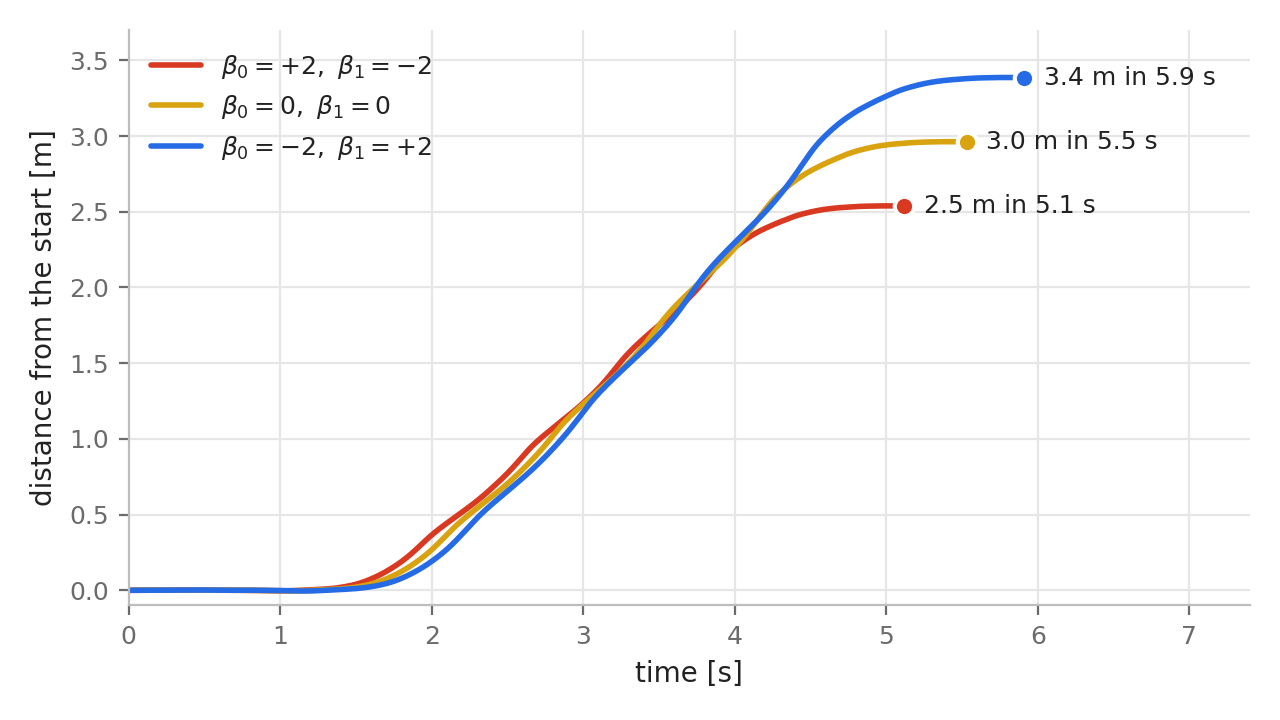}
  \caption{The same captured walk retargeted onto three male avatars on the diagonal of the shape grid along which leg length changes the most: $(\beta_0, \beta_1) = (+2, -2)$ in red, with a leg of \SI{0.70}{\meter}; the mean body $(0, 0)$ in yellow, \SI{0.81}{\meter}; and $(-2, +2)$ in blue, \SI{0.93}{\meter}. Leg length is measured hip to knee to ankle on the SMPL-H body of the avatar. \emph{Left:} the three references at the start, the middle and the end of their own duration, all starting from the same point. \emph{Right:} distance of the pelvis from the starting point over time. Because the root trajectory is scaled with the leg, the longer the leg the farther the avatar travels with the same number of steps (\SI{2.5}{\meter}, \SI{3.0}{\meter} and \SI{3.4}{\meter}); because time is scaled too, the references last \SI{5.1}{\second}, \SI{5.5}{\second} and \SI{5.9}{\second}, and the shorter the leg the earlier the avatar starts walking and the earlier it stops.}
  \label{fig:traj-scaling}
\end{figure*}

\subsection{Kinematic retargeting}
\label{sec:supp-retargeting}
Following MuscleMimic~\cite{musclemimic} we use GMR~\cite{gmr} to express the motions taken from AMASS into MyoFullBody skeleton representation $q_t$. Each motion is retargeted onto all the avatars of Sec.~\ref{sec:avatar-generation}, giving $50$ variants of the same motion across sexes and body shapes.

Changing the skeleton alone is not enough: a captured motion also carries the root trajectory and the timing of the subject who performed it, and an avatar with different legs cannot reproduce them without its stance foot sliding on the ground. We therefore rescale the motion together with the body. Let $s = L_{\beta} / L_{\mathrm{src}}$ be the ratio between the leg length of the SMPL-H body of the avatar and that of the captured subject, both measured hip to knee to ankle in the rest pose. The inverse kinematics tracks the SMPL-H body of the avatar; the displacement of the root from its starting point is multiplied by $s$, and time by $\sqrt{s}$. In this way each avatar performs a dynamically similar version of the motion, without being forced to follow the cadence of the captured subject. In the resulting references the stance foot moves by less than $2\%$ of the root speed on every body. An example of a rescaled trajectory is shown in Fig.~\ref{fig:traj-scaling}.

The retargeting is accurate to about \SI{21}{\milli\meter} of mean landmark error on the reference body, which is the residual discrepancy between two skeletons, the source SMPL-H of AMASS and the target $\mathcal{M}(\beta)$, that are anatomically similar but not identical.

\subsection{Imitation policies}
\label{sec:supp-policies}

Each avatar is given one control policy, trained to track its $972$ reference motions in simulation. The policy observes the current state of the model and the upcoming reference frames, and outputs excitations for the avatar muscles; the reward is the imitation reward of MuscleMimic~\cite{musclemimic}, which scores the per-frame agreement between the tracked landmarks of the avatar and those of the reference. Training uses PPO~\cite{schulman2017ppo} warm-started from the public pretrained checkpoint trained on KINESIS on the body $\mathcal{M}_0$. We keep the architecture and hyper-parameters of that recipe unchanged: we refer to KINESIS~\cite{kinesis} and MuscleMimic~\cite{musclemimic} for their description.

Training all $50$ bodies from the pretrained checkpoint would be wasteful, since neighbouring shapes require similar control. We therefore train two reference bodies, one per sex, at the centre of the grid, and warm-start every other body from the converged policy of its own reference body. This does not change how the cost scales with the number of bodies, which is linear in either case, but it considerably shortens the training of each of the remaining $48$ avatars. It also means that all the policies of one sex start from the same control strategy; since each body is then trained only until it passes the gate, part of that shared strategy may persist, which would make the policies more alike than independently trained ones and lead the dataset to understate, rather than exaggerate, the differences between bodies.

\subsection{Rollout generation and acceptance gate}
\label{sec:supp-rollouts}

The dataset itself is produced by rolling out the trained policy of each body on each of the $972$ motions. 

To ensure the quality of the generated rollouts, a sample is accepted only if:
\begin{itemize}
    \item the avatar must not fall or lose the reference.
    \item the landmark tracking error, the root-relative RMSE between the landmarks of the avatar and those of the reference, must stay below 5 centimeters.
    \item the relative joint-velocity error, which measures tremor, must stay below 1.
\end{itemize}

\noindent
Motions that do not meet these criteria are excluded from the dataset: the body did not execute them to the required standard, and a clip whose tracking degrades at the end would teach a generative model a relation between posture and forces that the simulator never endorsed. Out of the $\num{48600}$ rollouts attempted, $\num{2834}$ are discarded in this way (\SI{5.8}{\percent}), leaving $\num{45766}$ clips in the released dataset.

Among the accepted clips, how well a motion is executed still depends on the body and on the policy trained on that body: the median landmark tracking error ranges from \SI{2.3}{\centi\meter} on the best avatars to \SI{3.3}{\centi\meter} on the worst.

\subsection{Forces and centres of pressure}
\label{sec:supp-forces}

The ground reaction forces stored with the clips are consistent with the motion they accompany. We express them in units of body weight (BW): a force $F$ measured in newtons on an avatar of total mass $m$ is reported as
\begin{equation}
  \hat{F} \;=\; \frac{F}{m\,g}, \qquad g = \SI{9.81}{\meter\per\second\squared},
  \label{eq:bw}
\end{equation}
so that $\hat{F} = 1$ means a force equal to the weight of that avatar. For the reference male avatar, of mass \SI{86.9}{\kilo\gram}, one BW is \SI{853}{\newton}. The normalisation makes bodies of different mass comparable: the same force in newtons is a large load for a light body and a small one for a heavy body, whereas the same value in BW means the same load relative to the body that bears it. 

\begin{figure}[t]
  \centering
  \includegraphics[width=0.8\linewidth]{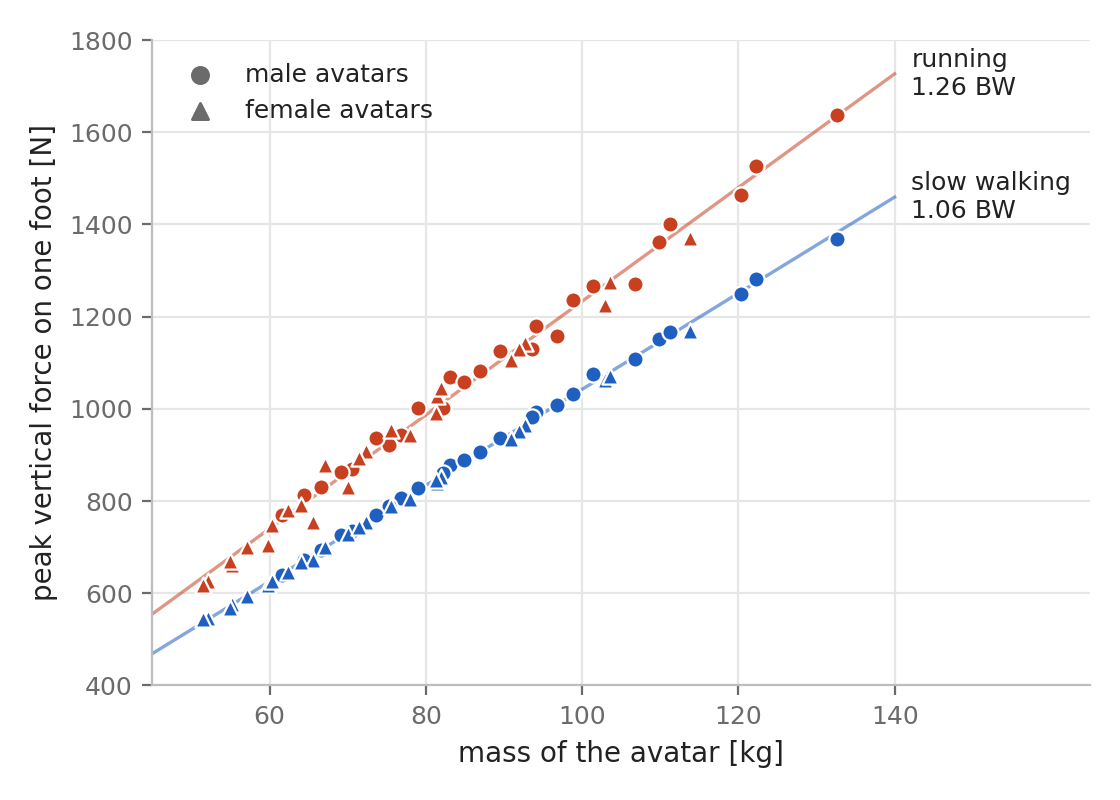}
  \caption{Heavier avatars produce larger forces. Each point is one of the $50$ avatars (circles: male, triangles: female): its mass against the peak vertical force on one foot, taken as the median over its clips of slow walking (blue) and of jogging (red), the two kinds of motion with the lowest and the highest peak. The lines are the proportionality $F = k\,m\,g$, with $k$ the mean peak in body weight for that kind of motion.}
  \label{fig:peak-mass}
\end{figure}

Over all the clips, the total vertical force of the two feet, averaged over a clip, is $1.000 \pm 0.003$~BW: on average the ground supports exactly the weight of the body. The peak vertical force on a single foot is $1.13 \pm 0.07$~BW (Fig.~\ref{fig:peak-mass}) and the peak horizontal force is $0.20 \pm 0.05$~BW, both in the range expected for walking. Peaks are measured as the 95th percentile over the frames of a clip rather than as the maximum, because the maximum is set by a brief transient at foot contact, where the vertical force on a foot reaches $1.44 \pm 0.28$~BW. The peak depends on the motion, from $1.06$~BW in slow walking to $1.26$~BW in jogging. 

The centre of pressure of each foot stays under that foot. Over a clip it travels about \SI{21}{\centi\meter} along the foot, from the heel to beneath the toes, as the load rolls forward during stance, and it stays within \SI{3}{\centi\meter} of the midline of the foot, that is, within its width.

\begin{figure}[t]
  \centering
  \includegraphics[width=0.9\linewidth]{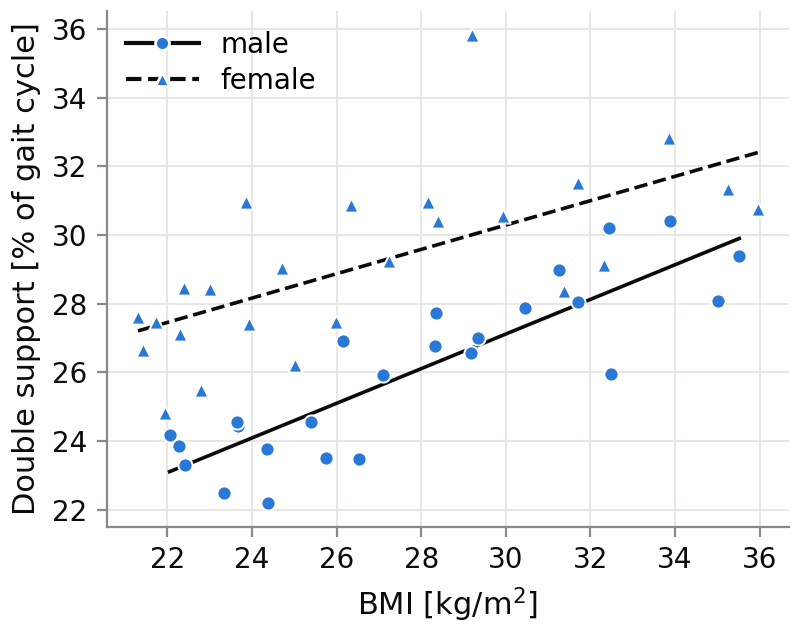}
  \caption{Double support grows with the body mass index. Each point is one of the $50$ avatars (circles: male, triangles: female): the fraction of the gait cycle spent with both feet on the ground, averaged over all its clips, against its body mass index. The lines are the fit within each sex, of slope \num{0.50} ($r = 0.87$) for the male avatars and \num{0.35} ($r = 0.65$) for the female ones; at equal body mass index the female avatars stay on two feet \num{3.6} points longer. The metric DS $\sim$ BMI of Sec.~\ref{sec:supp-gait} fits the same relation with one slope common to the two sexes, on the test motions.}
  \label{fig:double-support}
\end{figure}

\begin{figure}[t]
  \centering
  \includegraphics[width=\linewidth]{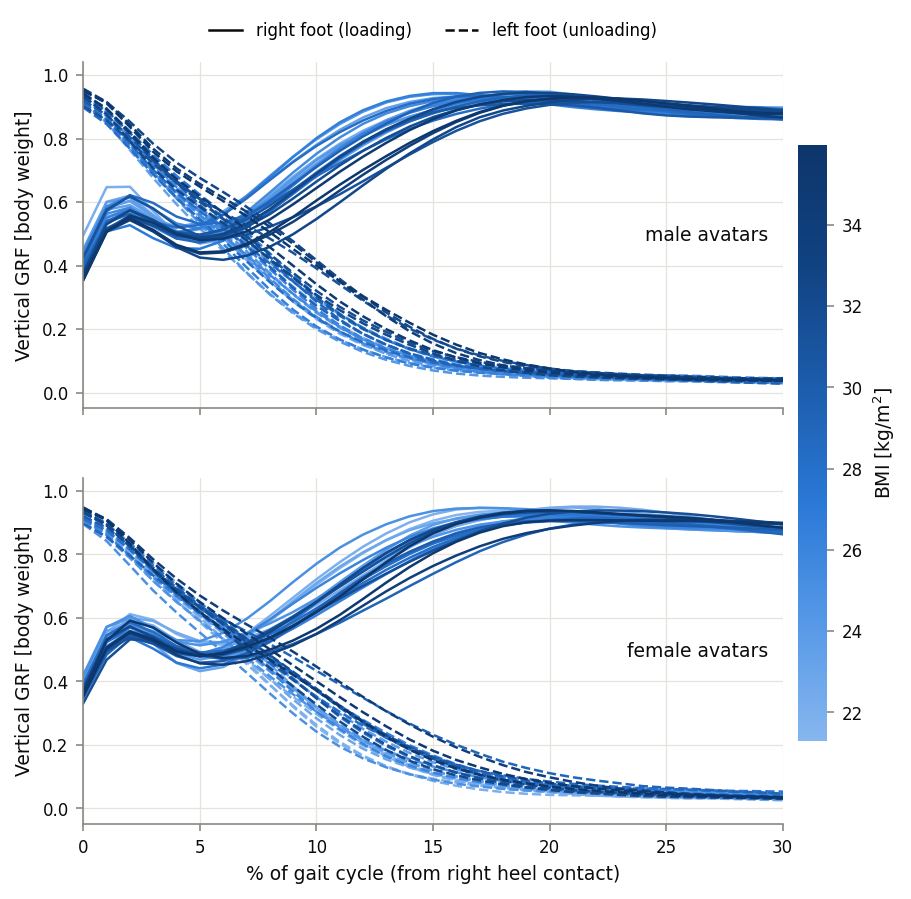}
  \caption{Transfer of the weight at the beginning of the gait cycle. Vertical ground-reaction force, in body weight, on the right foot that is landing (solid) and on the left foot that is leaving the ground (dashed), from the contact of the right heel. Each curve is one avatar, averaged over all its gait cycles, and its colour is the body mass index. Top: male avatars; bottom: female avatars.}
  \label{fig:weight-transfer}
\end{figure}

Not every difference between the bodies is prescribed by the retargeting. The rule of Sec.~\ref{sec:retargeting} stretches the timing of a motion uniformly, so it leaves unchanged the fraction of the gait cycle in which both feet are on the ground. In the dataset this fraction is set by the policies, and it depends on the build of the body (Fig.~\ref{fig:double-support}): it is \SI{27.6}{\percent} of the cycle on average, and within each sex it grows with the body mass index, by \num{0.50} percentage points per unit in the male avatars ($r = 0.87$) and by \num{0.35} in the female ones ($r = 0.65$). Across the grid this amounts to \num{6.8} points for the male avatars and \num{5.2} for the female ones. Heavier bodies thus spend more time on two feet, which is also what is observed in people with obesity~\cite{lockhart2019}. The same holds for the transfer of the weight from one foot to the other (Fig.~\ref{fig:weight-transfer}): it lasts \SI{15.6}{\percent} of the cycle on average, and in heavier bodies the loading foot takes over more slowly, by \num{0.26} percentage points per unit of body mass index in the male avatars ($r = 0.85$) and \num{0.23} in the female ones ($r = 0.68$).

\subsection{Comparison with measured forces}
\label{sec:supp-forces-real}

\begin{figure*}[t]
  \centering
  \includegraphics[width=0.9\textwidth]{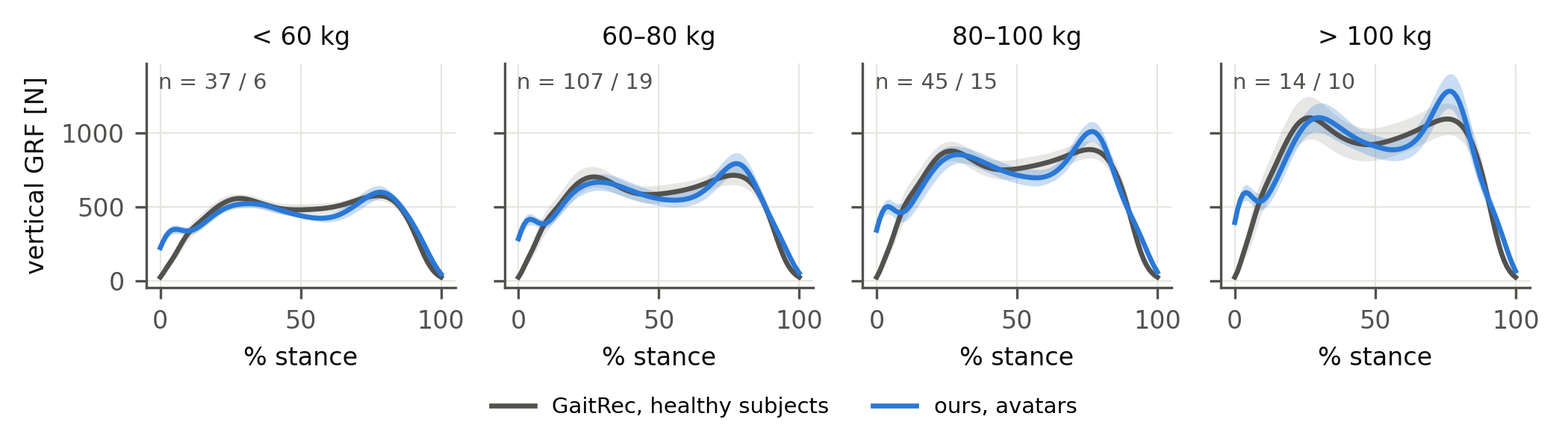}
  \caption{Simulated and measured forces on bodies of different mass. Vertical ground-reaction force of the right foot during stance, in newtons, in slow walking ($0.98$~\si{\meter\per\second}). Grey: the \num{203} healthy subjects of GaitRec~\cite{gaitrec}; blue: our $50$ avatars, from their stances at the same speed. Each column is a class of body mass, and $n$ gives the number of subjects and of avatars in it. Lines: mean; bands: one standard deviation across subjects or avatars. The mean masses of subjects and avatars in a class differ by at most \SI{2}{\kilo\gram}.}
  \label{fig:gaitrec}
\end{figure*}

The forces of the dataset are consistent with the motion by construction, but they come from a simulated contact and from scaled muscles, so we compare them with forces measured on people of different mass. GaitRec~\cite{gaitrec} records the ground-reaction forces of \num{211} healthy subjects, from \SIrange{41}{143}{\kilo\gram}, walking over force plates at three speeds. We use the slow one ($0.98 \pm 0.14$~\si{\meter\per\second}, \num{203} subjects in shoes). On our side, we detect the stances of the right foot as GaitRec does, as the frames in which the vertical force exceeds \SI{25}{\newton}, and keep those, in the straight walking clips of all the $50$ avatars, whose speed falls within one standard deviation of the slow one (\num{7240} stances). Avatars and subjects are grouped into four classes of body mass, whose mean masses differ by at most \SI{2}{\kilo\gram} (Fig.~\ref{fig:gaitrec}).

In newtons the force grows with the mass as it does in people. Divided by the body weight, the four classes overlap, in the avatars as in the subjects, also above \SI{100}{\kilo\gram}. In every class the mean curves have a correlation of \num{0.93}. Most of the difference (\SIrange{59}{72}{\percent} of its square) lies in the first \SI{10}{\percent} of the stance, where the simulated contact produces a sharp impact; from there on the correlation is between \num{0.96} and \num{0.97}, and the RMS difference between \num{0.06} and \num{0.08}~BW. The avatars also push off harder than the subjects (second peak of $1.16$ against $1.05$~BW), and at the same speed their stance is shorter ($0.68$ against \SI{0.83}{\second}): they walk with a higher cadence.

\section{Task and models}
\label{sec:supp-method}

\subsection{Representation}
\label{sec:supp-representation}

The absolute position of the pelvis on the floor and the direction it faces do not belong to the motion: the same walk towards the north or towards the east is the same motion. As in HumanML3D~\cite{guo2022}, we therefore replace them with their change between consecutive frames. Let the \emph{heading} be the rotation of the pelvis about the vertical axis. The pose at frame $t$ is described by \num{92} numbers:
\begin{itemize}
  \item the change of heading from frame $t$ to frame $t+1$ (\num{1} number);
  \item the horizontal displacement of the pelvis from frame $t$ to frame $t+1$, expressed in the heading frame (\num{2});
  \item the height of the pelvis (\num{1});
  \item the rest of the rotation of the pelvis, i.e., how it tilts, in the continuous six-dimensional representation of~\cite{zhou2019continuity} (\num{6});
  \item the \num{82} joint coordinates, unchanged.
\end{itemize}
The template has \num{129} coordinates; as in MuscleMimic~\cite{musclemimic}, the finger joints are removed, which leaves the \num{7} of the root and the \num{82} above. The transformation loses nothing but the initial position and heading. The force on each foot is expressed in the heading frame, as its forward, sideways and vertical components. The centre of pressure of each foot is its position relative to the ankle of that foot, in the same frame; it is defined only while the foot is on the ground, and in the other frames it does not enter the training loss. The sequences are sampled at \SI{20}{\hertz}, one frame in five of the stored clips. Each of the \num{104} channels is standardised with its mean and standard deviation over the training set, and so is $\beta$.

\subsection{Models from the literature}
\label{sec:supp-baselines}

The training budgets follow the recipe of each model and are not matched across models. In the models with two stages, the variant \emph{+ Body + Forces} extends the autoencoder to the \num{104} channels and leaves the generator unchanged.

\paragraph{MDM.} The transformer encoder of MDM~\cite{tevet2023mdm}, with a frozen CLIP ViT-B/32 text encoder and \num{50} diffusion steps on a cosine noise schedule. It is trained for \num{2000} epochs with batch \num{64}, and sampled with classifier-free guidance of scale \num{2.5}. In the variant \emph{+ Body + Forces} it generates the \num{104} channels with its reconstruction loss only.

\paragraph{MARDM.} An autoencoder without conditioning, trained for \num{50} epochs with batch \num{256} on windows of \num{64} frames, and a masked autoregressive generator trained with flow matching for \num{500} epochs with batch \num{64}, on the frozen final autoencoder. Sampling uses \num{18} masked iterations, the dopri5 ODE solver and classifier-free guidance of scale \num{2.5}. In the variant \emph{+ Body} the vector $\mathbf{b}$ is given to the generator only, and is kept in both terms of the guidance.

\paragraph{MotionGPT3.} A variational autoencoder without conditioning, trained for \num{150000} updates with batch \num{256}, and the text and motion backbone of MotionGPT3, trained in three stages (stage 1: \num{100000} updates; stage 2: \num{75000} and \num{225000}; stage 3: \num{50000}) with an effective batch of \num{64}. Sampling uses \num{100} steps and guidance scale \num{1.0}. In the variant \emph{+ Body} the vector $\mathbf{b}$ is given to the backbone and the autoencoder is unchanged; in the variant \emph{+ Body + Forces} the autoencoder and the generation extend to the \num{104} channels, with reconstruction weight one on the forces and on the centres of pressure.

\paragraph{Shape My Moves.} An autoencoder trained for \num{300000} steps with batch \num{256} on windows of \num{64} frames, with weight \num{0.01} on its floating, sliding and bone losses, and a language model trained for \num{150000} steps with batch \num{64}, on the frozen final autoencoder. In the pose-only variant the autoencoder uses $\beta$, and the language model receives, next to the caption, a textual description of the body that includes the sex, and generates both the motion tokens and $\beta$. In the variant \emph{+ Body} the vector $\mathbf{b}$ is given to both stages, also at inference, and $\beta$ is no longer predicted.

\subsection{\ours}
\label{sec:supp-ours}

\paragraph{Generator and autoencoder.} \ours{} uses the generator and the encoder of MARDM + Body + Forces (App.~\ref{sec:supp-baselines}) unchanged. The autoencoder is convolutional and maps every four frames of the \num{104} channels to a latent of \num{512} numbers. Sampling is that of MARDM: \num{18} masked iterations and classifier-free guidance of scale \num{2.5}, with the weights of the exponential moving average.

\paragraph{A decoder for imprecise latents.} The decoder is trained on windows of \num{64} frames of the training split. To the latent $\mathbf{z}$ of each window we add Gaussian noise, $\mathbf{z} + u\,\sigma\,\mathbf{s} \odot \boldsymbol{\epsilon}$, with $u \sim \mathcal{U}(0, 1)$ drawn per window, $\sigma = 0.3$ and $\mathbf{s}$ the standard deviation of each latent channel over the training split, and the decoder has to reconstruct the clean window, with the reconstruction loss $\mathcal{L}_{\mathrm{rec}}$ of the MARDM autoencoder. The generated latents of MARDM differ from those of the recorded clips about as much as a noise of \numrange{0.15}{0.25} deviations: the noise therefore reaches a level above the deviation of the generated latents, and the decoder sees every level up to it.

\paragraph{Output in body units.} Three groups of channels grow with the size of the body: the height of the pelvis, its displacement between consecutive frames and the ground-reaction forces. The decoder of MARDM outputs them in absolute units, learned on the \num{50} training bodies, and outside the grid the height of the body is wrong by centimetres (Sec.~\ref{sec:exp-newbodies}). The decoder of \ours{} outputs them in units of the body: the height of the pelvis divided by the height of the pelvis of the avatar standing in the rest pose, $H$; the displacement by the length of its leg, $L$, measured as in the retargeting (Sec.~\ref{sec:retargeting}); the forces by its weight, $W = M g$. The three scales are computed from $\beta$ and $g$ alone, which is all the model receives about the body. $H$ and $L$ are first measured on the SMPL-H body in the rest pose, as the height of the pelvis joint above the lowest vertex and as the distance from the hip to the ankle. The avatar, however, is not the SMPL-H body: its pelvis is about \SI{1}{\percent} lower and its leg about \SI{7}{\percent} longer, by amounts that change with the shape. We therefore multiply $H$ and $L$ by the ratio between the avatar and SMPL-H, written as a cubic polynomial in $\beta_0$ and $\beta_1$ for each sex and fitted once, by least squares, on the \num{50} training avatars. The mass cannot be read from SMPL-H, so the logarithm of $M$ is a polynomial of the same form, fitted on the masses of the same avatars. These fits are fixed before training and contain no learned parameter of the network. On the training avatars the three scales are exact to within \SI{0.4}{\milli\meter}, \SI{0.01}{\milli\meter} and \SI{0.25}{\percent}; on the \num{24} new bodies of Sec.~\ref{sec:exp-newbodies}, which do not enter the fit, to within \SI{2.7}{\milli\meter}, \SI{0.01}{\milli\meter} and \SI{1.4}{\percent}. Each of these channels is divided by the ratio between the scale of the body and its mean over the training bodies, so that on an average body the output does not change and the decoder can start from that of MARDM. The other channels, the joint coordinates and the centres of pressure relative to the ankle, are unchanged, and the losses below are computed after bringing the channels back to absolute units.

\paragraph{Physical losses.} From the decoded window we recover $\mathbf{q}_t$ and, with a differentiable forward kinematics on the model of the avatar, the position of its collision geometry, the same on which the metrics of Sec.~\ref{sec:supp-kinematic} are computed. For each foot $f$ let $u_f = \hat{F}_{f,z} / (m g)$ be the decoded vertical force in units of body weight, with $m$ the mass of the avatar, and $h_f$ the height of the lowest point of that foot; let $h_b$ be that of the whole body. With $[x]_+ = \max(0, x)$, the terms are:
\begin{itemize}
  \item \textbf{Support.} A foot receives force only while it is on the ground: $[u_f]_+ \cdot [h_f - \SI{1}{\milli\meter}]_+$.
  \item \textbf{Penetration.} The body does not enter the floor by more than a centimetre: $[-h_b - \SI{10}{\milli\meter}]_+$.
  \item \textbf{Off force.} In the frames in which the true force on a foot is zero, the decoded one has to be zero too: $\lVert \hat{\mathbf{F}}_f \rVert / (m g)$ on those frames.
  \item \textbf{Sliding.} In the frames in which the true foot is loaded and on the ground, the decoded foot must not slide: the horizontal speed of the material point under the foot, as in the foot slip of Sec.~\ref{sec:supp-kinematic}.
  \item \textbf{Newton.} The norm of the residual $\mathbf{r}(t)$ of Sec.~\ref{sec:supp-dynamic}.
  \item \textbf{Euler.} The norm of the horizontal components of $\boldsymbol{\tau}(t)$ of Sec.~\ref{sec:supp-dynamic}, on the same frames as the metric. Its gradient reaches only the forces and the centres of pressure: through the motion, the decoder would lower it by damping the movement.
\end{itemize}
The decoded vertical force is moreover rectified at the output, so the ground cannot pull by construction. The total loss is $\mathcal{L} = \mathcal{L}_{\mathrm{rec}} + \sum_k \lambda_k \mathcal{L}_k$ over the six terms.

\paragraph{Decoder.} The decoder starts from that of MARDM. The reconstruction loss is the one of the MARDM autoencoder: the Smooth-L1 error on the standardised channels, averaged separately over the \num{92} pose channels, the \num{6} channels of the forces and the \num{6} channels of the centres of pressure, these only where the centre of pressure is defined, and summed with weight one. The standard deviations $\mathbf{s}$ of the latent channels are measured once on \num{4096} windows of the training split. The rectification clips the two channels of the vertical force at the standardised value of zero newtons.

\paragraph{Scales and weights.} Each term is divided by a scale that brings it to order one, averaged over the frames and the feet it applies to, and weighted by $\lambda$ (Table~\ref{tab:loss-weights}). The contact terms act only where the ground truth says they should: the off force on the frames in which the true foot is unloaded, the sliding on those in which it is loaded and on the floor. Two terms have a tolerance, below which nothing is penalised: \SI{1}{\milli\meter} for the support, the height at which the loaded feet rest in the training data, and \SI{10}{\milli\meter} for the penetration, because the simulated contact itself lets the body sink into the floor by up to about a centimetre. The Newton and Euler terms are the residuals of Sec.~\ref{sec:supp-dynamic}; the Newton term skips the frames in which a part of the body other than the feet touches the floor.

\begin{table}[t]
  \centering
  \small
   \caption{Scales and weights of the physical losses of \ours.}
  \begin{tabular}{lrr}
    \toprule
    Term & Scale & $\lambda$ \\
    \midrule
    Support     & \SI{1}{\centi\meter}          & 0.01 \\
    Penetration & \SI{1}{\centi\meter}          & 0.01 \\
    Off force   & 0.1 BW                        & 0.01 \\
    Sliding     & \SI{0.1}{\meter\per\second}   & 0.003 \\
    Newton      & 0.1                           & 0.003 \\
    Euler       & 0.02                          & 0.005 \\
    \bottomrule
  \end{tabular}
  \label{tab:loss-weights}
\end{table}

\paragraph{Training.} AdamW, with learning rate \num{e-4} after a linear warm-up of \num{500} steps and no weight decay, batch \num{256}, \num{10000} steps: about \SI{70}{\minute} on one RTX 5090.

\section{Evaluation metrics}
\label{sec:supp-metrics}

We group the metrics by what each one needs in order to be computed (Table~\ref{tab:metrics}): the motion alone, the motion and its forces, the forces of the two feet over the gait cycle, the policy of the avatar, or a pretrained text and motion encoder. This section defines each of them; Sec.~\ref{sec:supp-validation} tests on the dataset itself which of them see whether a motion fits its body.

\subsection{Kinematic plausibility}
\label{sec:supp-kinematic}

These metrics are computed from the joint trajectory alone, on the collision geometry of the avatar: the \num{87} primitives on which the simulator enforces contact. Let $z_i(t)$ be the height of the lowest point of collision geom $i$ at frame $t$, in world coordinates, in which the floor is the plane $z = 0$, and $\mathrm{lo}(t) = \min_{i \in \mathcal{G}} z_i(t)$ the height of the lowest point of the body.

\paragraph{Ground distance ($\downarrow$).} The distance of the body from the floor, on either side of it, averaged over the clip, in millimetres:
\begin{equation}
  \texttt{Ground} \;=\; \tfrac{1}{T}\textstyle\sum_t \lvert \mathrm{lo}(t) \rvert .
\end{equation}
\emph{Penetration} is the negative part of $\mathrm{lo}(t)$, $\max(0, -\mathrm{lo}(t))$, a body partly inside the floor; \emph{floating} is its positive part, $\max(0, \mathrm{lo}(t))$, a body that touches nothing. At every frame at most one of the two is non-zero, so the ground distance is exactly the mean penetration plus the mean floating, two halves of the same error, a body at the wrong height. We report the sum because a model can trade one for the other: lifting the whole body lowers its penetration and raises its floating. The sum cannot be improved in this way, and it ranks the models with a single number. Every frame counts, with its distance. The simulator produces contact forces through a small interpenetration of the foot and the floor, so the ground truth rests a few millimetres inside it.

\paragraph{Foot slip ($\downarrow$).} For each foot we follow the material point under it: the lowest point of the foot at frame $t$ is carried with the foot to frame $t+1$, and $v_L(t)$, $v_R(t)$ are the horizontal speeds of these points, so that a foot that rolls from heel to toe without sliding contributes zero. In locomotion at least one foot is planted at every instant, and we measure the slower of the two, in centimetres per second:
\begin{equation}
  \texttt{Slip} \;=\; \tfrac{1}{T-1}\textstyle\sum_t \min\bigl(v_L(t),\, v_R(t)\bigr) .
\end{equation}
Slip is a question about the feet, and is restricted to their geoms (\num{5} per side, on the calcaneus and toes bodies). At each frame, and for each foot, we take the lowest of the five as the contacting geom. Tracking the contact point itself would be wrong: as the foot rolls from heel to toe, the lowest point migrates across the sole, adding tens of centimetres per second of apparent sliding to a planted foot. We therefore follow the \emph{material} point instead. The contact point $p_t$ is expressed in the local frame of its geom, $\ell = R_t^\top (p_t - P_t)$, and transported with that geom's pose to the next frame, $\hat{p}_{t+1} = P_{t+1} + R_{t+1}\ell$:
\begin{equation}
  v(t) \;=\; \frac{\lVert (\hat{p}_{t+1} - p_t)_{xy} \rVert}{\Delta t} .
\end{equation}
Only the horizontal component is kept, since lifting a foot is not sliding, and rolling without slipping contributes exactly zero.

The usual definition of foot slip measures the speed of a foot while it is on the ground, and decides that it is on the ground from its height above the floor. This rule fails when the body is at the wrong height: if the body floats, no foot is found in contact and the slip is zero; if it sinks, the swinging foot is counted as in contact and its speed is counted as slip. We avoid the decision altogether. In walking, one foot always supports the body and should be still, so in each frame we take the speed of the slower of the two feet. No threshold enters, and shifting the motion up or down leaves the value unchanged: the metric is independent of the ground distance.

The definition has two limits. First, it is a lower bound: when both feet are on the ground and only one of them slides, the still one is measured and the slip is missed. Second, it assumes that one foot is always on the ground. In a flight phase both feet move, and those frames would count as slip; this does not happen in our motions, which are all walks.

\subsection{Dynamic consistency}
\label{sec:supp-dynamic}

This family also uses the forces, and is reported only for the models that generate them. Its metrics come from physical laws, so the optimum is zero rather than the value of the ground truth. On the ground truth the residuals are not zero either, because they are computed as for a generated sample: the simulator integrates every \SI{2}{\milli\second}, while the accelerations are finite differences between frames \SI{50}{\milli\second} apart. Their value on the ground truth is the floor of the evaluation.

\paragraph{Newton residual ($\downarrow$).} The forces of the ground and of gravity account for the acceleration of the centre of mass. With $\mathbf{F}_L, \mathbf{F}_R$ the ground-reaction forces on the two feet, $m$ the total mass of the avatar and $\mathbf{a}_G$ the acceleration of its centre of mass, computed from the joint trajectory on the avatar model, the residual in units of body weight is
\begin{equation}
  \mathbf{r}(t) \;=\;
  \frac{\mathbf{F}_L + \mathbf{F}_R - m g \hat{\mathbf{z}}
        - m\,\mathbf{a}_G}{m g} .
\end{equation}
We report the median of $\lVert \mathbf{r}(t) \rVert$ over the frames of a clip, averaged over the clips, in percent of body weight (\% BW): it tests \emph{how much} force the ground exerts, not where. The first and the last two frames of a clip are excluded, and no frame is selected by the force: a model that emits no force has a residual close to \SI{100}{\percent}, the whole weight of the body being unaccounted for. The residual needs only the total mass and the trajectory of the centre of mass. It does not use the centres of pressure, so it says nothing about where the forces are applied.

\paragraph{Euler residual ($\downarrow$).} The moment of the ground forces about the centre of mass $\mathbf{G}$ accounts for the rate of change of the angular momentum $\mathbf{H}_G$:
\begin{equation}
  \boldsymbol{\tau}(t) \;=\; \frac{1}{m g h}
  \Bigl[\, \textstyle\sum_{k} (\mathbf{c}_k - \mathbf{G}) \times \mathbf{F}_k
  \;-\; \dot{\mathbf{H}}_G \Bigr] ,
\end{equation}
where $\mathbf{c}_k$ is the centre of pressure of foot $k \in \{L, R\}$ and $h$ the height of the centre of mass of the avatar in the rest pose. We report the norm of its horizontal components, with the median over the frames and the mean over the clips, multiplied by \num{100}. It tests \emph{where} the forces are applied, and is nearly insensitive to their size. $\mathbf{G}$ and $\mathbf{H}_G$ are computed from the joint trajectory on the avatar model. The height $h$ is a constant of the avatar, so that a value of \num{1} is about the body weight displaced by \SI{1}{\centi\meter}. We keep only the horizontal components, because the vertical one does not close on exact data: reducing the contact of a foot to a force applied at its centre of pressure discards the free moment about the vertical axis. The frames in which the feet carry less than \SI{5}{\percent} of body weight are excluded. A foot in the air has no centre of pressure and contributes no moment. If a foot has no centre of pressure but carries more than \SI{1}{\newton}, its moment cannot be computed, and the frame is excluded. Since smaller forces even lower the residual, it is read next to the Newton residual.

\paragraph{Negative force ($0$).} The ground can push a foot but cannot pull it: the negative part of the vertical force, summed over the two feet, averaged over the frames of the clip, in thousandths of body weight:
\begin{equation}
  \texttt{Neg} \;=\; \frac{1000}{T} \sum_t
  \frac{\max(0, -F_{L,z}(t)) + \max(0, -F_{R,z}(t))}{m g} .
\end{equation}
It measures an intensity, not the fraction of frames in which the force is negative. No threshold enters, and the optimum is exactly zero: the forces of the simulator never pull, and the ground truth scores exactly zero.

\subsection{Gait}
\label{sec:supp-gait}

The residuals of Sec.~\ref{sec:supp-dynamic} see the two feet together. The Newton residual depends on the sum of the two forces, so a redistribution between the feet that preserves it is invisible by construction; the Euler residual, a median over the frames, moves little when the transfer of the weight is displaced in time, because the double supports are about a quarter of the frames (Sec.~\ref{sec:supp-validation}). Forces that share the load between the feet in the wrong way pass both. The next three metrics measure that sharing, which is also where the body has an effect that scaling the motion cannot reproduce: the retargeting leaves the double support unchanged, yet in the data it grows with the body mass index (Sec.~\ref{sec:dataset-content}).

\paragraph{Contacts and gait cycles.} All three use only the vertical forces of the two feet, with a foot on the ground when its vertical force exceeds \SI{5}{\percent} of body weight. The contacts are cleaned by closing the gaps of at most \SI{50}{\milli\second} and dropping the contacts shorter than \SI{100}{\milli\second}. The metrics are computed on the valid gait cycles of a clip: from one contact of the right foot to the next, with exactly one contact of the left foot in between, lasting \SIrange{0.6}{2.5}{\second}, with the pelvis advancing by at least half a leg, which excludes stepping on the spot and turning in place. A clip without a valid cycle does not enter the gait metrics.

\paragraph{Double support ($\approx$ GT).} The percentage of the gait cycle in which both feet are on the ground, averaged over the cycles of a clip and then over the clips.

\paragraph{Stance RMS ($\downarrow$).} This metric compares the shape of the vertical force on a foot during stance: the rise after contact, the first peak, the valley and the push-off. A stance is a contact of either foot that begins inside a valid gait cycle and lies entirely within the clip. The instants of contact and of lift-off are found by interpolating the force between the two frames in which it crosses the threshold. The duration of the stance, and with it the normalised time, is then not limited to multiples of the frame interval. For every stance we take the vertical force in body weight at \num{21} instants $u_j$ of the normalised stance, one every \SI{5}{\percent}, and average these curves over all the stances of the test set, which gives a mean curve $\bar{f}_{\mathrm{gen}}$ for the generated forces and $\bar{f}_{\mathrm{rec}}$ for the recorded ones. With $\Delta_j = \bar{f}_{\mathrm{gen}}(u_j) - \bar{f}_{\mathrm{rec}}(u_j)$, the metric is their root mean square difference, in percent of body weight:
\begin{equation}
  \texttt{StanceRMS} \;=\; 100 \sqrt{\tfrac{1}{21} \textstyle\sum_{j=1}^{21} \Delta_j^2 } .
\end{equation}
It does not depend on how long the stance lasts, which the double support measures.

\paragraph{Double support against BMI ($\approx$ GT).} The effect of the body on the double support: for every motion performed by at least \num{10} bodies, we subtract from the double support of each clip its mean over the bodies that perform the motion, average these differences per body, and fit them against the body mass index by least squares, with an intercept per sex, $a\,\mathrm{BMI} + b + c\,[\text{female}]$. The metric is the slope $a$, in percentage points per unit: \num{0.39} for the recorded forces, and $0 \pm \num{0.02}$ for an output that ignores the body, obtained by shuffling the bodies among the clips of each motion (Sec.~\ref{sec:supp-validation}).

The last two metrics, like the Fr\'echet distances, are computed once on the whole population.

\subsection{Execution in simulation}
\label{sec:supp-sim}

\paragraph{Tracking error ($\downarrow$).} The previous families inspect the generated motion as it is; this one asks whether the body can perform it. Each generated motion is given as the reference to the imitation policy of its avatar, the same that produced the dataset, and the simulator executes it; the error is the one by which the simulator itself measures imitation~\cite{musclemimic}. It uses \num{16} points of the body, the trunk, the head and, on each side, the shoulder, elbow, hand, hip, knee, ankle and toes, relative to the pelvis. Let $\mathbf{x}_0(t)$ be the position of the pelvis, $\mathbf{x}_i(t)$ that of the \num{16} points, $i = 1, \dots, 16$, and $\mathbf{p}_i = \mathbf{x}_i - \mathbf{x}_0$. The error at frame $t$ is the root mean square, over points and coordinates, of the difference between the executed and the generated motion:
\begin{equation}
  e(t) \;=\; \sqrt{\frac{1}{3 \cdot 16} \sum_{i=1}^{16}
  \bigl\lVert \mathbf{p}_i^{\mathrm{sim}}(t) - \mathbf{p}_i^{\mathrm{gen}}(t) \bigr\rVert^2 } .
\end{equation}
We report its mean over all the frames of the clip, then over the clips, in millimetres. The rollout lasts for the whole clip and is never interrupted: we use neither the termination rule of the simulator nor any other criterion of failure, and a motion that cannot be executed is penalised through the error it accumulates in the rest of the clip. The value therefore combines how often the motion is lost, how early, and how far the body ends from it. Being relative to the pelvis, it does not include the drift of the whole body across the floor. The generated motions, at \SI{20}{\hertz}, are interpolated to the \SI{100}{\hertz} of the policy. The ground-truth row, the recorded motions executed through the same procedure, gives the level to read the other rows against.

\begin{figure*}[t]
  \centering
  \includegraphics[width=0.8\linewidth]{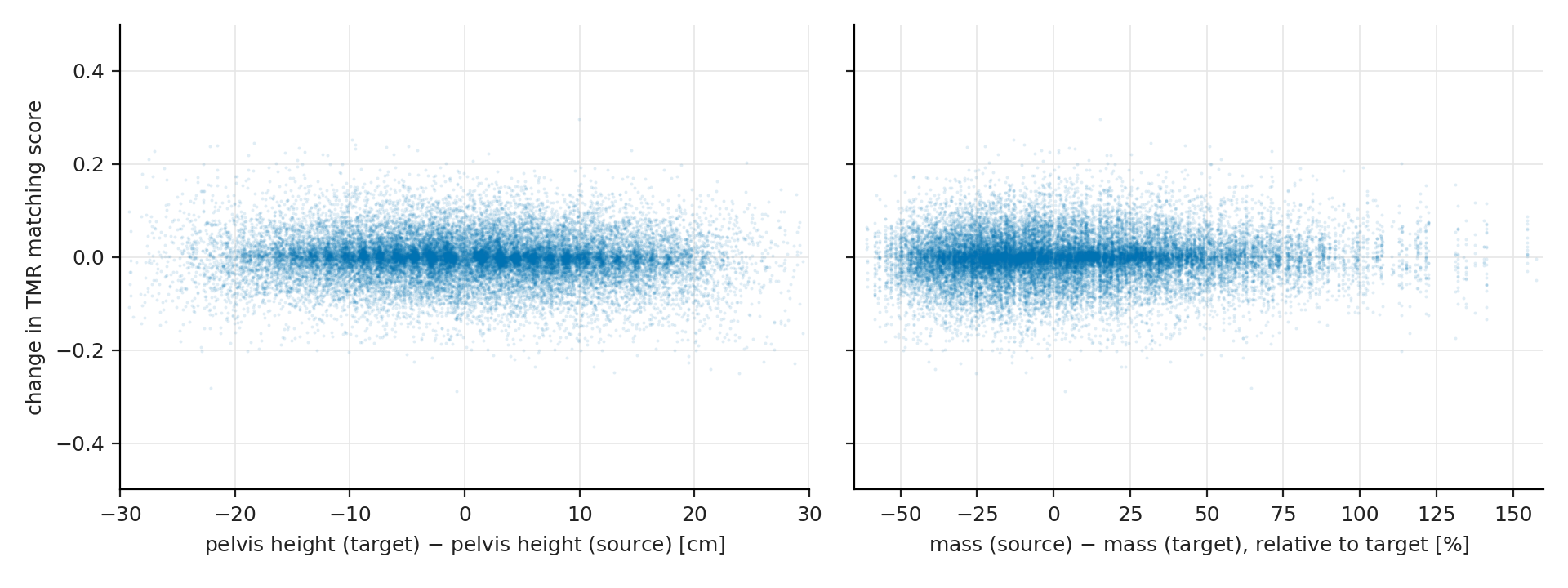}
  \caption{Change in the TMR matching score when a ground-truth motion is evaluated on a body (target) other than the one it was generated for (source), relative to its score on the source body. Left: against the difference in pelvis height between the two bodies. Right: against their difference in mass, relative to the target. Each point is one evaluation; a random sample of \num{30000} is drawn.}
  \label{fig:val-tmr}
\end{figure*}

\subsection{Semantic alignment}
\label{sec:supp-semantic}
We use the frozen text and motion encoders of Guo et al.~\cite{guo2022} and of TMR~\cite{petrovich2023}, on the HumanML3D representation~\cite{guo2022}. To obtain it we read the positions of the \num{22} joints of the HumanML3D skeleton from the pose of the avatar and apply the standard HumanML3D processing, which retargets every motion onto one template skeleton before computing the features; the encoders therefore never see the body, nor the forces. 

\paragraph{Matching (Guo match.\ $\downarrow$, TMR match.\ $\uparrow$).} The evaluator of Guo et al., the standard instrument of the text-to-motion literature, embeds captions and motions into a shared \num{512}-dimensional space: the Guo matching distance is the Euclidean distance between the embeddings of a caption and of its motion, averaged over the clips. TMR embeds them into a shared \num{256}-dimensional latent space, trained contrastively: the TMR matching score is their cosine similarity, rescaled to $[0,1]$ following TMR's own convention.

\paragraph{Fr\'echet distances (FID-Guo, FID-TMR, $\downarrow$).} Both matching scores are averages over the clips, and a model can do well on them while collapsing its diversity, producing the same plausible motion everywhere. The Fr\'echet distance~\cite{heusel2017} compares the embedding \emph{distributions} of the generated and of the recorded test motions instead, and does see this; text does not enter. We compute it in both latent spaces, each with the convention of its own literature: FID-Guo on raw embeddings, as in Guo et al.\ and HumanML3D, and FID-TMR on $L_2$-normalised latents, as STMC~\cite{stmc} computes it. The two are not interchangeable, and on our data they order the models differently.

The tables of Sec.~\ref{sec:experiments} report the TMR metrics; those of Guo et al.\ are in Sec.~\ref{sec:supp-guo}. We do not report R-precision. It asks the encoder to pick the caption of a motion among those of other motions, and assumes that only one of the candidates is correct. In our dataset every motion is performed by \num{50} bodies with the same captions, and most motions are variations of walking described in nearly the same words, so the candidates contain many captions that are equally correct. Sec.~\ref{sec:exp-text} tests instead the speed and the direction that the captions specify.

\subsection{Validation of the metrics}
\label{sec:supp-validation}

\paragraph{Protocol.} The joint trajectory and the ground-reaction forces come from the rollout of the source, the geometry and the mass from the target; when source and target coincide, the evaluation is the ground truth. The difference in height is the pelvis height of the target minus that of the source on the same motion. The leg ratio $s$ is measured hip to knee to ankle on the SMPL-H body of each avatar, as in the retargeting (Sec.~\ref{sec:retargeting}). The difference in mass is the mass of the source minus that of the target, relative to the target, which makes its range asymmetric: the heaviest body on the lightest is \SI{158}{\percent}, the reverse \SI{-61}{\percent}.

\paragraph{Semantic metrics.} Figure~\ref{fig:val-tmr} shows, for each evaluation, how much the TMR score changes with respect to the score of the same motion on its own body, against the difference in height and in mass: the changes scatter around zero at every difference. Even for differences in height above \SI{15}{\centi\meter} the TMR score moves by \num{0.007}. The only visible effect is on the Guo distance for the most extreme pairs, those whose masses differ by more than \SI{80}{\percent}, which are \SI{3.4}{\percent} of the evaluations: there it grows by \num{0.07}. The score of a single clip does change with the body, with a standard deviation of \num{0.05}, but without any direction. This is what the construction of these metrics implies: both encoders see the motion on one canonical skeleton, and neither sees the forces.

\paragraph{Ground distance, foot slip and Newton residual.} Averaged over all the pairs of different bodies, the ground distance of \SI{81}{\milli\meter} is split almost evenly between penetration (\SI{43}{\milli\meter}) and floating (\SI{39}{\milli\meter}). In a regression on the two differences together, the standardised coefficients of the ground distance are \num{1.00} for the height and \num{-0.01} for the mass, and those of the Newton residual \num{1.00} for the mass and \num{0.01} for the height.

\begin{figure}[!ht]
  \centering
  \includegraphics[width=0.9\linewidth]{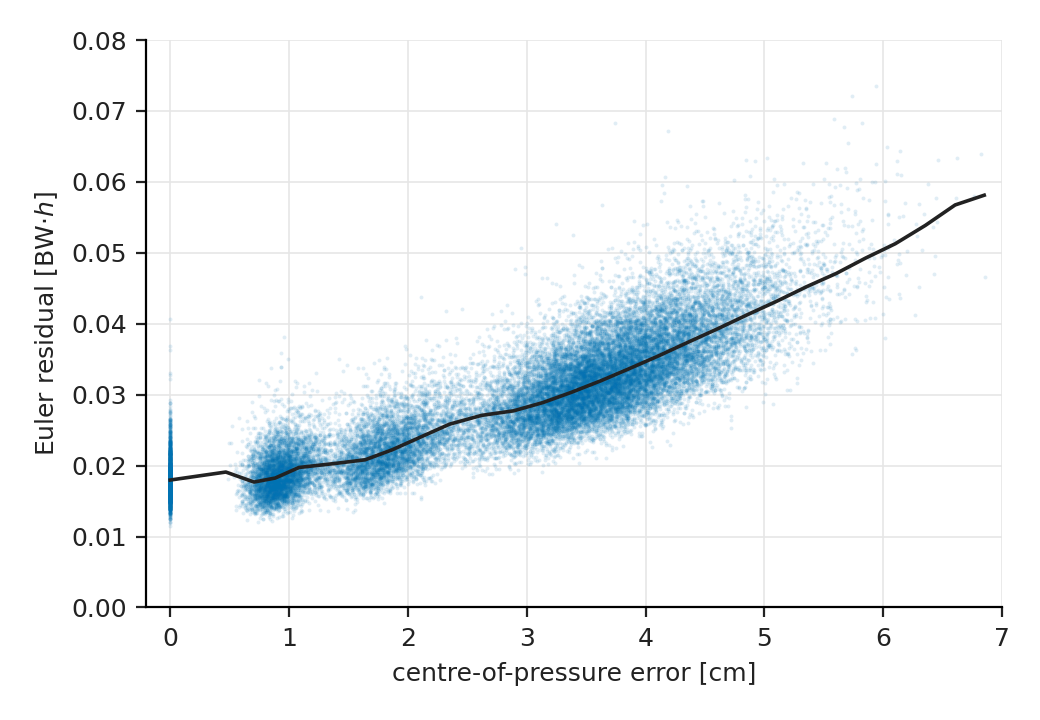}
  \caption{Euler residual of ground-truth motions and forces with the centres of pressure of another body, against their mean distance from the true ones. Each point is one evaluation; the points at zero are the ground truth. The line is the median.}
  \label{fig:val-euler-cop}
\end{figure}

\paragraph{Euler residual.} The body swap changes mostly the size of the forces, to which the Euler residual is nearly blind. We test it instead by swapping the centre of pressure alone: the motion and the forces are those of the target, the centres of pressure those of the source on the same motion, expressed relative to the ankle and placed under the feet of the target. Since the duration of a motion changes with the body (Sec.~\ref{sec:retargeting}), the centres of pressure of the source are resampled on the normalised time of the target.
Between different bodies they lie \num{2.8} to \SI{4.9}{\centi\meter} from the true ones; to cover smaller errors we also apply half and a quarter of the same displacement. The residual grows with the error (Fig.~\ref{fig:val-euler-cop}), from \num{1.8} on the right body to \num{2.6} at \SI{2.3}{\centi\meter} and \num{3.9} at \SI{4.6}{\centi\meter}, while the Newton residual stays at \SI{4.8}{\percent}. Errors below about \SI{2}{\centi\meter} cannot be told from the ground truth; of the whole displacements, \SI{97}{\percent} can.

\paragraph{Sharing between the feet.} The last test asks which metrics notice an error in how the weight is divided between the two feet, when the motion and the total force are correct. During a double support (Sec.~\ref{sec:supp-gait}) the load passes from the trailing foot to the leading one. We delay this transfer by $d$ frames, or anticipate it for $d < 0$, in every double support of the ground truth.

Let $q(k)$ be the share of the vertical force carried by the trailing foot, from the contact of the leading foot at frame $a$ to its own lift at frame $e$, where it reaches zero. We stretch this curve in time so that it reaches zero $d$ frames later,
\begin{equation}
  q'(k) = q\Bigl(a + (k - a)\,\frac{e - a}{e - a + d}\Bigr),
\end{equation}
and assign $q'$ of the total vertical force to the trailing foot and $1 - q'$ to the leading one. The horizontal forces are not modified. In the added frames the trailing foot keeps its last centre of pressure, relative to the ankle. The delay is capped so that the trailing foot remains unloaded for at least two frames before its next contact.

Table~\ref{tab:supp-redistribution} gives the results. The Newton residual does not move, because the total force is the same. The gait metrics respond in proportion: the double support grows by about \num{6} percentage points for every frame of delay (\SI{50}{\milli\second}), from \SI{27.5}{\percent}, and the stance RMS reaches \SI{6.2}{\percent} of body weight at \SI{50}{\milli\second} and \SI{18.2}{\percent} at \SI{200}{\milli\second}. The slope of the double support against the body mass index stays between \num{0.39} and \num{0.41} when the transfer is delayed, and falls to \num{0.34} and \num{0.23} when it is anticipated by \num{50} and \SI{100}{\milli\second}. The Euler residual responds weakly, from \num{1.82} to \num{2.24}: it is a median over the frames, and the double supports are only about a quarter of them. For comparison, displacing the centres of pressure by \SI{2.3}{\centi\meter} raises it to \num{2.6}.

\begin{table}[!ht]
\centering
\small
\caption{Ground-truth motions and total forces, with the transfer of the weight between the feet delayed ($d > 0$) or anticipated ($d < 0$) in every double support; $d = 0$ is the ground truth. Columns as in Table~\ref{tab:exp-forces}.}
\setlength{\tabcolsep}{2pt}
\begin{tabular}{rrrrrr}
\toprule
 & Newton & & Double & Stance & DS $\sim$ \\
$d$ [ms] & [\% BW] & Euler & supp. [\%] & RMS [\% BW] & BMI \\
\midrule
$-100$ & 4.8 & 2.00 & 16.1 & 11.8 & 0.23 \\
$-50$ & 4.8 & 1.94 & 21.2 & 6.1 & 0.34 \\
$0$ & 4.8 & 1.82 & 27.5 & 0.0 & 0.39 \\
$+50$ & 4.8 & 1.92 & 34.3 & 6.2 & 0.40 \\
$+100$ & 4.8 & 2.04 & 40.8 & 11.2 & 0.40 \\
$+150$ & 4.8 & 2.15 & 47.1 & 15.1 & 0.41 \\
$+200$ & 4.8 & 2.24 & 53.2 & 18.2 & 0.40 \\
\bottomrule
\end{tabular}
\label{tab:supp-redistribution}
\end{table}

\paragraph{Double support against BMI.} The metric is a slope, so we need to know which values it takes when the double support does not depend on the body at all. We build such an output from the data themselves: within each test motion we reassign the clips to the bodies at random, so that every motion keeps its double supports but they no longer belong to the body that produced them. We repeat this \num{10000} times and compute the slope each time.

The slope of the shuffled data is zero on average, with a standard deviation of \num{0.021} on the ground truth and of \numrange{0.024}{0.027} on the generated forces; \SI{95}{\percent} of the shuffles fall within $\pm\num{0.05}$. The recorded forces, at \num{0.39}, lie \num{19} standard deviations from zero. MARDM, MotionGPT3, Shape My Moves and \ours{} lie between \num{10} (Shape My Moves, \num{0.28}) and \num{15} (\ours, \num{0.37}) standard deviations from zero: in each of them the double support changes with the body. MDM, at \num{-0.02}, is within one standard deviation of zero: its double support does not depend on the body.

This test says whether a slope differs from zero. To compare a model with the ground truth, the relevant uncertainty is a different and larger one, that over the test motions: from a bootstrap on them it is between $\pm\num{0.05}$ and $\pm\num{0.06}$.

\begin{table*}[t]
\centering
\small
\caption{Fr\'echet distance and matching distance in the space of Guo et al.~\cite{guo2022}, for the three settings of Tables~\ref{tab:exp-body} and~\ref{tab:exp-forces}. The correction \emph{+ grounded} does not change them.}
\begin{tabular}{lrrrrrr}
\toprule
 & \multicolumn{2}{c}{Pose only} & \multicolumn{2}{c}{+ Body} & \multicolumn{2}{c}{+ Body + Forces} \\
\cmidrule(lr){2-3} \cmidrule(lr){4-5} \cmidrule(lr){6-7}
Model & FID-Guo $\downarrow$ & Guo match. $\downarrow$ & FID-Guo $\downarrow$ & Guo match. $\downarrow$ & FID-Guo $\downarrow$ & Guo match. $\downarrow$ \\
\midrule
Ground truth & 0.000 & 1.96 & 0.000 & 1.96 & 0.000 & 1.96 \\
\midrule
MDM & 0.108 & 2.38 & 0.092 & 2.23 & 0.244 & 2.43 \\
MARDM & 0.056 & 2.04 & 0.108 & 2.12 & 0.073 & 2.12 \\
MotionGPT3 & 0.109 & 2.51 & 0.164 & 2.26 & 0.081 & 2.16 \\
Shape My Moves & 0.137 & 2.18 & 0.111 & 2.12 & 0.080 & 2.07 \\
\ours & -- & -- & -- & -- & 0.080 & 2.11 \\
\bottomrule
\end{tabular}
\label{tab:supp-guo}
\end{table*}

\section{Additional results}
\label{sec:supp-results}

\subsection{Metrics of Guo et al.}
\label{sec:supp-guo}
Table~\ref{tab:supp-guo} reports the metrics of Guo et al.\ for the models of Tabs.~\ref{tab:exp-body} and~\ref{tab:exp-forces}. As the TMR metrics, they move in no consistent direction when the body is given: FID-Guo improves for two models and gets worse for the other two, the matching distance improves for three and gets worse for one. The two Fr\'echet distances do not order the models in the same way. The decoder of \ours{} raises FID-Guo with respect to MARDM, from \num{0.073} to \num{0.080}, and leaves the matching distance almost unchanged (\num{2.12} and \num{2.11}).

\subsection{Controls on the motion generated without the body}
\label{sec:supp-body-controls}

\begin{table}[t]
\centering
\caption{Table~\ref{tab:exp-body} extended with two controls on the motion generated without the body, placed on the avatar of the test sample: \emph{+ $h_b/\bar{h}$}, the height of the pelvis multiplied by the ratio between the rest height of the pelvis of that avatar, $h_b$, and its mean over the \num{50} avatars, $\bar{h}$; \emph{+ grounded}, the motion translated vertically so that the lowest point of the body over the whole clip touches the floor. In both the joint angles and the horizontal motion are unchanged; the translation does not change the semantic metrics either, since the HumanML3D features place every motion on the floor. $^\dagger$Shape My Moves receives a textual description of the body by design, also in its first row.}
\setlength{\tabcolsep}{2.5pt}
\resizebox{\columnwidth}{!}{\begin{tabular}{lrrrrr}
\toprule
 & \multicolumn{2}{c}{Kinematic} & Sim. & \multicolumn{2}{c}{Semantic} \\
\cmidrule(lr){2-3} \cmidrule(lr){4-4} \cmidrule(lr){5-6}
Model & Ground & Slip & Tracking & FID-TMR & TMR match. \\
 & [mm] $\downarrow$ & [cm/s] $\downarrow$ & [mm] $\downarrow$ & $\downarrow$ & $\uparrow$ \\
\midrule
Ground truth & 3.8 & 2.8 & 23.6 & 0.000 & 0.845 \\
\midrule
MDM & 83.3 & 8.9 & 59.1 & 0.040 & 0.786 \\
\quad + $h_b/\bar{h}$ & 74.5 & 8.9 & 45.1 & 0.040 & 0.786 \\
\quad + grounded & 11.9 & 8.9 & 33.7 & 0.040 & 0.786 \\
\quad + Body & 4.3 & 8.0 & 35.1 & 0.041 & 0.778 \\
\addlinespace
MARDM & 77.3 & 16.2 & 55.5 & 0.035 & 0.793 \\
\quad + $h_b/\bar{h}$ & 57.8 & 16.2 & 41.5 & 0.035 & 0.793 \\
\quad + grounded & 19.8 & 16.2 & 31.9 & 0.035 & 0.793 \\
\quad + Body & 5.6 & 14.6 & 31.2 & 0.039 & 0.791 \\
\addlinespace
MotionGPT3 & 79.5 & 9.6 & 52.0 & 0.046 & 0.767 \\
\quad + $h_b/\bar{h}$ & 60.6 & 9.6 & 38.7 & 0.046 & 0.767 \\
\quad + grounded & 13.8 & 9.6 & 31.0 & 0.046 & 0.767 \\
\quad + Body & 6.0 & 8.5 & 29.0 & 0.040 & 0.786 \\
\addlinespace
Shape My Moves$^\dagger$ & 10.5 & 6.0 & 25.4 & 0.049 & 0.783 \\
\quad + $h_b/\bar{h}$ & 57.6 & 6.0 & 32.4 & 0.049 & 0.783 \\
\quad + grounded & 16.1 & 6.0 & 26.4 & 0.049 & 0.783 \\
\quad + Body & 9.4 & 5.9 & 26.9 & 0.055 & 0.792 \\
\bottomrule
\end{tabular}}
\label{tab:supp-body-controls}
\end{table}

Table~\ref{tab:supp-body-controls} adds to Tab.~\ref{tab:exp-body} two controls on the motion generated without the body, placed on the avatar of the test sample: \emph{+ $h_b/\bar{h}$}, the height of the pelvis multiplied by the ratio between the rest height of the pelvis of that avatar, $h_b$, and its mean over the \num{50} avatars, $\bar{h}$; and \emph{+ grounded}, the motion translated vertically so that the lowest point of the body over the whole clip touches the floor. In both the joint angles and the horizontal motion are unchanged, so the foot slip does not change; the translation does not change the semantic metrics either, since the HumanML3D features place every motion on the floor. The factor brings the ground distance of the three models without the body from \SIrange{77}{83}{\milli\meter} to \SIrange{58}{75}{\milli\meter}, still split between floating and penetration, because the height of the generated motion is wrong by different amounts in different clips; the translation leaves \SIrange{12}{20}{\milli\meter}, against \SIrange{4}{6}{\milli\meter} with the body as an input, because the height is also wrong by different amounts during the clip. Shape My Moves, which receives a description of the body in this setting, is already at \SI{10.5}{\milli\meter}, and both corrections make it worse (\num{57.6} and \SI{16.1}{\milli\meter}).

\subsection{Does the model follow the text?}
\label{sec:exp-text}

\begin{table}[t]
\centering
\caption{Response to the speed written in the caption. The test motions are grouped by what the caption given to the models says about the speed: ``slow'', nothing (unspecified), ``fast'', and ``jog'' or ``run''; in brackets the number of test motions. Top: mean horizontal speed $v$ of the pelvis, divided by $\sqrt{g\,L}$, with $g$ the acceleration of gravity and $L$ the leg length of the avatar. Bottom: double support. Values are averaged over the bodies of each motion, then over the motions. Models with body and forces; MGPT3: MotionGPT3; SMM: Shape My Moves. In bold the model closest to the ground truth in each row.}
\setlength{\tabcolsep}{3.5pt}
\resizebox{\columnwidth}{!}{\begin{tabular}{lrrrrrr}
\toprule
Caption & GT & MDM & MARDM & MGPT3 & SMM & \ours \\
\midrule
\multicolumn{7}{l}{\emph{Speed of the pelvis}, $v / \sqrt{g L}$} \\
slow (10) & 0.145 & 0.137 & 0.138 & \textbf{0.145} & 0.129 & 0.138 \\
unspecified (70) & 0.172 & 0.156 & \textbf{0.174} & 0.176 & 0.164 & \textbf{0.174} \\
fast (4) & 0.196 & 0.187 & 0.188 & \textbf{0.196} & 0.189 & 0.187 \\
jogging (5) & 0.232 & 0.227 & 0.235 & 0.234 & 0.238 & \textbf{0.232} \\
\midrule
\multicolumn{7}{l}{\emph{Double support} [\%]} \\
slow & 29.3 & 64.0 & 33.0 & 33.3 & 33.5 & \textbf{31.2} \\
unspecified & 29.1 & 61.4 & 30.0 & 32.5 & 31.3 & \textbf{28.3} \\
fast & 26.5 & 58.2 & \textbf{27.1} & 28.8 & 29.9 & 25.1 \\
jogging & 9.9 & 43.8 & 19.1 & \textbf{14.5} & 15.7 & 17.1 \\
\bottomrule
\end{tabular}}
\label{tab:exp-text}
\end{table}

The captions of the dataset all describe locomotion, and the matching scores hardly separate the models (TMR between \num{0.77} and \num{0.79}, see Table~\ref{tab:exp-forces}). We therefore test the text directly. The captions say how fast the body moves, where it turns and whether it walks backwards: we group the test clips by what their caption says, and check that the generated motion changes accordingly, as the recorded one does. The caption is the first of the motion, the one the models receive. As a model that ignores the text, we compare each generated clip with the recorded clip of another motion on the same body.

\paragraph{Speed.} We group the clips by the speed named in the caption: ``slow'', nothing, ``fast'', and ``jog'' or ``run''. On each clip we measure the mean speed of the pelvis, divided by $\sqrt{g\,L}$, with $g$ the acceleration of gravity and $L$ the leg length of the avatar, so that bodies with different legs can be averaged together. In all the models the speed grows from the slow captions to those of jogging, as in the recorded clips (Tab.~\ref{tab:exp-text}). Clip by clip, it correlates with the speed of the recorded clip of the same motion ($r$ between \num{0.57} and \num{0.72}, against \num{0.00} for another motion).

\paragraph{Direction.} The amount of turning, measured as the net change of heading, follows the recorded one ($r$ between \num{0.91} and \num{0.97}). When the caption names a side, the generated motion turns to it in \SIrange{85}{96}{\percent} of the clips for left and \SIrange{91}{99}{\percent} for right, more often than the recorded clips, three of which turn to the side opposite to their caption. Where the recorded motion walks backwards, the models do so in \SIrange{99}{100}{\percent} of the moving frames, and elsewhere in less than \SI{1}{\percent}.

\paragraph{Forces.} The forces follow the caption as well. In the recorded clips the double support shortens from \SI{29}{\percent} of the gait cycle in slow walking to \SI{10}{\percent} in the clips captioned as jogging, which the avatars execute as a very fast walk. The models shorten it too, but less, to \SIrange{14}{19}{\percent}; MDM goes from \num{64} to \SI{44}{\percent}. The peak vertical force on a foot grows with the speed in every model, as in the recorded clips, over a smaller range (to \numrange{1.17}{1.23} body weights against \num{1.28}). The peak follows from the motion through the balance of forces. The double support does not, so it shows that the caption reaches how the weight is shared between the feet.

Receiving the body and generating the forces does not reduce the agreement with the text: without the body, the correlation of the speed is between \num{0.53} and \num{0.66}. The groups are small, with four test motions captioned as fast and five as jogging, so only the differences between slow walking and jogging lie outside the uncertainty over the motions.

\subsection{Does the output scale with the body?}
\label{sec:supp-response}

\begin{table}[t]
\centering
\small
\caption{Response to the body with the caption fixed. Distance covered by the pelvis against the leg length and peak vertical force, in newtons, against the mass: exponent $k$ of a power law. Pose, + Body, + Forces: the three settings; the peak needs the forces.}
\setlength{\tabcolsep}{3.5pt}
\begin{tabular}{lcccc}
\toprule
 & \multicolumn{3}{c}{Distance $\propto$ leg$^k$} & Peak $\propto$ \\
\cmidrule(lr){2-4}
Model & pose & + Body & + Forces & mass$^k$ \\
\midrule
Ground truth & 1.01 & 1.01 & 1.01 & 0.97 \\
\midrule
MDM & 0.22 & 0.95 & 0.97 & 0.98 \\
MARDM & 0.15 & 0.99 & 0.99 & 0.96 \\
MotionGPT3 & 0.31 & 1.01 & 1.02 & 0.97 \\
Shape My Moves & 1.01 & 1.01 & 0.96 & 0.98 \\
\ours & -- & -- & 1.10 & 0.98 \\
\bottomrule
\end{tabular}
\label{tab:exp-response}
\end{table}

Every test motion is generated, from its first caption, for nearly all the \num{50} bodies, so with the caption fixed only the body changes. For each clip we measure the distance covered by the pelvis and the peak vertical force on a foot in newtons; the effect of a body is its deviation from the mean over the bodies on the same motion, averaged over the motions, regressed on the property of the body that the recorded clips follow, the leg length for the distance and the mass for the peak (Tab.~\ref{tab:exp-response}). The slope of the double support against the body mass index in Tab.~\ref{tab:exp-forces} is obtained in the same way.

Both effects follow the body in every model that receives it. The distance grows as the leg length to a power between \num{0.95} and \num{1.02}, against \num{1.01} in the recorded clips; without the body the exponent is between \num{0.15} and \num{0.31}, except for Shape My Moves, which receives a description of the body in every setting. The peak force grows as the mass to the power \numrange{0.96}{0.98}, as in the recorded clips. Both effects follow from the scaling of the motion and from the mass, so they show that the body reaches the output, not what a model has learned about it; the test that construction does not prescribe is the double support (Sec.~\ref{sec:exp-response}). \ours{} is the only model above the recorded exponent of the distance (\num{1.10}): its decoder scales the displacement with the leg length of the body (App.~\ref{sec:supp-ours}), on top of latents that already follow it.

\begin{figure*}[t]
\centering
\includegraphics[width=\linewidth]{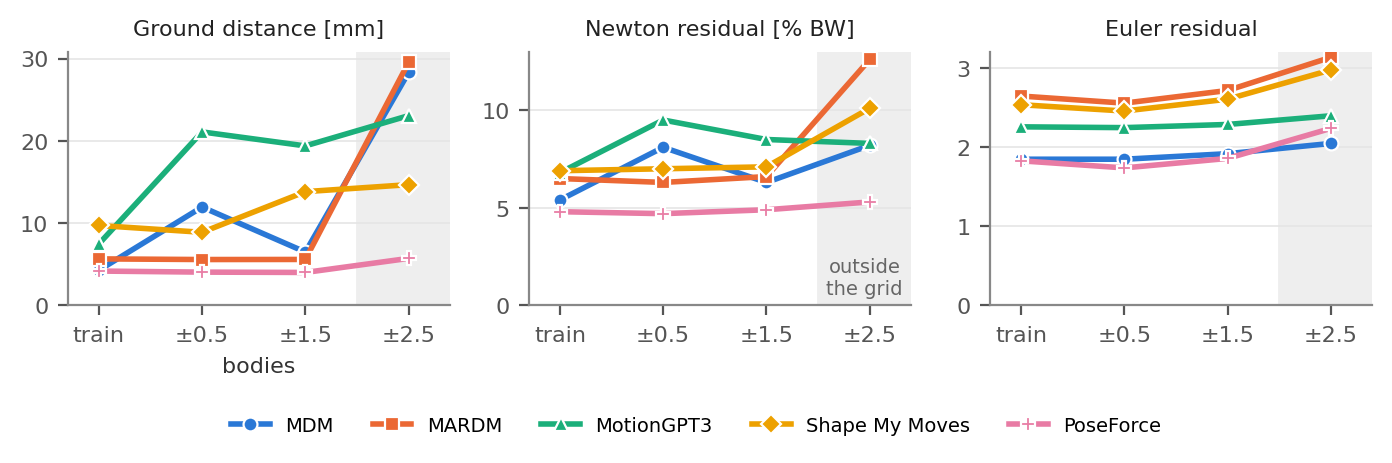}
\caption{Ground distance, Newton residual and Euler residual of the generated motions and forces, on the training bodies and on the new bodies at increasing distance from the centre of the grid. Each point on the new bodies is the mean over eight bodies, four per sex. Shaded: bodies outside the training grid.}
\label{fig:exp-newbodies}
\end{figure*}

\begin{figure}[t]
  \centering
  \includegraphics[width=0.86\linewidth]{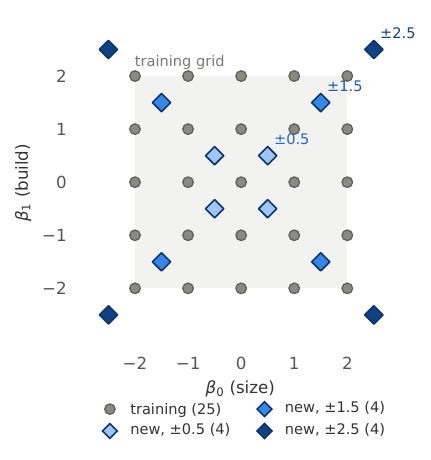}
  \caption{The shape grid and the new bodies, the same positions for both sexes. Circles: the \num{25} training positions, $\beta_0, \beta_1 \in \{-2, \dots, +2\}$. Diamonds: the \num{12} new ones, $(\pm d, \pm d)$ with $d \in \{0.5, 1.5, 2.5\}$. Those at $\pm 0.5$ and $\pm 1.5$ lie inside the training grid, those at $\pm 2.5$ outside it.}
  \label{fig:supp-body-grid}
\end{figure}

\subsection{New bodies}
\label{sec:supp-newbodies}
Figure~\ref{fig:supp-body-grid} shows where the new bodies lie with respect to the training grid, and Fig.~\ref{fig:exp-newbodies} plots the three metrics of Tab.~\ref{tab:exp-newbodies} against the distance from the centre of the grid. The new bodies at $d = 2.5$ are shorter or taller than every training body of their sex: their statures, from the bone meshes in the rest pose, are \SIrange{1.42}{1.54}{\meter} for the four short ones and \SIrange{1.78}{1.90}{\meter} for the four tall ones, against \SIrange{1.56}{1.86}{\meter} for the male and \SIrange{1.46}{1.76}{\meter} for the female training bodies, and their mass ranges from \num{50} to \SI{142}{\kilo\gram} against \num{51} to \SI{133}{\kilo\gram} in training. The body enters the models as for the training bodies. Outside the grid the error of the four adapted models has a sign: the motion floats above the floor on the four shorter bodies and sinks into it on the four taller ones. Inside the grid, MARDM stays within \SI{0.1}{\milli\meter} of its training level at both distances, MDM is at \SI{12.0}{\milli\meter} at $d = 0.5$ and \num{6.5} at $d = 1.5$, and MotionGPT3 stays between \num{19} and \SI{23}{\milli\meter} at every distance.

\ours{} decodes on the new bodies the same latents as MARDM: the same latents through the decoder of MARDM give the MARDM row within noise (ground distance \num{5.58}, \num{5.61} and \SI{29.46}{\milli\meter} at the three distances, Newton residual \num{6.3}, \num{6.6} and \SI{12.5}{\percent}, Euler residual \num{2.57}, \num{2.72} and \num{3.15}). At $d = 2.5$ its Newton and Euler residuals are lower than those of MARDM on each of the eight bodies. Its ground distance there is \SI{5.7}{\milli\meter} against \num{29.5}: through the decoder of MARDM the same latents float the four shorter bodies by \SI{43}{\milli\meter} and sink the four taller ones by \num{16}, while \ours{} floats neither (\SI{0.1}{\milli\meter}) and enters the floor by \num{5} to \SI{6}{\milli\meter} on both, as on the training bodies, because the height of the pelvis is decoded in units of the standing pelvis height of the body, which comes from its shape (App.~\ref{sec:supp-ours}). The decoders of the ablation of App.~\ref{sec:supp-ablation} that output in absolute units all stay between \num{28.4} and \SI{29.8}{\milli\meter} on the same latents.

\subsection{What matters in \ours}
\label{sec:supp-ablation}

\begin{table*}[t]
\centering
\small
\caption{From the decoder of MARDM to that of \ours, one change at a time; each row adds its change to the row above. All the rows decode the same latents, generated once by the generator of MARDM on the test split; the last two columns decode in the same way the latents generated once for the eight new bodies outside the training grid (Sec.~\ref{sec:exp-newbodies}), and average over them. Columns as in Tabs.~\ref{tab:exp-forces} and~\ref{tab:exp-newbodies}.}
\setlength{\tabcolsep}{3pt}
\resizebox{\textwidth}{!}{\begin{tabular}{lrrrrrrrrrr}
\toprule
 & \multicolumn{3}{c}{Dynamic} & \multicolumn{3}{c}{Gait} & \multicolumn{2}{c}{Kinematic} & \multicolumn{2}{c}{New bodies, $\pm2.5$} \\
\cmidrule(lr){2-4} \cmidrule(lr){5-7} \cmidrule(lr){8-9} \cmidrule(lr){10-11}
Decoder & Newton & Euler & Neg. force & Double supp. & Stance RMS & DS $\sim$ BMI & Ground & Slip & Ground & Newton \\
 & [\% BW] $\downarrow$ & $\downarrow$ & [\textperthousand\ BW] $\downarrow$ & [\%] $\approx$ GT & [\% BW] $\downarrow$ & $\approx$ GT & [mm] $\downarrow$ & [cm/s] $\downarrow$ & [mm] $\downarrow$ & [\% BW] $\downarrow$ \\
\midrule
Ground truth & 4.8 & 1.82 & 0.00 & 27.5 & 0.0 & 0.39 & 3.8 & 2.8 & -- & -- \\
\midrule
MARDM & 6.5 & 2.65 & 1.44 & 29.1 & 1.3 & 0.34 & 5.6 & 13.3 & 29.5 & 12.5 \\
\quad + robust to noisy latents & 5.9 & 2.21 & 1.24 & 28.9 & 1.2 & 0.37 & 5.1 & 9.5 & 29.8 & 12.0 \\
\quad + physical losses & 5.1 & 2.47 & 2.23 & 28.6 & 1.1 & 0.37 & 3.0 & 6.6 & 29.1 & 11.3 \\
\quad + rectified vertical force & 5.1 & 2.44 & 0.00 & 28.1 & 1.1 & 0.39 & 4.3 & 6.3 & 28.9 & 11.3 \\
\quad + Euler loss & 5.0 & 1.66 & 0.00 & 27.8 & 0.9 & 0.39 & 3.5 & 6.8 & 28.8 & 11.4 \\
\quad + sliding $\times 3$ & 5.1 & 1.73 & 0.00 & 27.6 & 1.0 & 0.39 & 4.0 & 5.0 & 28.4 & 11.3 \\
\quad + output in body units & 4.8 & 1.80 & 0.00 & 27.4 & 1.1 & 0.37 & 1.9 & 5.3 & 3.1 & 5.4 \\
\quad + penetration tolerance 5 $\rightarrow$ \SI{10}{\milli\meter} (\ours) & 4.8 & 1.83 & 0.00 & 27.5 & 1.0 & 0.37 & 4.2 & 5.2 & 5.7 & 5.3 \\
\bottomrule
\end{tabular}}
\label{tab:exp-ablation}
\end{table*}

Table~\ref{tab:exp-ablation} goes from the decoder of MARDM to that of \ours{} one change at a time. All the rows decode the same latents, generated once by the generator of MARDM; the first row is MARDM itself, and differs from its row in Table~\ref{tab:exp-forces} only by the sampling.

\emph{Robust to noisy latents.} Training the decoder to reconstruct the clean window from a noisy latent, with no physical loss, lowers the foot slip from \num{13.3} to \SI{9.5}{\centi\meter\per\second}, the Newton residual from \num{6.5} to \SI{5.9}{\percent} and the Euler residual from \num{2.65} to \num{2.21}: part of the physical error of MARDM is the decoder amplifying the imprecision of the generated latents.

\emph{Physical losses.} The losses of Sec.~\ref{sec:ours} on support, penetration, off force, sliding and Newton, bring the Newton residual to \SI{5.1}{\percent}, close to the ground truth, and the foot slip to \SI{6.6}{\centi\meter\per\second}. They also push the body below the floor (\SI{3.0}{\milli\meter}, against \SI{3.8}{\milli\meter} of the ground truth) and almost double the negative force, from \num{1.24} to \num{2.23}\,\textperthousand\ of body weight.

\emph{Rectified vertical force.} Clipping the vertical force at zero at the output removes the negative force by construction. The ground distance goes back to \SI{4.3}{\milli\meter}; the other metrics barely change.

\emph{Euler loss.} The loss on the balance of moments brings the Euler residual from \num{2.44} to \num{1.66}, below the \num{1.82} of the ground truth, and lowers the stance RMS from \num{1.1} to \SI{0.9}{\percent} of body weight, at a small cost in foot slip.

\emph{Sliding.} Tripling the weight of the sliding loss lowers the foot slip from \num{6.8} to \SI{5.0}{\centi\meter\per\second}, for a small rise of the Euler residual, from \num{1.66} to \num{1.73}.

\emph{Output in body units.} Decoding the height and the displacement of the pelvis and the forces in units of the body (App.~\ref{sec:supp-ours}) brings the Newton residual from \num{5.1} to \SI{4.8}{\percent}, that of the ground truth, and on the bodies outside the training grid the ground distance from \num{28.4} to \SI{3.1}{\milli\meter} and the Newton residual from \num{11.3} to \SI{5.4}{\percent}: it is the only change in the table that moves these two columns. On the test bodies, however, it brings the ground distance to \SI{1.9}{\milli\meter}, below the \num{3.8} of the ground truth: the penetration term, which until this row starts at \SI{5}{\milli\meter}, keeps the body closer to the floor than the simulator does.

\emph{Penetration tolerance.} Raising the tolerance of the penetration term to \SI{10}{\milli\meter}, the depth that the simulator itself allows (App.~\ref{sec:supp-ours}), brings the ground distance back to \SI{4.2}{\milli\meter} on the test bodies and to \num{5.7} outside the grid; the other columns move by less than the difference between two trainings of the same decoder, about \num{0.08} on the Euler residual and \SI{0.3}{\centi\meter\per\second} on the foot slip.

The gait changes little along the way: the double support goes from \num{29.1} to \SI{27.5}{\percent}, that of the ground truth, and its slope against the body mass index from \num{0.34} to \num{0.37}, within the uncertainty of the slope over the test motions (about $\pm\num{0.06}$).

\begin{table}[t]
\centering
\small
\caption{Forces generated together with the motion, or estimated from a motion. Upper part: three estimators applied to the recorded test motions. Lower part: each model of Table~\ref{tab:exp-forces}, and below it the two-stage pipeline built on the same model, that is, its + Body variant, which generates only the motion, followed by the retrained GroundLinkNet. Columns as in Table~\ref{tab:exp-forces}; in bold the best row of each column, as there, among all the rows but the two values marked $^*$. $^*$Ren et al.\ take the total force from the motion, so the Newton residual is zero by construction, and we place the centres of pressure where they balance the moments, which lowers the Euler residual.}
\setlength{\tabcolsep}{2.5pt}
\resizebox{\columnwidth}{!}{\begin{tabular}{lrrrrr}
\toprule
 & Newton & Euler & Double & Stance & DS $\sim$ \\
Forces & [\% BW] $\downarrow$ & $\downarrow$ & supp. [\%] & RMS $\downarrow$ & BMI \\
\midrule
Ground truth & 4.8 & 1.82 & 27.5 & 0.0 & 0.39 \\
\midrule
\multicolumn{6}{l}{\emph{Estimated from the recorded motion}} \\
Ren et al.~\cite{ren2008} & 0.0$^*$ & 0.83$^*$ & 17.9 & 13.6 & $-0.07$ \\
GroundLinkNet~\cite{groundlink} & 48.2 & 12.15 & 51.5 & 49.9 & $-0.26$ \\
GroundLinkNet, retrained & 4.9 & 1.67 & 29.7 & 1.8 & 0.23 \\
\midrule
\multicolumn{6}{l}{\emph{Generated from text and body, or estimated}} \\
MDM & 5.4 & 1.85 & 60.3 & 23.2 & $-0.02$ \\
\quad + Body, estimated & \textbf{4.0} & \textbf{1.52} & 28.9 & 4.2 & 0.18 \\
MARDM & 6.5 & 2.65 & 29.3 & 1.3 & \textbf{0.37} \\
\quad + Body, estimated & 6.6 & 2.50 & 30.3 & 2.8 & 0.12 \\
MotionGPT3 & 6.8 & 2.26 & 31.1 & 2.5 & 0.31 \\
\quad + Body, estimated & 4.6 & 1.60 & 31.3 & 5.5 & 0.18 \\
Shape My Moves & 6.9 & 2.54 & 30.2 & 2.1 & 0.28 \\
\quad + Body, estimated & 6.6 & 2.37 & 30.0 & 3.8 & 0.13 \\
\ours & 4.8 & 1.83 & \textbf{27.5} & \textbf{1.0} & \textbf{0.37} \\
\bottomrule
\end{tabular}}
\label{tab:exp-estimate}
\end{table}

\subsection{Estimating the forces from the motion}
\label{sec:supp-estimate}
\label{sec:exp-estimate}

An alternative to the third setting is to generate the motion alone, with a model of the second setting, and to estimate the forces from it afterwards. Ren et al.~\cite{ren2008} obtain the total force from the motion and a model of the body and divide it between the feet in double support with a smooth transition; GroundLinkNet~\cite{groundlink} regresses the forces and centres of pressure of both feet from the pose, trained on motion capture with force plates. We use both as published, and also train the same network on our training split, with the pose and the body vector as input (\emph{retrained}, below). Each estimator is applied first to the recorded motion, which bounds what it can do, and then to the motion generated by the + Body variant of each model, which gives the two-stage pipeline (Table~\ref{tab:exp-estimate}).

The two published estimators do not divide the weight between the feet correctly even when the motion is exact: Ren et al.\ release the trailing foot too early (double support \SI{17.9}{\percent} against \SI{27.5}{\percent}, no growth with the body mass index), and GroundLinkNet, trained on six people, does not transfer to our bodies and motions. Retrained on our data, the same network estimates the force of each foot frame by frame, with $R^2 = \num{0.94}$ for the vertical force during double support; even from the recorded motion, however, it reproduces \SI{60}{\percent} of the effect of the body on the double support (\num{0.23} points per unit of body mass index against \num{0.39}). For MARDM, MotionGPT3 and Shape My Moves, the forces generated together with the motion reproduce \SIrange{70}{95}{\percent} of this effect, and the two-stage pipeline built on the same model \SIrange{31}{46}{\percent}: the paired difference is $+0.25$ for MARDM, $+0.13$ for MotionGPT3 and $+0.15$ for Shape My Moves, and its \SI{95}{\percent} bootstrap interval over the \num{90} test motions excludes zero for each of the three (the lowest bound is $+0.06$), and the stance RMS of the generated forces is closer to the recorded ones by \numrange{1.5}{3.0} points of body weight. \ours{} keeps the slope of MARDM (\num{0.37}). MDM is the exception: its generated forces keep loading the trailing foot, and the estimated ones are closer to the recorded forces. The two-stage pipeline does not lose on the residuals, which follow the motion closely, and for MDM and MotionGPT3 its residuals are lower than those of the generated forces (Table~\ref{tab:exp-estimate}); what it loses is how the weight passes between the feet and how this changes with the build of the body. At \SI{20}{\hertz} a double support lasts about five frames, and the motion does not fix when the load passes from one foot to the other: a regressor returns the average of the transfers compatible with the motion it sees, which flattens the effect of the body, as the insensitivity to $\mathbf{b}$ shows below; a model that generates the forces with the motion samples one transfer from what it learned for that body.

\paragraph{Ren et al.} We compute the total force from the motion on the avatar, as in the Newton residual, and detect the contacts from the height of the feet, since a generated motion has no force plates. In single support the foot on the ground carries the whole force; in double support the force passes from the trailing to the leading foot with the transition functions of Ren et al.~\cite{ren2008}. The centres of pressure are obtained from the balance of moments, so the Euler residual of this estimator is low by construction.

\paragraph{GroundLinkNet.} We use the weights released by the authors, trained on six subjects and without the body shape, with their preprocessing. Our motions enter through the SMPL-H body fitted to each clip (Sec.~\ref{sec:rollouts}), resampled to their frame rate. Two properties of the network limit the transfer. It is not invariant to the heading of the body, because the walks of its data all go in one direction: we rotate every motion to the heading at which the network works best on its own test subject, and rotate the output back. And it does not know the mass: it outputs the forces of an average subject of its data, and scaling them with the mass of the avatar does not help.

\paragraph{Retrained GroundLinkNet.} The same architecture of GroundLinkNet is retrained on the representation of \num{92} pose channels of Sec.~\ref{sec:representation} and the body vector $\mathbf{b}$, repeated at every frame; inputs and outputs are standardised with the statistics of the training split. The loss is the squared error per channel, as in GroundLinkNet, with the centres of pressure counted only where they are defined. Training uses windows of \num{32} frames, one per clip and epoch, batch \num{64}, Adam with learning rate \num{3e-4} on a cosine schedule, and \num{60} epochs; the checkpoint is the one with the lowest loss on the validation split. Without $\mathbf{b}$ the network gives the same double support, within \num{0.4} points, and the same slope against the body mass index, within \num{0.02}: it infers the size of the body from the motion.

\begin{table}[t]
\centering
\small
\caption{Forces estimated from the recorded test motions, compared with the recorded forces frame by frame: RMS error of the vertical force of each foot and of each horizontal component, $R^2$ of the vertical force in double support (DS), and distance of the centre of pressure where the foot carries more than \SI{5}{\percent} of body weight.}
\setlength{\tabcolsep}{3pt}
\begin{tabular}{lrrrr}
\toprule
 & $F_z$ per foot & $F_z$ in DS & $F_{xy}$ & CoP \\
Estimator & [\% BW] $\downarrow$ & $R^2$ $\uparrow$ & [\% BW] $\downarrow$ & [cm] $\downarrow$ \\
\midrule
Ren et al. & 23.3 & $-0.61$ & 4.3 & 4.8 \\
GroundLinkNet & 48.2 & $-2.52$ & 6.2 & 30.0 \\
\quad retrained & 5.2 & 0.94 & 1.3 & 1.2 \\
\bottomrule
\end{tabular}
\label{tab:supp-estimate-frames}
\end{table}

\paragraph{Results.} Table~\ref{tab:supp-estimate-frames} compares the estimated forces with the recorded ones frame by frame. The two published estimators have a negative $R^2$ in double support, that is, they are worse than a constant; the retrained network is accurate on every column. On the recorded motion, the slope of the double support against the body mass index is \num{0.39} (\numrange{0.35}{0.44}) for the recorded forces and \num{0.23} (\numrange{0.18}{0.28}) for the retrained estimator; their paired difference is \num{0.16} (\numrange{0.13}{0.19}). Ren et al.\ applied to the motions of the + Body models give a double support of \SIrange{10.5}{13.6}{\percent} and a slope of at most $0.04$. The main evidence of the comparison is the effect of the body mass index on the double support, which the stance RMS does not measure.

\begin{figure*}[t]
\centering
\includegraphics[width=0.8\textwidth]{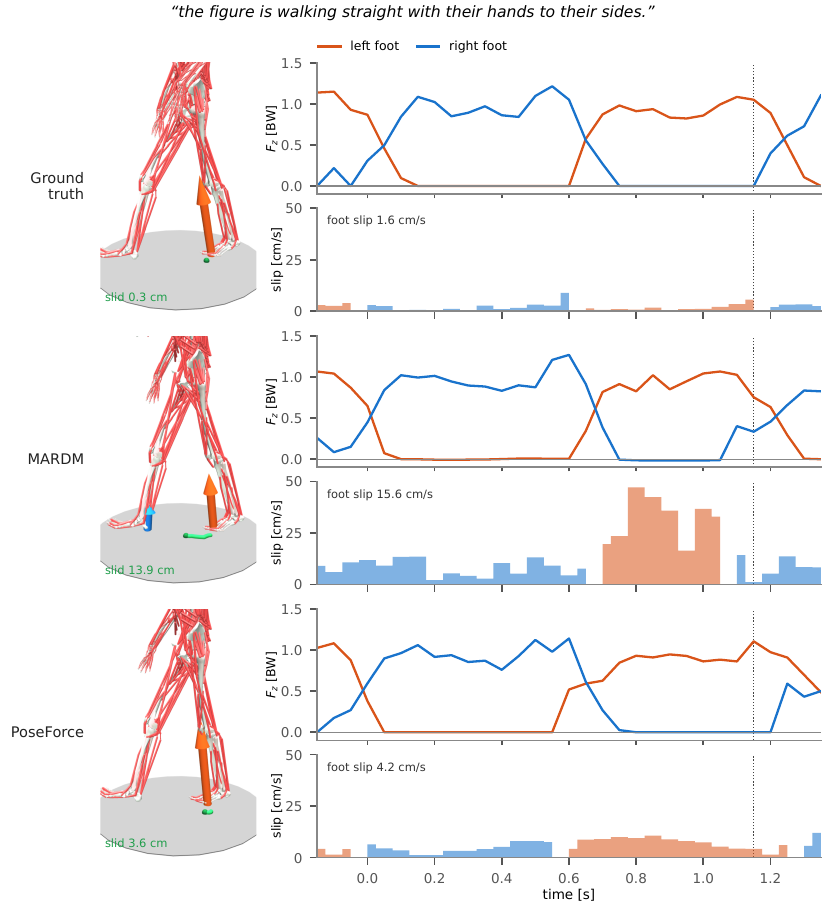}
\caption{Foot slip on the motion and the reference body of Fig.~\ref{fig:supp-gait-mdm}, generated by MARDM and by \ours{} (rows). \emph{Left:} the legs at the end of a single support on the left foot, with the ground-reaction force of each foot. The green line on the floor is the path travelled by the loaded foot since it touched the floor, with its length; it is drawn \SI{10}{\centi\meter} to the side of the foot to keep it visible. \emph{Right:} the vertical force of the two feet over one gait cycle and, below, the horizontal speed of the foot on the ground, coloured by the foot. The foot slip written is the average over the whole clip.}
\label{fig:supp-contact-slip}
\end{figure*}

\begin{figure*}[t]
\centering
\includegraphics[width=\textwidth]{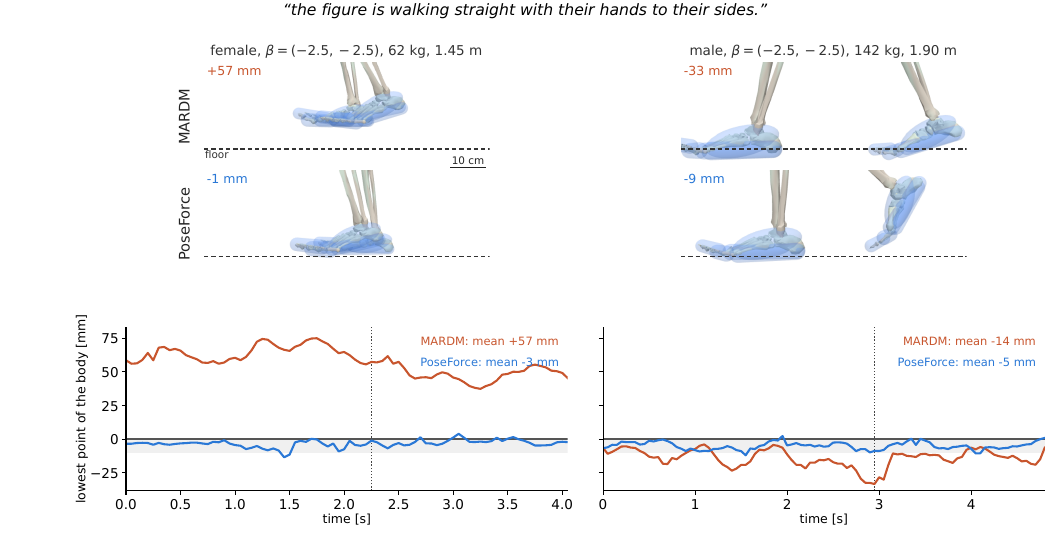}
\caption{Ground distance on two bodies outside the training grid (columns): the shortest female and the tallest male of Sec.~\ref{sec:exp-newbodies}. MARDM and \ours{} (rows) decode the same latents. \emph{Top:} the feet seen from floor level, with the floor as the dashed line and the collision shapes of the feet in blue. The number is the height of the lowest point of the body at that frame. \emph{Bottom:} the same height over the whole clip. The shaded band is the \SI{10}{\milli\meter} of penetration that the simulator allows (App.~\ref{sec:supp-ours}), the dotted line marks the frame shown, and the numbers are the means over the clip.}
\label{fig:supp-ground-far}
\end{figure*}

\subsection{Qualitative examples}
\label{sec:supp-qual}

\paragraph{Double support.} Figure~\ref{fig:supp-gait-mdm} shows one walk of the test set on three bodies: the reference male and the two bodies of the grid that differ most from it. The motion is not chosen by hand: among the straight walks on the reference body, it is the one on which every model is closest to its own averages in Table~\ref{tab:exp-forces}. In the ground truth both feet are loaded for \num{21}, \num{30} and \SI{29}{\percent} of the gait cycle on the three bodies. \ours{} lifts each foot when the ground truth does (\num{22}, \num{34} and \SI{36}{\percent}). MDM instead keeps a force on the foot that has already left the floor, so both feet are loaded for \num{67}, \num{64} and \SI{62}{\percent} of the cycle. The residuals do not see this error: on the reference body the Euler residual of MDM (\num{1.69}) is even below that of \ours{} (\num{1.79}), because the sum of the two forces still follows the motion (Sec.~\ref{sec:metric-reads}).

\paragraph{Foot slip.} Figure~\ref{fig:supp-contact-slip} shows the same motion and body generated by MARDM and by \ours{}. The two share the generator and the latents, so only the decoder differs. In the ground truth the foot on the ground stays still: in a stance of \SI{0.5}{\second} it drifts by \SI{0.3}{\centi\meter}. In MARDM the same foot slides forward by \SI{14}{\centi\meter}, while its forces follow those of the ground truth: the error is in the motion, not in the forces, and the semantic metrics do not see it. \ours{}, trained with the sliding loss of Sec.~\ref{sec:ours}, reduces the drift to \SI{3.6}{\centi\meter}. Over the whole clip the foot slip of the ground truth, MARDM and \ours{} is \num{1.6}, \num{15.6} and \SI{4.2}{\centi\meter\per\second}, close to the averages over the test set (\num{2.8}, \num{13.4} and \num{5.2}).

\paragraph{Ground distance on new bodies.} Figure~\ref{fig:supp-ground-far} shows the same motion on two bodies outside the training grid: a female shorter and a male taller than every training body of their sex. MARDM decodes the height of the pelvis in absolute units, as learned on the training bodies. The short female therefore floats, \SI{57}{\milli\meter} above the floor on average, and the tall male sinks, by \SI{14}{\milli\meter} on average and \SI{33}{\milli\meter} at the frame shown. \ours{} decodes the same latents in units of the standing pelvis height of the body and stays at \num{-3} and \SI{-5}{\milli\meter}, within the penetration that the simulator allows. An error of \SI{3}{\centi\meter} is small on the body but visible at floor level.

\section{Extended related work}
\label{sec:supp-related}

Table~\ref{tab:positioning} places our task among the lines of work reviewed in this section.

\begin{table}[t]
  \centering
  \small
  \setlength{\tabcolsep}{2.5pt}
  \resizebox{\columnwidth}{!}{\begin{tabular}{lccccccc}
    \toprule
     & \multicolumn{3}{c}{Input} & \multicolumn{2}{c}{Output} & \multicolumn{2}{c}{Training data} \\
    \cmidrule(lr){2-4} \cmidrule(lr){5-6} \cmidrule(lr){7-8}
    Work & Text & Body & Motion & Motion & Forces & Forces & Factorial \\
    \midrule
    MDM, MARDM, MotionGPT3 & \checkmark & -- & -- & \checkmark & -- & -- & -- \\
    PhysDiff, CLoSD & \checkmark & -- & -- & \checkmark & \cellnote{--}{sim.\ only} & -- & -- \\
    HUMOS & -- & \checkmark & \checkmark & \checkmark & -- & -- & -- \\
    Shape My Moves & \checkmark & \checkmark & -- & \checkmark & -- & -- & -- \\
    GroundLink & -- & -- & \checkmark & -- & \checkmark & \checkmark & -- \\
    ImDy & -- & -- & \checkmark & -- & \checkmark & \cellnote{\checkmark}{simulated} & -- \\
    GaitDynamics & -- & -- & \cellnote{\checkmark}{partial} & \checkmark & \checkmark & \checkmark & -- \\
    FlexMotion & \checkmark & -- & -- & \checkmark & \checkmark & \cellnote{\checkmark}{inv.\ dyn.} & -- \\
    \midrule
    Ours & \checkmark & \checkmark & -- & \checkmark & \checkmark & \cellnote{\checkmark}{simulated} & \checkmark \\
    \bottomrule
  \end{tabular}}
  \caption{What each line of work receives at inference, produces, and learns from. \emph{Sim.\ only}: the forces exist only inside the simulator that corrects the motion. \emph{Inv.\ dyn.}: the training forces are estimated from the recorded kinematics, not measured. \emph{Partial}: the motion is completed from an incomplete observation of it. \emph{Simulated}: produced by the body that executes the motion in the simulator. \emph{Factorial}: every motion performed by every body. No published model takes the text and the body and generates the motion together with the forces.}
  \label{tab:positioning}
\end{table}

\subsection{Text-conditioned human motion generation}
\label{sec:rw-text}

Text-conditioned human motion generation is the task of producing a sequence of human poses that realises the content of a natural-language description. Two families of methods dominate the state of the art. The first applies denoising diffusion to the motion itself, either in the raw sequence space (MDM~\cite{tevet2023mdm}, MotionDiffuse~\cite{zhang2022motiondiffuse}) or in a learned latent space (MLD~\cite{chen2023mld}, StableMoFusion~\cite{huang2024stablemofusion}). The second compresses motion into a discrete vocabulary with a VQ-VAE, then models the token sequence autoregressively (T2M-GPT~\cite{zhang2023t2mgpt}) or by iterative masked prediction (MoMask~\cite{guo2024momask}). More recent models combine elements of the two: MARDM~\cite{mardm} generates continuous motion latents by masked autoregression with a diffusion head, and MotionGPT3~\cite{motiongpt3} treats motion as a second modality of a language model, which generates it as the latents of a variational autoencoder. Most of those methods produce the trajectory of a canonical skeleton, in the representation introduced with the HumanML3D benchmark~\cite{guo2022}, deliberately designed to be comparable across subjects and therefore stripped of body shape. The motion is never attached to a body with a mass, and whether a real body could have produced it under gravity is a question the representation cannot even pose. 

\subsection{Physics-based and muscle-actuated motion synthesis}
\label{sec:rw-physics}
A parallel line of work produces motion by control rather than by regression. Following DeepMimic~\cite{peng2018deepmimic}, a policy is trained by reinforcement learning to track reference clips inside a rigid-body simulator, which makes contact, gravity and actuation limits constraints rather than objectives. Adversarial formulations such as AMP~\cite{peng2021amp} replaced per-clip tracking with a learned style reward. Universal trackers such as PHC~\cite{luo2023phc} and the masked-conditioning MaskedMimic~\cite{tessler2024maskedmimic} scaled the idea to thousands of clips under a single policy, a setting since standardised by benchmarks such as LocoMuJoCo~\cite{locomujoco} on top of the MuJoCo simulator~\cite{todorov2012}.

Throughout this line the body is a rigid articulated skeleton driven by joint torques. Muscle-actuated simulation instead obtains the joint torque as the resultant of Hill-type actuators~\cite{hill1938,millard2013} routed along anatomical paths, which introduces actuation redundancy, moment arms that vary with posture, and a force-length-velocity dependence tying what the body can do to the configuration it is in. The biomechanical lineage of these models runs through OpenSim~\cite{delp2007opensim} and the full-body model of Rajagopal et al.~\cite{rajagopal2016}, and reaches reinforcement learning through MyoSuite~\cite{myosuite} and its MyoFullBody template. Whole-body muscle-actuated control at scale was demonstrated by Lee et al.~\cite{lee2019scalable}, neuromuscular models of locomotion by Song and Geyer~\cite{song2015neuromuscular}, and imitation of large motion corpora by musculoskeletal policies in KINESIS~\cite{kinesis}.

\subsection{Incorporating physics into motion generation}
\label{sec:rw-physics-gen}

Between purely kinematic generators and full physics simulation sits a growing body of work that injects physical structure into the generative model itself, and it does so along three distinct routes. The first enforces physics at sampling time. PhysDiff~\cite{yuan2023physdiff} interleaves a physics projection step with the denoising iterations of a motion diffusion model: the partially denoised sequence is periodically handed to a simulated character that imitates it, and the simulated result is fed back as the next iterate, so that floating and foot sliding are removed by the simulator rather than penalised by a loss. CLoSD~\cite{closd} tightens the same coupling by running the diffusion model and a physics-based controller in a closed loop, with the controller acting continuously rather than as an intermittent correction, while ReinDiffuse~\cite{reindiffuse} keeps the sampler untouched and instead aligns the generator with physical plausibility through reinforcement learning. In these methods the contact forces exist inside the simulator, for one fixed character, and are not part of the output. 

The second route conditions generation on the body rather than on the laws it obeys. HUMOS~\cite{humos} learns a motion model conditioned on body shape and makes the case that the same trajectory is not equally plausible on every body, supervising the generator with cycle consistency across identities together with intuitive-physics terms on the center of mass and the center of pressure. Shape My Moves~\cite{shapemymoves} brings the same premise into the text-conditioned setting, synthesising motion from a caption together with a target body shape, so that morphology becomes an explicit input of the generative process instead of a factor removed by canonicalisation. IAM~\cite{iam} goes further and generates the motion and the body shape jointly, describing the identity of the performer through text and images rather than explicit measurements. In all of these the body changes the kinematics, but no force is generated.

The third route treats contact forces as a modality in their own right. GroundLink~\cite{groundlink} pairs motion capture with synchronised force-plate recordings, which turns ground reaction forces into measured supervision rather than a quantity inferred from kinematics, and shows that they can be regressed from motion alone; UnderPressure~\cite{underpressure} makes the same argument from plantar pressure, providing paired pressure and motion data together with a model that recovers the former from the latter. Forces can also be recovered by imposing the equations of motion rather than by measuring them, as in PhysPT~\cite{physpt}, which estimates contact forces and joint torques from a kinematic sequence through a physics-aware transformer. Along the same lines, Dao et al.~\cite{beyondmotionpattern} argue empirically that the forces underlying a movement carry information that the pose sequence does not, and that representing them explicitly benefits models of human motion understanding. Measured forces are now available at scale: the AddBiomechanics dataset~\cite{addbiomechanics} collects more than \SI{70}{\hour} of motion with force plates from \num{273} subjects, and GaitDynamics~\cite{gaitdynamics} trains on such data a diffusion model that generates the motion and the ground-reaction forces of walking and running together, and completes either one from the other. Its generation is not conditioned on text, and the body enters only through the subjects that were recorded. FlexMotion~\cite{flexmotion} is the closest to our task: from a caption it generates a motion representation that includes contact forces, joint actuations and muscle activations, learned from HumanML3D, KIT-ML and Flag3D processed with OpenSim. The body, however, is not one of its inputs, and its forces are derived from the recorded kinematics rather than produced by a body that executes the motion. ImDy~\cite{imdy} is the closest to our approach in how it obtains the data: rather than measuring the forces, it lets motion-imitation policies execute a large motion corpus in a physics simulator, and records more than \SI{150}{\hour} of joint torques and ground-reaction forces. Its purpose, however, is inverse dynamics: the forces are estimated from a given motion, not generated together with it from a description. Forces have finally been estimated directly from video, together with muscle activity, by SimForce~\cite{simforce}. We compare generating the forces with estimating them from a generated motion in App.~\ref{sec:supp-estimate}.

\end{document}